\documentclass[10pt,twocolumn,letterpaper]{article}

\usepackage[pagenumbers]{cvpr}      % To produce the REVIEW version
\usepackage{graphicx}
\usepackage{tikz}
\usepackage{amsmath}
\usepackage{amssymb}
\usepackage{booktabs}
\usepackage{times}
\usepackage{microtype}
\usepackage{epsfig}
\usepackage{caption}
\usepackage{float}
\usepackage{placeins}
\usepackage{color, colortbl}
\usepackage{stfloats}
\usepackage{enumitem}
\usepackage{tabularx}
\usepackage{adjustbox}
\usepackage{xstring}
\usepackage{multirow}
\usepackage{xspace}
\usepackage{url}
\usepackage{subcaption}
\usepackage{xcolor}
\usepackage[hang,flushmargin]{footmisc}
\definecolor{rankfirst}{RGB}{253,191,191}
\definecolor{ranksecond}{RGB}{255,223,191}
\definecolor{rankthird}{RGB}{254,240,198}
\newcommand{\rankA}{\cellcolor{rankfirst}}
\newcommand{\rankB}{\cellcolor{ranksecond}}
\newcommand{\rankC}{\cellcolor{rankthird}}
\newcommand{\rankkey}[2]{{\setlength{\fboxsep}{1pt}\colorbox{#1}{\strut #2}}}

\definecolor{cvprblue}{rgb}{0.21,0.49,0.74}
\usepackage[pagebackref,breaklinks,colorlinks,allcolors=cvprblue]{hyperref}

\def\confName{CVPR}
\def\confYear{2027}

\title{SAKI: A Zero-Reference Scene-Adaptive Auto-Tuning Framework \par for Image Signal Processing and Photo Retouching}

\author{Chih-Heng Chang$^{1,*}$\quad Yuan-Kang Lee$^{2,*}$\quad Kuan-Lin Chen$^{1}$\quad Jian-Jiun Ding$^{1}$\\$^{1}$National Taiwan University\qquad $^{2}$MediaTek Inc.}

\begin{document}
\twocolumn[{\renewcommand\twocolumn[1][]{#1}\maketitle% Teaser: full-width figure under the title, included from main.tex inside \twocolumn[...].
% Source: reports/figure_design2/src/teaser.py in the main repo (matplotlib); copy teaser.pdf here as figs/Teaser-art.pdf.
% Photo provenance: reports/figure_design/assets/provenance.json in the main repo.
\begin{center}
    \includegraphics[width=\textwidth]{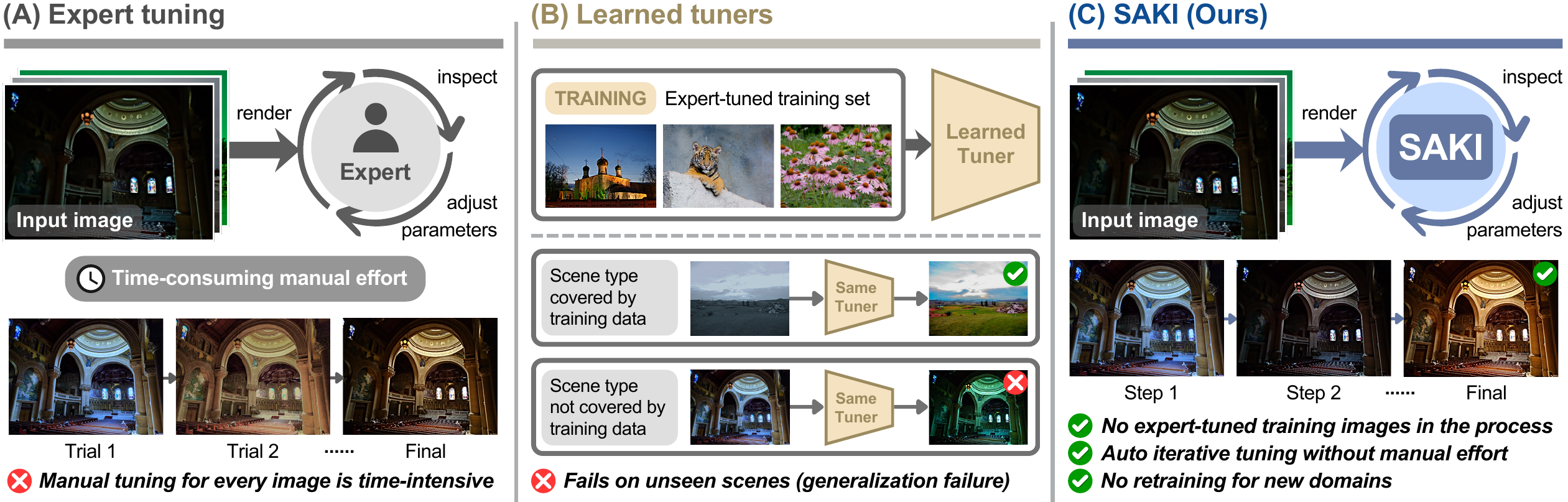}

    \vspace{-5pt}
    \captionof{figure}{\textbf{SAKI automates iterative image tuning without expert-tuned training images or retraining for new domains.}
    (A) Expert tuning requires repeated rendering, inspection, and manual parameter adjustment for every image, making the process time-consuming. (B) Learned tuners rely on expert-tuned images for training and can fail on scenes not represented in the training data; collecting additional expert-tuned examples for new domains is slow and costly. (C) SAKI replaces the time-intensive manual effort in the render–inspect–adjust loop, directly tuning images from unseen new domains without expert-tuned training images or retraining.}
    \label{fig:teaser}
\end{center}
\vspace{0.5em}
}]
\begingroup\renewcommand{\thefootnote}{\fnsymbol{footnote}}\footnotetext[1]{Equal contribution.}\endgroup
\begin{abstract}
Image signal processing (ISP) and photo retouching operate on images from diverse cameras and photo collections, making generalization across these domains an important requirement. Yet many existing methods learn from domain-specific target images, limiting their generalization across domains. In this work, we propose SAKI, a zero-reference scene-adaptive auto-tuning framework. By formulating expert adjustment as a per-image optimization problem, SAKI bridges perceptual quality priors with interpretable renderer parameters. This design enables cross-domain tuning via gradient ascent, bypassing the need for dataset-specific target images or paired ground truths. For efficient deployment, we distill this per-image tuning capability into a predictor trained on unlabeled images that infers scene-adaptive settings in a single forward pass. On our cross-domain benchmark spanning DSLR photography, smartphone imaging, and portrait retouching, both modes outperform all baselines in cross-domain averages on all four full-reference and both no-reference metrics. In a three-alternative forced-choice user study against the two strongest baselines, SAKI accounts for 54.2\% and 61.6\% of user preferences for ISP tuning and photo retouching, respectively. Project page: \url{https://ntuneillee.github.io/research/saki/}
\end{abstract}

\section{Introduction}
\label{sec:intro}

Camera image signal processing (ISP) and photo retouching are widely used to improve photographic quality~\cite{ignatov2020replacing,liu2022very}. ISP converts RAW sensor measurements into sRGB images~\cite{ramanath2005color,karaimer2016software,bilal2025infinite,won2026pos} through demosaicing~\cite{ma2023restoration,kim2019deep}, denoising~\cite{tian2023multi,tian2024cross,chang2026beyond}, and high dynamic range processing~\cite{liu2020single,robidoux2021end,hasinoff2016burst}. Retouching refines images that are already in sRGB~\cite{bychkovsky2011learning,hu2018exposure}. Both pipelines expose many tunable parameters. For each image, an expert repeatedly inspects the rendered image and adjusts these parameters until the result looks right~\cite{nishimura2018automatic,hu2018exposure} (\cref{fig:teaser}A). This manual effort motivates automatic parameter tuning~\cite{yoshimura2024pqdynamicisp,hu2018exposure,wang2023learning}.

The best parameters, however, are not universal. They depend on scene illumination and content, the capture hardware, and the photographs being processed~\cite{afifi2025modular,conde2024nilut,kim2025ccmnet}. Hence, an auto-tuner has to adapt to each scene and generalize across cameras and collections. Existing learning-based tuners learn from expert-retouched photographs or reference-pipeline outputs~\cite{liang2021cameranet,conde2022model,bychkovsky2011learning,gharbi2017deep}, provided as paired targets or unpaired collections~\cite{hu2018exposure,kosugi2020unpaired,li2023learning}. The learned mapping can depend on training inputs and transfer poorly to another camera or collection~\cite{afifi2021cross,lee2026testtime} (\cref{fig:teaser}B). Collecting new targets to adapt the model is also costly. We instead seek to automate per-image tuning through a shared output-quality criterion, without target images from new domains.

We propose SAKI, a zero-reference \textbf{S}cene-adaptive \textbf{A}uto-tuning framewor\textbf{K} for \textbf{I}SPs and photo retouching. SAKI provides a unified framework for cross-domain tuning of a given renderer, either a RAW-to-sRGB ISP or an sRGB retouching chain (\cref{fig:teaser}C), adjusting its interpretable parameters for each image under a shared visual quality objective. This objective is built on a no-reference image quality assessment (NR-IQA) model and reflects quality preferences common across domains. For each renderer, the objective and optimization settings stay fixed across cameras and collections, requiring neither target images nor model training on the target domain. Per-image tuning removes manual adjustment, but repeated rendering and quality evaluation are also time-consuming at deployment. We therefore distill the optimized parameters of unlabeled source images into a Distilled Parameter Predictor that infers scene-adaptive settings in a single forward pass. It inherits the shared quality criterion from these parameters without expert labels, and we evaluate its transfer to other cameras and collections. In our experiments, each trained method learns from one dataset and is tested on another to measure generalization, while SAKI's training-free per-image mode is applied directly to each test set. Our contributions are as follows.
\begin{itemize}
    \item We propose SAKI to tune renderers' interpretable parameters per image using a shared visual quality prior for zero-reference RAW-to-sRGB ISP and sRGB retouching that generalizes across domains without target images.
    \item For deployment, we distill per-image optimized settings into a parameter predictor trained without expert labels to infer scene-adaptive parameters in one forward pass at 63$\times$ and 24$\times$ the speed of per-image tuning.
    \item We establish an evaluation protocol with training and testing on different datasets, across DSLR photography, smartphone imaging, and portrait retouching, where SAKI raises cross-domain PSNR by 2.54 and 3.60~dB over the defaults and outperforms all baselines.
\end{itemize}

\section{Related work}
\label{sec:related_work}

\noindent\textbf{ISP parameter optimization.} ISP tuning uses nonlinear search~\cite{nishimura2018automatic}, differentiable proxies~\cite{tseng2019hyperparameter,tseng2022neural} or hardware-in-the-loop optimization~\cite{mosleh2020hardware}, while ReconfigISP selects and orders modules~\cite{yu2021reconfigisp}. Fixed settings cannot follow scene changes; adaptation has mostly focused on exposure control~\cite{bernacki2020automatic,onzon2021neural,shim2014auto,shim2018gradient} and white balance~\cite{barron2017fast,hu2017fc4,yu2020cascading,hsu2023color,li2023ranking,yue2023color,chang2025gcc,lee2026safe,lee2026rl}. Controllers predict settings through paired supervision~\cite{qin2022attention}, image- and region-specific prediction~\cite{yoshimura2023dynamicisp,yoshimura2024pqdynamicisp}, reinforcement learning~\cite{shin2022drlisp,sun2024rlseqisp,sun2026reinforcement,wang2024adaptiveisp}, goal-conditioned policies~\cite{wu2024goal} or multimodal language models~\cite{sun2025multimodal}, while interpretable pipelines use detection losses~\cite{liu2022imageadaptive} or paired images~\cite{conde2022model,conde2025fast}. These controllers rely on references or labels, so adapting to a new camera typically requires its data. Neural ISPs use phone-specific retraining~\cite{ignatov2020replacing} or modular adaptation to cameras and styles~\cite{afifi2025modular}. Other methods translate RAW between cameras~\cite{perevozchikov2024rawformer}, calibrate color constancy with unlabeled images~\cite{afifi2021cross} or color matrices~\cite{kim2025ccmnet}, or refit predicted pipelines with one target-camera RAW/sRGB pair~\cite{lee2026testtime}. Closest to ours, Mayer \etal optimize a color matrix per image with a CLIP prompt~\cite{mayer2025language}, but tune only color and require a textual appearance description. SAKI instead adapts all exposed pipeline parameters per image under a prompt-free quality objective, needs no training data from the new camera, and distills the settings into a fast predictor for deployment.

\noindent\textbf{Photo retouching.} Paired retouching learns expert edits through bilateral grids~\cite{gharbi2017deep}, image-adaptive lookup tables~\cite{zeng2022learning,yang2022adaint,yang2022seplut,yang2024taming,zhang2023lookup,zhang2022clutnet,liu2023lut4d,kim2025lightweight,zhang2026highresolution}, neural curves and bilateral models~\cite{moran2020curl,song2021starenhancer,lou2025learning,duan2025diffretouch}, interpretable filters~\cite{moran2020deeplpf,ke2022harmonizer}, parameterized color transforms~\cite{chai2020supervised}, global conditioning~\cite{he2020conditional}, white-box curves and filters~\cite{wang2022neural,serrano2024namedcurves,ouyang2023rsfnet}, and image generators~\cite{liang2021lptn,wang2024tsflow}. Unpaired methods use target collections for adversarial translation~\cite{zhu2017unpaired,chen2018deep,jiang2021enlightengan,deng2018aesthetic} or policies over filters or editing software~\cite{hu2018exposure,kosugi2020unpaired}. Distort and Recover uses synthetic degradations~\cite{park2018distort}, language models set tool parameters from instructions or critics~\cite{dutt2025monetgpt,yebin2025retouchllm,lin2025jarvisart,le2026flowtool}, and PerTouch renders with an instruction-guided diffusion model~\cite{chang2026pertouch}. These methods either learn from expert edits or references from one collection such as FiveK or PPR10K~\cite{zeng2022learning,yang2022adaint,liang2021ppr10k}, or generate pixels that no interpretable parameter explains. SAKI uses no expert edits or critic and tunes the parameters of the supplied chain, so it transfers to a new collection directly.

\noindent\textbf{Pretrained quality priors.} Quality priors can replace target images. Zero-DCE uses pixelwise curves and hand-designed exposure, color and smoothness losses~\cite{guo2020zeroreference,li2022learning}, while RUAS and SCI use Retinex and illumination models~\cite{liu2021retinex,ma2022toward}. NIMA selects parameters and trains enhancers with a reference term~\cite{talebi2018nima,talebi2018learned}, ReLLIE and ALL-E use quality rewards for curve prediction~\cite{zhang2021rellie,li2023alle}, Zhang \etal maximize blind quality in diffusion latents~\cite{zhang2024when}, APT tunes capture settings~\cite{paul2022apt}, and CLIP guides enhancers or operators through text~\cite{liang2023iterative,lee2024cliptone,ogino2025curve}. For spatial composition, PhotoGuider~\cite{lee2026photoguider} uses composition-aware assessments to guide cropping and panoramic framing, complementing SAKI's focus on photometric adjustment. Blind quality assessment uses natural scene statistics~\cite{moorthy2011blind,mittal2012no}, as in NIQE~\cite{mittal2012making}, and sharpness, blur and noise measures~\cite{zhan2017no,deng2019blind,choi2009no,cohen2010no}. Learned quality models~\cite{bosse2018deep,su2020blindly,golestaneh2022no,jia2026refine} include MUSIQ, MANIQA and CLIP-IQA~\cite{ke2021musiq,yang2022maniqa,wang2023exploring}. Aesthetic predictors include NIMA~\cite{talebi2018nima}, VILA~\cite{ke2023vila} and CLIP-based models~\cite{schuhmann2022laion}; others use vision-language models~\cite{wu2024qalign,li2026q,zhao2025reasoning}. Specialized models assess camera tuning, smartphone photography or white-balance preference~\cite{sheng2026tuningiqa,zhai2026prismiqa,zhao2025learning}, face quality~\cite{ou2024clib,lee2025frieren}, fine-grained aesthetic ranks~\cite{yang2026finegrained} and color differences~\cite{wang2026harnessing}. RALI~\cite{zhao2025reasoning} distills Q-Insight's quality reasoning~\cite{li2026q} into image features without text generation, serving as our visual quality prior. Prior methods use quality feedback to train enhancement models or optimize task-specific representations and capture settings. SAKI instead optimizes the native renderer parameters for each image.

% This preserves the supplied processing pipeline and adapts its settings without learning a new image transformation or requiring targets from the deployment domain.

\section{Method}

% Method overview (two-column figure).
% Source: reports/figure_design2/src/overview.py in the main repo (matplotlib); copy overview.pdf and overview.svg here as figs/Overview-art.pdf and figs/Overview.svg (always both).
% Photo provenance: reports/figure_design/assets/provenance.json in the main repo.
\begin{figure*}[t]
    \centering
    \includegraphics[width=\linewidth]{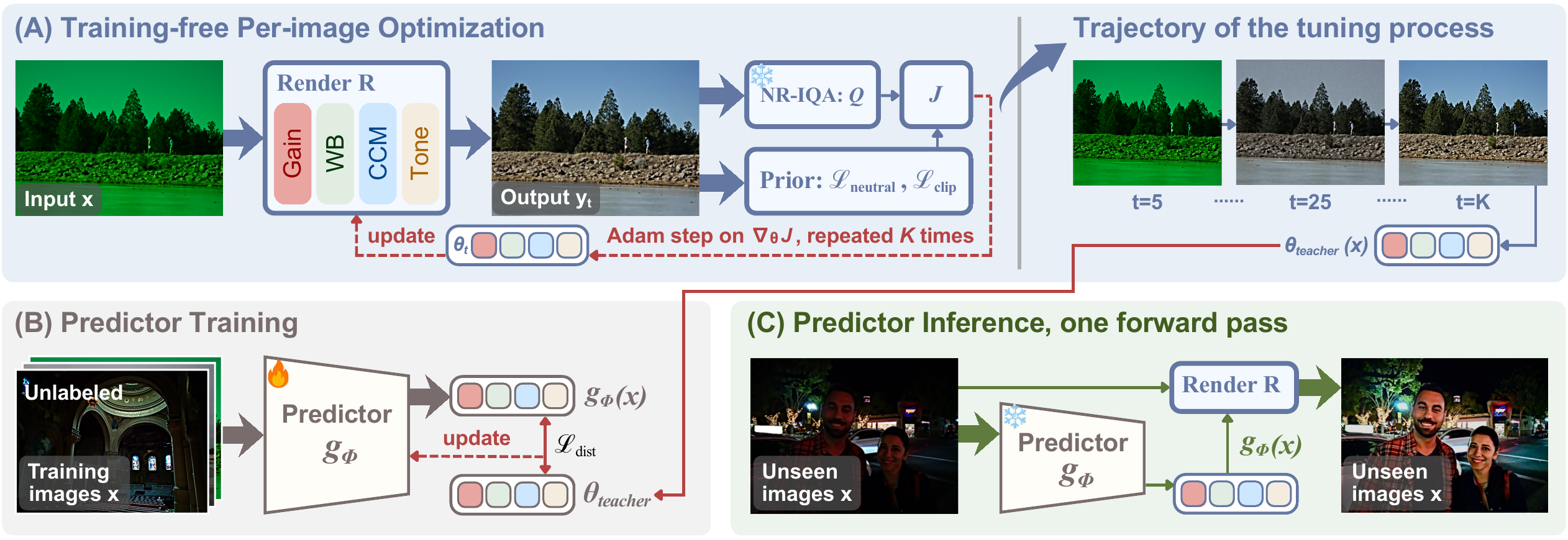}
    \vspace{-15pt}
    \caption{\textbf{Overview of SAKI.}  SAKI tunes the interpretable parameters of a given renderer, an ISP for RAW inputs, or an editing chain for sRGB inputs, without reference images. (a)~Per-image optimization, training-free. The renderer turns the input $\mathbf{x}$ into an output image $\mathbf{y}_t$ under the current parameters $\boldsymbol{\theta}_t$, the visual quality prior $Q$ scores it, and a gradient step back through the renderer updates $\boldsymbol{\theta}_t$ for $K$ steps. Parameters pass through a $\tanh$ to stay within their allowed ranges. The ISP objective adds neutrality and highlight priors against color casts and clipped highlights. The parameters after the last step form the teacher $\boldsymbol{\theta}_{\mathrm{teacher}}(\mathbf{x})$ of this image. (b)~Predictor training. The teacher parameters from (a) on unlabeled training images serve as regression targets for the predictor $g_{\phi}$ with weights $\phi$, so no expert labels are needed. (c)~Predictor inference. $g_{\phi}$ predicts scene-adaptive parameters for a new image in one forward pass. Snowflakes mark frozen networks, and flames mark updated variables. One quality criterion shared across domains lets both modes generalize to unseen domains.}
    \label{fig:overview}
\end{figure*}

\subsection{Problem formulation}
\label{sec:problem_formulation}

\begin{figure}[t]
     \centering
     \includegraphics[width=\linewidth]{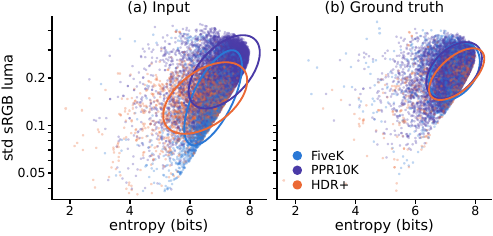}
     \caption{\textbf{Ground truths show similar statistical trends across datasets.} Each point is one sRGB image of FiveK, HDR+, or PPR10K, placed by its entropy and luminance standard deviation. Ellipses show 80\% Gaussian regions for each dataset. Both panels share axes. The inputs~(a) occupy different regions, whereas their ground truths~(b) overlap. This convergence motivates us to use one shared quality criterion to guide parameter tuning across datasets, as the description in \cref{sec:analysis} and \cref{sec:quality_guided_tuning}.}
     \label{fig:crossdomain}
\end{figure}

Let a renderer $\mathcal{R}$ map an input $\mathbf{x}$ to an sRGB image $\mathbf{y}=\mathcal{R}(\mathbf{x},\boldsymbol{\theta})$, where $\boldsymbol{\theta}\in\Theta$ is a vector of interpretable processing parameters and $\Theta$ is the feasible set defined by their allowed ranges. The input is RAW for ISP and sRGB for retouching, and $\mathcal{Y}(\mathbf{x})=\{\mathcal{R}(\mathbf{x},\boldsymbol{\theta})\colon\boldsymbol{\theta}\in\Theta\}$ denotes the output images reachable from $\mathbf{x}$. For each input $\mathbf{x}$, our goal is the parameter vector whose output image human viewers judge best,
\begin{equation}
    \begin{aligned}
    \boldsymbol{\theta}^{*}(\mathbf{x})
    &\in \arg\max_{\boldsymbol{\theta}\in\Theta}
    H\!\left(\mathcal{R}(\mathbf{x},\boldsymbol{\theta})\right),\\
    \mathbf{y}^{*}
    &= \mathcal{R}\!\left(\mathbf{x},\boldsymbol{\theta}^{*}(\mathbf{x})\right).
    \end{aligned}
    \label{eq:goal}
\end{equation}
Here $H\colon\mathcal{Y}\to\mathbb{R}$ is the expected quality rating of an output image over a population of viewers, $H(\mathbf{y})=\mathbb{E}_{v}[h_v(\mathbf{y})]$, where $h_v$ is the rating of viewer $v$ on a fixed scale. Averaging over viewers retains the component of perceptual quality that viewers share. $H$ has no closed form and is observed only through human judgments, and $\mathbf{y}^{*}$ denotes the ideal output image under this criterion. The inputs come from several cameras and photo collections. We observe that although their input distributions differ, their ground truths follow a common trend (\cref{fig:crossdomain}), motivating a shared quality criterion across these domains. We then use one criterion $H$ for all domains. Let $\mathcal{T}$ denote these domains, $p_d$ the input distribution of domain $d\in\mathcal{T}$, and $\mathcal{X}$ the union of their supports. An auto-tuning method estimates $\boldsymbol{\theta}^{*}(\mathbf{x})$ with a \emph{tuning framework} $\mathcal{F}\colon\mathcal{X}\to\Theta$ that assigns feasible parameters to each input, with output image $\mathbf{y}_{\mathcal{F}}(\mathbf{x})=\mathcal{R}(\mathbf{x},\mathcal{F}(\mathbf{x}))$. Its per-image quality gap is
\begin{equation}
    \delta(\mathbf{x};\mathcal{F})
    =\max_{\mathbf{y}\in\mathcal{Y}(\mathbf{x})}H(\mathbf{y})
    -H\bigl(\mathbf{y}_{\mathcal{F}}(\mathbf{x})\bigr)\geq 0,
    \label{eq:quality_gap}
\end{equation}
which is zero when $\mathcal{F}(\mathbf{x})$ solves \cref{eq:goal}, and its domain quality gap is the expectation $\Delta_d(\mathcal{F})=\mathbb{E}_{\mathbf{x}\sim p_d}[\delta(\mathbf{x};\mathcal{F})]$. To reduce quality gaps across domains, we seek $\min_{\mathcal{F}}\max_{d\in\mathcal{T}}\Delta_d(\mathcal{F})$ without expert targets. For a framework $\mathcal{F}_s$ trained on a source dataset $\mathcal{D}_s$, generalization is assessed by $\Delta_t(\mathcal{F}_s)$ on target domains $t\neq s$.

\subsection{Quality gap analysis}
\label{sec:analysis}

Since $H$ cannot be evaluated during tuning, we use a computable objective $J$ to guide parameter updates. The resulting quality depends on how well $J$ reflects human preferences and how effectively the tuner searches under this objective. To examine their roles, we express the quality gap in terms of $J$. Let $J$ and $H$ share a fixed numerical scale for the analysis, and write $\bar{J}(\mathbf{x})=\sup_{\mathbf{y}\in\mathcal{Y}(\mathbf{x})}J(\mathbf{y})$. Adding and subtracting objective values in \cref{eq:quality_gap} gives
\begin{equation}
    \begin{aligned}
    \delta(\mathbf{x};\mathcal{F})
    \leq{}&\underbrace{\bigl(H(\mathbf{y}^{*})-J(\mathbf{y}^{*})\bigr)_{+}}_{u(\mathbf{x})}
      +\underbrace{\bar{J}(\mathbf{x})-J(\mathbf{y}_{\mathcal{F}})}_{r(\mathbf{x};\mathcal{F})}\\
      &+\underbrace{\bigl(J(\mathbf{y}_{\mathcal{F}})-H(\mathbf{y}_{\mathcal{F}})\bigr)_{+}}_{o(\mathbf{x};\mathcal{F})},
    \end{aligned}
    \label{eq:gap_decomposition}
\end{equation}
where $(a)_{+}=\max(a,0)$. The agreement terms $u+o$ capture how much the objective underrates the ideal output image and overrates the returned output image. The search term $r$ measures the gap between the objective value of the returned output image and the highest feasible value. Their expectations under $p_d$ satisfy $\Delta_d(\mathcal{F})\leq u_d+r_d(\mathcal{F})+o_d(\mathcal{F})$ (details in the supplementary).

\begin{figure}[t]
    \centering
    \scriptsize
    \setlength{\tabcolsep}{1pt}
    \newcommand{\iqaimg}[2]{\includegraphics[height=#1\columnwidth]{figs/IQAFailure/#2}}
    \newcommand{\iqaexp}[2]{\begin{tikzpicture}[baseline=(im.south)]
        \node[inner sep=0,anchor=south west] (im) at (0,0) {\iqaimg{#1}{#2}};
        \node[anchor=north west,fill=white,fill opacity=0.85,text opacity=1,inner sep=1.2pt,
              font=\tiny\sffamily] at ([shift={(1pt,-1pt)}]im.north west) {Expert};
        \end{tikzpicture}}
    \begin{tabular}{cc@{\hspace{6pt}}cc}
    \iqaexp{0.155}{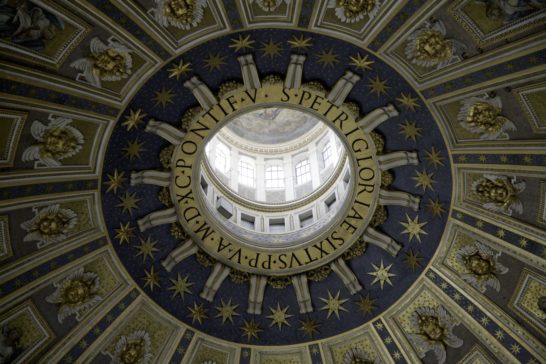} & \iqaimg{0.155}{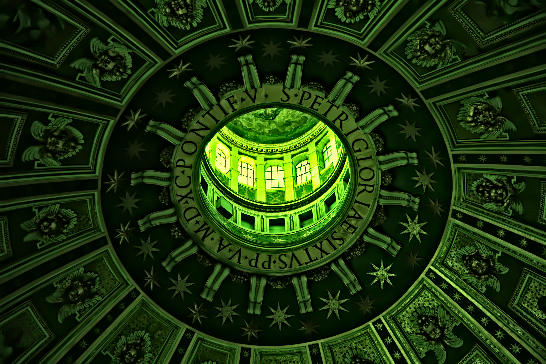} &
    \iqaexp{0.155}{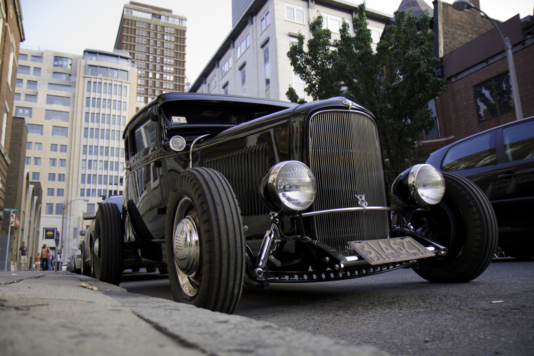} & \iqaimg{0.155}{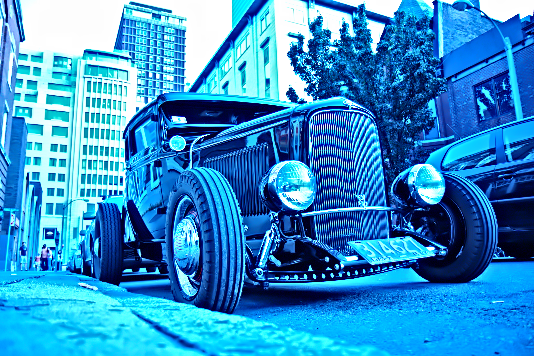} \\
    FGAesQ 5.556 & FGAesQ \textbf{6.321} & LAION 7.157 & LAION \textbf{8.013} \\
    \end{tabular}\\[3pt]
    \begin{tabular}{cc@{\hspace{6pt}}cc}
    \iqaexp{0.21}{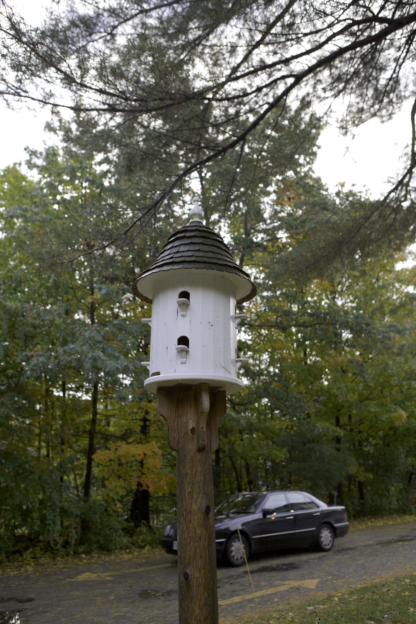} & \iqaimg{0.21}{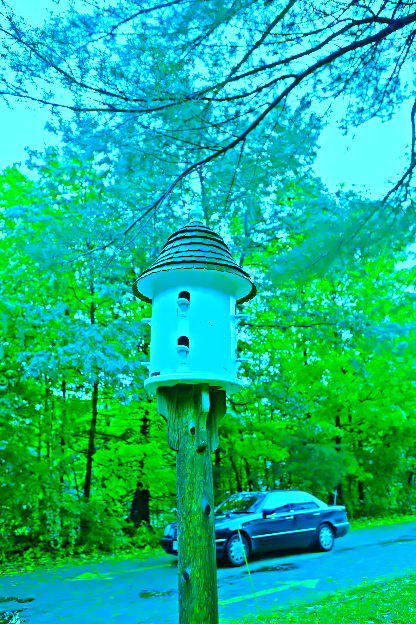} &
    \iqaexp{0.21}{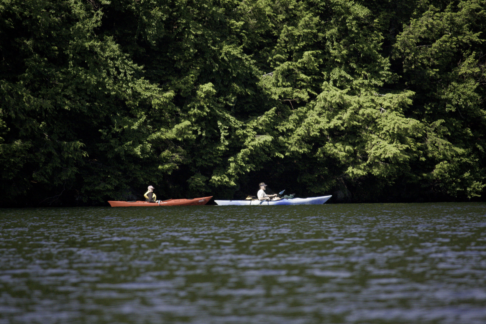} & \iqaimg{0.21}{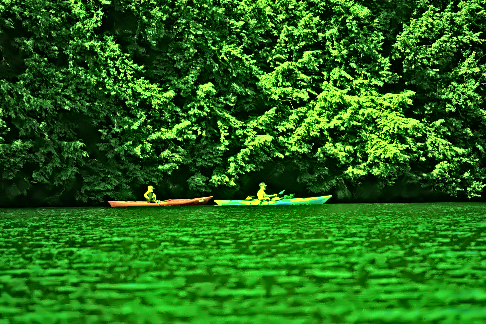} \\
    NIQE 2.842 & NIQE \textbf{2.495} & CLIP-IQA 0.766 & CLIP-IQA \textbf{0.922} \\
    \end{tabular}

    \vspace{-5pt}
    \caption{Quality scores may favor strong-color but visibly degraded images. Each pair compares a FiveK expert retouch (left) with an output exhibiting a strong-color cast produced by Infinite-ISP (right). Bold scores indicate the image favored by each evaluator; lower is better for NIQE, and higher is better for the other models. In every pair, the evaluator favors the degraded strong-color output over the expert retouching, highlighting the need for a visual quality objective that reflects human preferences even on atypical images produced by the renderer.}
    \label{fig:iqa_failure}
\end{figure}

The cross-domain goal in \cref{sec:problem_formulation} motivates a shared objective that reflects human preferences on the output images produced in each domain. A natural choice is to use an NR-IQA model as a visual quality prior. However, we find that some quality models can prefer broken output images with strong color casts over expert retouches of the same photograph, as shown in \cref{fig:iqa_failure}. These examples expose a mismatch between model scores and visual quality on images the renderer can produce, motivating an objective that reflects human preferences across domains, as captured by the agreement terms in our analysis.

The search term depends on the output image returned for each input. This motivates adjusting parameters directly on each image using the shared objective. For each renderer, the quality criterion remains fixed across domains, while the parameters adapt to the image being processed. This procedure uses the new image's rendered output to guide adaptation without requiring expert targets from its domain.

SAKI (\cref{fig:overview}) follows this design by constructing the shared objective $J$ (\cref{sec:quality_guided_tuning}) and using it for per-image parameter updates (\cref{sec:per_image_opt}).

% Single-column figure, referenced from Method 3.1; the supplementary describes the statistics and distance.
% Source: scripts/analysis/plot_cross_domain_scatter_v2.py in the main repo (plot_paper_inputs_vs_gt, writes CrossDomainDemo.pdf and .svg).

\subsection{Visual quality objective}
\label{sec:quality_guided_tuning}

We construct the objective $J$ around a learned visual quality prior that can guide tuning across domains, as motivated by \cref{sec:analysis}. RALI~\cite{zhao2025reasoning} distills quality reasoning into image representations and shows strong agreement with human judgments across datasets, motivating our choice of its score $Q$ as this prior. We compare other evaluators in \cref{sec:exp_ablation}.

For retouching, the input is already rendered in sRGB, and we use the score directly, $J_{\mathrm{ret}}(\mathbf{y})=Q(\mathbf{y})$. For ISP, tuning acts on RAW exposure and white-balance gains as well as color correction. These parameters can produce color casts and saturated highlights that a model trained on finalized photos may not sufficiently penalize. We therefore supplement the learned score with explicit preferences for neutral edge statistics and highlight headroom,
\begin{equation}
    J_{\mathrm{ISP}}(\mathbf{y})
    =
    Q(\mathbf{y})
    - \lambda_{n}\,\mathcal{L}_{\mathrm{neutral}}(\mathbf{y})
    - \lambda_{c}\,\mathcal{L}_{\mathrm{clip}}(\mathbf{y}),
    \label{eq:isp_objective}
\end{equation}
where $\lambda_n=0.1$ and $\lambda_c=1$ weight the two penalties. Let $\Omega$ be the image's pixel set, $|\Omega|$ its pixel count, and $y_c(p)\in[0,1]$ the rendered sRGB value at pixel $p$ in channel $c\in\{R,G,B\}$. After decoding $\mathbf{y}$ to linear light, let $m_c(\mathbf{y})$ be the spatial mean of the Euclidean gradient magnitude, using horizontal and vertical forward differences at pixels with both neighbors. Thus, $m_G$ is the green-channel edge statistic used as the reference for red and blue. Following the gray-edge hypothesis~\cite{vandeweijer2007edge}, we penalize unequal channel edge statistics and sRGB highlights above $\tau=0.95$:
\begin{align}
    \mathcal{L}_{\mathrm{neutral}}(\mathbf{y})
    &=\sum_{c\in\{R,B\}}
    \left(\log\frac{m_c(\mathbf{y})}{m_G(\mathbf{y})}\right)^2,
    \label{eq:neutral_prior}\\
    \mathcal{L}_{\mathrm{clip}}(\mathbf{y})
    &=\frac{1}{|\Omega|}\sum_{p\in\Omega}
    \left(\frac{(\max_c y_c(p)-\tau)_{+}}{1-\tau}\right)^2,
    \label{eq:clip_prior}
\end{align}
Here $\max_c$ runs over all three RGB channels. Both priors require only the rendered image. \Cref{tab:ablation_loss} measures their benefit (details in the supplementary).

\subsection{Per-image optimization}
\label{sec:per_image_opt}

For each input, we optimize renderer parameters to maximize $J$ within bounds $\Theta$. Each parameter is obtained from an unconstrained variable through a $\tanh$-based function, which keeps it within its allowed range. We initialize $\boldsymbol{\theta}_0$ at the default parameters and update it for $t=0,\ldots,K-1$,
\begin{equation}
    \boldsymbol{\theta}_{t+1}
    =
    \boldsymbol{\theta}_{t}
    +
    \mathcal{U}_{\eta}\!\left(
        \nabla_{\boldsymbol{\theta}}\,
        J\!\left(
            \mathcal{R}\!\left(
                \mathbf{x},
                \boldsymbol{\theta}_{t}
            \right)
        \right)
    \right),
    \label{eq:per_image_update}
\end{equation}
where $\mathcal{U}_{\eta}$ is a first-order update rule with step sizes $\eta$, for which we use Adam~\cite{kingma2015adam}. Gradients pass through the rendered image to the parameters, while the quality model's weights remain fixed. The final iterate defines the tuning framework $\mathcal{F}_{\mathrm{opt}}(\mathbf{x})=\boldsymbol{\theta}_{K}(\mathbf{x})$. We use a budget of $K$ updates to control computational cost. For each renderer, $K$ and the step sizes are fixed across all images (\Cref{sec:exp_implementation}).

\subsection{Distilled parameter predictor}
\label{sec:predictor}

The per-image mode requires $K$ optimization steps per image. For efficient deployment, we distill it into a feed-forward predictor $g_{\phi_s}$ trained on an unlabeled source dataset $\mathcal{D}_s$. Its targets are the optimized renderer parameters $\boldsymbol{\theta}_{\mathrm{teacher}}(\mathbf{x})=\boldsymbol{\theta}_K(\mathbf{x})$ from \cref{sec:per_image_opt}. We generate them using the same objective, step sizes, and number of updates across domains, without expert labels. Its output $g_{\phi_s}(\mathbf{x})\in\Theta$ is supplied directly to the renderer. We minimize
\begin{equation}
    \min_{\phi_s}
    \mathbb{E}_{\mathbf{x}\sim\mathcal{D}_s}
    \left[
    \mathcal{L}_{\mathrm{dist}}
    \!\left(g_{\phi_s}(\mathbf{x}),
    \boldsymbol{\theta}_{\mathrm{teacher}}(\mathbf{x})\right)
    \right].
    \label{eq:predictor_distillation}
\end{equation}
Here $\mathcal{L}_{\mathrm{dist}}$ uses smooth-$L_1$ in task-specific standardized coordinates. The resulting framework $\mathcal{F}_{\mathrm{pred},s}(\mathbf{x})=g_{\phi_s}(\mathbf{x})$ replaces the $K$ updates with one forward pass. At test time, the predictor uses its source-trained weights to infer parameters for new images, preserving the quality achieved by the per-image optimization.

\section{Experiments}
\label{sec:experiments}

\begin{table}[t]
\setlength{\abovecaptionskip}{3pt}
\centering
\captionsetup{font=small,labelfont=bf}
\footnotesize
\renewcommand{\arraystretch}{1}
\setlength{\tabcolsep}{0.5pt}
\setlength{\aboverulesep}{0.4ex}
\setlength{\belowrulesep}{0.65ex}
\caption{Cross-domain PSNR (dB, $\uparrow$) for ISP tuning, scored against each test set's ground truth. The values after $\pm$ mean the standard deviation (std) over five random seeds. Default renders each image with the default parameters, from which the per-image mode starts. The best, second, and third results are shaded by \rankkey{rankfirst}{red}, \rankkey{ranksecond}{orange}, and \rankkey{rankthird}{yellow} colors, respectively.}
\label{tab:crossispresults}
\begin{tabularx}{\columnwidth}{l|>{\centering\arraybackslash}X>{\centering\arraybackslash}X|>{\centering\arraybackslash}X}
\toprule
\multicolumn{1}{c|}{\multirow{2}{*}{\textbf{Method}}}
 & \multicolumn{1}{c}{\shortstack{\textbf{Train FiveK}\\\cite{bychkovsky2011learning}}}
 & \multicolumn{1}{c|}{\shortstack{\textbf{Train HDR+}\\\cite{hasinoff2016burst}}}
 & \multirow{2}{*}{\textbf{Avg.}} \\
\cmidrule(lr){2-2} \cmidrule(lr){3-3}
& Test HDR+
 & Test FiveK
 & \\

\midrule
Default & 16.188 & 17.113 & 16.650  \\

\midrule
CSRNet~\cite{he2020conditional} & \rankC 18.553 & 18.569 & 18.561  \\
Harmonizer~\cite{ke2022harmonizer} & 18.482 & 18.615 & 18.549  \\
Qin~\etal~\cite{qin2022attention} & 18.206 & 18.383 & 18.295  \\
PQDynamicISP \cite{yoshimura2024pqdynamicisp} & 17.967 & 17.576 & 17.771  \\

\midrule
Zeng~\etal~(unpaired)~\cite{zeng2022learning} & 18.259 & 18.041 & 18.150  \\
Exposure~\cite{hu2018exposure} & 18.112 & \rankC 19.013 & \rankC 18.563  \\
Kosugi and Yamasaki~\cite{kosugi2020unpaired} & 18.482 & 18.357 & 18.420  \\

\midrule
LangColor~\cite{mayer2025language} (original) & 15.881 & 16.745 & 16.313  \\
LangColor~\cite{mayer2025language} (our space) & 14.386 & 14.099 & 14.243  \\

\midrule
Ours (per-image) & \rankA 18.964{\fontsize{6}{7}\selectfont$\pm$0.015} & \rankA 19.423{\fontsize{6}{7}\selectfont$\pm$0.016} & \rankA 19.194{\fontsize{6}{7}\selectfont$\pm$0.010}  \\
Ours (predictor) & \rankB 18.773{\fontsize{6}{7}\selectfont$\pm$0.057} & \rankB 19.238{\fontsize{6}{7}\selectfont$\pm$0.042} & \rankB 19.005{\fontsize{6}{7}\selectfont$\pm$0.034}  \\
\bottomrule
\end{tabularx}
\end{table}

% Numbers are filled ONLY from the formal cell registry
% (outputs/analysis/formal_cell_registry/registry.json); cross-domain cells only.
% 2026-10-29: Ours (per-image) = mean and sample std of the 5 GD runs (formal run + repeats 2-5, REF-4
% scores_summary_icc.json at the reported step); ranks recomputed on the 3-decimal means.

\begin{table*}[htbp]
\setlength{\abovecaptionskip}{3pt}
\centering
\captionsetup{font=small,labelfont=bf}
\footnotesize
\renewcommand{\arraystretch}{1}
\setlength{\tabcolsep}{3.5pt}
\setlength{\aboverulesep}{0.4ex}
\setlength{\belowrulesep}{0.65ex}
\caption{Cross-domain PSNR (dB, $\uparrow$) for retouching tuning. For the proposed methods, the mean $\pm$ std over five random seeds are shown. Default renders each image with the default parameters, which leave it unchanged and from which the per-image mode starts. Default already reaches 20.437~dB on PPR10K because the inputs of this dataset have already been adjusted and its expert retouches only make finer adjustments to them. The best, second, and third results are shaded  by \rankkey{rankfirst}{red}, \rankkey{ranksecond}{orange}, and \rankkey{rankthird}{yellow} colors. Since Default, LangColor, and Ours (per-image) are training-free, their values repeat across all columns that share the same test set.}
\label{tab:crossretouchingresults}
\begin{tabularx}{\textwidth}{l|>{\centering\arraybackslash}X>{\centering\arraybackslash}X>{\centering\arraybackslash}X>{\centering\arraybackslash}X>{\centering\arraybackslash}X>{\centering\arraybackslash}X|>{\centering\arraybackslash}X}
\toprule
\multicolumn{1}{c|}{\multirow{2}{*}{\textbf{Method}}}
 & \multicolumn{2}{c}{\textbf{Train FiveK}~\cite{bychkovsky2011learning}}
 & \multicolumn{2}{c}{\textbf{Train HDR+}~\cite{hasinoff2016burst}}
 & \multicolumn{2}{c|}{\textbf{Train PPR10K}~\cite{liang2021ppr10k}}
 & \multirow{2}{*}{\textbf{Avg.}} \\
\cmidrule(lr){2-3} \cmidrule(lr){4-5} \cmidrule(lr){6-7}
& Test HDR+
 & Test PPR10K
 & Test FiveK
 & Test PPR10K
 & Test FiveK
 & Test HDR+
 & \\

\midrule
Default & 15.239 & 20.437 & 18.003 & 20.437 & 18.003 & 15.239 & 17.893  \\

\midrule
CSRNet~\cite{he2020conditional} & \rankC 19.023 & 18.965 & 19.344 & 18.819 & \rankC 19.961 & \rankC 19.995 & 19.351  \\
Harmonizer~\cite{ke2022harmonizer} & 18.613 & 19.669 & \rankC 19.415 & 18.849 & 19.028 & 19.384 & 19.160  \\
Qin~\etal~\cite{qin2022attention} & 18.625 & 19.947 & 19.039 & 18.851 & 19.952 & 19.715 & \rankC 19.355  \\
PQDynamicISP~\cite{yoshimura2024pqdynamicisp} & 18.809 & 19.260 & 18.511 & 19.001 & 19.292 & 19.710 & 19.097  \\

\midrule
Zeng~\etal~(unpaired)~\cite{zeng2022learning} & 17.596 & 19.052 & 17.171 & 19.218 & 18.435 & 18.297 & 18.295  \\
Exposure~\cite{hu2018exposure} & 17.434 & 17.957 & 17.235 & \rankC 20.831 & 18.360 & 17.965 & 18.297  \\
Kosugi and Yamasaki~\cite{kosugi2020unpaired} & 17.760 & \rankC 20.743 & 17.249 & 18.124 & 19.389 & 19.354 & 18.770  \\

\midrule
LangColor~\cite{mayer2025language} (original) & 15.048 & 19.951 & 17.642 & 19.951 & 17.642 & 15.048 & 17.547  \\
LangColor~\cite{mayer2025language} (our space) & 13.852 & 20.569 & 14.862 & 20.569 & 14.862 & 13.852 & 16.428  \\

\midrule
Ours (per-image) & \rankA 20.394{\scriptsize$\pm$0.010} & \rankA 23.534{\scriptsize$\pm$0.007} & \rankB 20.553{\scriptsize$\pm$0.026} & \rankA 23.534{\scriptsize$\pm$0.007} & \rankB 20.553{\scriptsize$\pm$0.026} & \rankA 20.394{\scriptsize$\pm$0.010} & \rankA 21.494{\scriptsize$\pm$0.011}  \\
Ours (predictor) & \rankB 19.446{\scriptsize$\pm$0.109} & \rankB 20.810{\scriptsize$\pm$0.450} & \rankA 20.584{\scriptsize$\pm$0.203} & \rankB 22.151{\scriptsize$\pm$0.143} & \rankA 21.364{\scriptsize$\pm$0.082} & \rankB 20.324{\scriptsize$\pm$0.078} & \rankB 20.780{\scriptsize$\pm$0.092}  \\
\bottomrule
\end{tabularx}
\end{table*}

% Numbers are filled ONLY from the formal cell registry
% (outputs/analysis/formal_cell_registry/registry.json); cross-domain cells only.
% LangColor rows: reports/saki_benchmark/retouching_main.md LangColor section (formal), filled 2026-10-28;
% train-free, so each test-set value fills both columns with that test set.
% 2026-10-29: Ours (per-image) = mean and sample std of the 5 GD runs (formal run + repeats 2-5, REF-4
% scores_summary_icc.json at the reported step); ranks recomputed on the 3-decimal means.

\begin{table*}[t]
\setlength{\abovecaptionskip}{3pt}
\centering
\captionsetup{font=small,labelfont=bf}
\footnotesize
\renewcommand{\arraystretch}{1}
\setlength{\tabcolsep}{0pt}
\setlength{\aboverulesep}{0.4ex}
\setlength{\belowrulesep}{0.65ex}
\caption{Full-reference and no-reference cross-domain averages. Columns equally weight the two ISP (train/test: FiveK/HDR+, HDR+/FiveK) or six retouching (train/test: FiveK/HDR+, FiveK/PPR10K, HDR+/FiveK, HDR+/PPR10K, PPR10K/FiveK, PPR10K/HDR+) settings. For our methods, mean $\pm$ std of these averages over five runs or seeds are reported. Note that MANIQA~\cite{yang2022maniqa} and MUSIQ~\cite{ke2021musiq} are not used in our tuning process. Shading follows \cref{tab:crossispresults}. The results for every train/test pair are in the Supplementary.}
\label{tab:crossdomain_nr}
\begin{tabularx}{\textwidth}{l|>{\centering\arraybackslash}X>{\centering\arraybackslash}X>{\centering\arraybackslash}X>{\centering\arraybackslash}X>{\centering\arraybackslash}X|>{\centering\arraybackslash}X>{\centering\arraybackslash}X>{\centering\arraybackslash}X>{\centering\arraybackslash}X>{\centering\arraybackslash}X}
\toprule
\multirow{2}{*}{\textbf{Method}} & \multicolumn{5}{c|}{\textbf{ISP average}} & \multicolumn{5}{c}{\textbf{Retouching average}} \\
\cmidrule(lr){2-6} \cmidrule(lr){7-11}
 & SSIM $\uparrow$ & $\Delta E_{00}$ $\downarrow$ & LPIPS $\downarrow$ & MANIQA $\uparrow$ & MUSIQ $\uparrow$ & SSIM $\uparrow$ & $\Delta E_{00}$ $\downarrow$ & LPIPS $\downarrow$ & MANIQA $\uparrow$ & MUSIQ $\uparrow$ \\
\midrule
Default & 0.642 & 13.552 & 0.246 & 0.543 & 66.168 & 0.750 & 12.562 & 0.158 & 0.430 & 65.634 \\
\midrule
CSRNet~\cite{he2020conditional} & \rankC 0.720 & 11.603 & 0.218 & 0.576 & \rankC 68.550 & 0.776 & \rankC 10.682 & 0.150 & \rankC 0.438 & 67.188 \\
Harmonizer~\cite{ke2022harmonizer} & 0.714 & \rankC 11.389 & \rankC 0.214 & \rankC 0.579 & 68.506 & \rankC 0.783 & 11.030 & 0.156 & 0.432 & 66.937 \\
Qin~\etal~\cite{qin2022attention} & 0.708 & 11.869 & 0.227 & 0.575 & 68.307 & \rankC 0.783 & 10.685 & \rankC 0.149 & \rankC 0.438 & \rankC 67.261 \\
PQDynamicISP~\cite{yoshimura2024pqdynamicisp} & 0.697 & 12.681 & 0.243 & 0.568 & 67.648 & 0.779 & 10.935 & 0.155 & 0.437 & 67.193 \\
\midrule
Zeng~\etal~(unpaired)~\cite{zeng2022learning} & 0.695 & 12.410 & 0.227 & 0.563 & 67.650 & 0.741 & 12.168 & 0.188 & 0.432 & 66.024 \\
Exposure~\cite{hu2018exposure} & 0.711 & 11.981 & 0.216 & 0.568 & 68.246 & 0.757 & 12.714 & 0.188 & 0.429 & 66.084 \\
Kosugi and Yamasaki~\cite{kosugi2020unpaired} & 0.716 & 12.027 & 0.220 & 0.570 & 67.976 & 0.773 & 12.263 & 0.186 & 0.429 & 66.263 \\
\midrule
LangColor~\cite{mayer2025language} (original) & 0.637 & 14.497 & 0.277 & 0.556 & 65.985 & 0.742 & 13.600 & 0.192 & 0.428 & 65.330 \\
LangColor~\cite{mayer2025language} (our space) & 0.563 & 20.288 & 0.367 & 0.519 & 63.393 & 0.678 & 16.694 & 0.244 & 0.412 & 62.264 \\
\midrule
Ours (per-image) & \rankA 0.737{\fontsize{6}{7}\selectfont$\pm$0.000} & \rankA 10.628{\fontsize{6}{7}\selectfont$\pm$0.008} & \rankA 0.200{\fontsize{6}{7}\selectfont$\pm$0.000} & \rankA 0.593{\fontsize{6}{7}\selectfont$\pm$0.000} & \rankA 69.173{\fontsize{6}{7}\selectfont$\pm$0.007} & \rankA 0.847{\fontsize{6}{7}\selectfont$\pm$0.000} & \rankA 9.128{\fontsize{6}{7}\selectfont$\pm$0.009} & \rankA 0.118{\fontsize{6}{7}\selectfont$\pm$0.000} & \rankA 0.451{\fontsize{6}{7}\selectfont$\pm$0.000} & \rankA 68.625{\fontsize{6}{7}\selectfont$\pm$0.001} \\
Ours (predictor) & \rankB 0.734{\fontsize{6}{7}\selectfont$\pm$0.001} & \rankB 11.006{\fontsize{6}{7}\selectfont$\pm$0.077} & \rankB 0.205{\fontsize{6}{7}\selectfont$\pm$0.002} & \rankB 0.587{\fontsize{6}{7}\selectfont$\pm$0.000} & \rankB 68.792{\fontsize{6}{7}\selectfont$\pm$0.037} & \rankB 0.823{\fontsize{6}{7}\selectfont$\pm$0.002} & \rankB 9.512{\fontsize{6}{7}\selectfont$\pm$0.139} & \rankB 0.125{\fontsize{6}{7}\selectfont$\pm$0.001} & \rankB 0.444{\fontsize{6}{7}\selectfont$\pm$0.001} & \rankB 67.905{\fontsize{6}{7}\selectfont$\pm$0.042} \\
\bottomrule
\end{tabularx}
\end{table*}

% Exact Avg. columns from the registry-derived supplementary benchmark tables
% CrossISPresults{SSIM,DeltaE,LPIPS}, CrossRetouchingResults{SSIM,DeltaE,LPIPS},
% NR1ISP, NR2ISP, NR1Retouching and NR2Retouching, including sample std
% computed over per-run/per-seed cross-domain means, not averaged cell stds.
% ISP uses FiveK/HDR+ (two directions), retouching FiveK/HDR+/PPR10K (six).

\subsection{Experimental settings}
\label{sec:exp_settings}

\noindent\textbf{Unified renderers.} Published methods couple their tuning frameworks with different renderers, including lookup tables~\cite{zeng2022learning,yang2022adaint}, learned color operators~\cite{wang2022neural}, ISP controls~\cite{qin2022attention,yoshimura2024pqdynamicisp} and editing filters~\cite{hu2018exposure,kosugi2020unpaired}, confounding framework performance with renderer expressiveness. To isolate the tuning framework under a fixed renderer, as in hardware ISP deployment, we use one shared renderer per task. This follows shared-component comparisons in generative modeling~\cite{lucic2018gans}, metric learning~\cite{musgrave2020metric} and neural architecture search~\cite{elsken2019neural,ying2019nasbench,yang2020nas}. Our differentiable Infinite-ISP~\cite{bilal2025infinite} implementation exposes 12 knobs: exposure and red/blue white-balance gains before demosaicing, and nine color correction matrix (CCM) entries after it. The remaining blocks retain their native configuration. The retouching renderer adapts Exposure's filters~\cite{hu2018exposure}, following white-box editing models~\cite{wang2022neural,serrano2024namedcurves,ouyang2023rsfnet}, into a differentiable chain with 32 parameters for exposure, white balance, contrast, gamma, a tone curve, per-channel color curves, and saturation. For ISP, the default parameters are unit exposure gain, the as-shot white balance and the camera's color matrix, and for retouching they leave the input unchanged. Every compared method tunes these parameters within the same ranges. The supplementary material specifies the renderer details.

\noindent\textbf{Datasets and splits.} We use FiveK and HDR+ for ISP rendering and additionally PPR10K for retouching. MIT-Adobe FiveK~\cite{bychkovsky2011learning} uses expert C as reference~\cite{zeng2022learning,yang2022adaint}. We exclude 101 RAW files unsupported by Infinite-ISP from both tasks for all methods. ISP uses the original expert files, while retouching uses Zeng~\etal's 480p sRGB release~\cite{zeng2022learning}, making FiveK scores incomparable across tasks. Following HDR+ alignment filtering~\cite{liang2021cameranet,wang2021realtime}, we exclude 180 bursts whose outputs are digitally zoomed input crops. PPR10K~\cite{liang2021ppr10k} uses expert A's references following Kosugi~\cite{kosugi2024pgianilut}, with all metrics computed over full frames. FiveK and HDR+ follow AdaInt's 480p short-side protocol~\cite{yang2022adaint}; PPR10K uses its official 360p release. Dependent samples stay within one partition to prevent train--test leakage. FiveK uses AdaInt's test split~\cite{yang2022adaint}, with 492 valid images. HDR+ has no official split; to keep repeated scenes together, we partition whole capture sessions defined by device and date. PPR10K retains its official group-disjoint train/test split~\cite{liang2021ppr10k}, with validation groups held out from training. Train/validation/test counts are 3,966/441/492 images for FiveK, 2,700/376/384 bursts for HDR+, and 7,965/910/2,286 portraits for PPR10K (details in the supplementary).

\noindent\textbf{Baselines and LangColor.}\label{sec:exp_baselines} We include eight baselines whose tuning frameworks are contributions and can be adapted without removing or replacing framework components. Paired methods use ground-truth pixels: CSRNet~\cite{he2020conditional}, Qin~\etal~\cite{qin2022attention}, PQDynamicISP~\cite{yoshimura2024pqdynamicisp} and Harmonizer~\cite{ke2022harmonizer}. Unpaired methods use only the ground-truth distribution: Kosugi and Yamasaki~\cite{kosugi2020unpaired}, Exposure~\cite{hu2018exposure}, and Zeng~\etal's WGAN-GP recipe~\cite{zeng2022learning}. LangColor~\cite{mayer2025language} performs zero-reference per-image optimization with a CLIP text prior. We report \emph{LangColor (original)} with the paper's settings and \emph{LangColor (our space)} with the same objective over the 12 ISP or 32 retouching parameters. For learned methods, we adapt these methods to the shared renderer and follow the original papers' settings, including backbone architectures and training algorithms (details in the supplementary).

\noindent\textbf{Implementation details.}\label{sec:exp_implementation} Per-image optimization starts from the default parameters, with settings fixed across images and datasets for each renderer. Using the objectives in \cref{sec:quality_guided_tuning} and updates in \cref{sec:per_image_opt}, ISP tuning runs for $K_{\mathrm{ISP}}=100$ steps with $\eta=0.1$ for CCM entries and $\eta=0.01$ for exposure and white-balance gains for finer RAW channel scaling adjustments. Retouching runs for $K_{\mathrm{ret}}=25$ steps at $\eta=0.01$ for all parameters. RALI uses officially released weights and differentiable preprocessing to enable gradient propagation to the renderer parameters. The predictor of \cref{sec:predictor} takes a downsampled ISP output at the default parameters or the input sRGB image for retouching, together with its global statistics. Both tasks use an ImageNet-21k-pretrained EfficientNetV2-S encoder~\cite{tan2021efficientnetv2}, differing only in output-head width. We fine-tune the encoder and head with AdamW~\cite{loshchilov2017fixing}, batch size 32, and an initial learning rate of $10^{-4}$. RALI preprocessing and detailed predictor settings are in the supplementary.

\noindent\textbf{Evaluation protocol and metrics.}\label{sec:exp_metrics} Following \cref{sec:problem_formulation}, trained baselines and our predictor learn from a source training split, select the checkpoint with the lowest source validation loss, and are evaluated on other domains' test splits against their respective ground truth. No target-domain images are used for training. SAKI's per-image mode and LangColor run directly on each test split. Although per-image tuning is deterministic, nondeterministic GPU kernels make runs differ slightly. Thus, we run both modes of SAKI five times, with different random seeds for the predictor, and report means and standard deviations. Evaluation uses full-reference PSNR, SSIM~\cite{wang2004image}, $\Delta E_{00}$~\cite{sharma2005ciede2000} and LPIPS~\cite{zhang2018unreasonable}, and no-reference MANIQA~\cite{yang2022maniqa} and MUSIQ~\cite{ke2021musiq}, complementing human preference comparisons in \cref{sec:exp_user_study}. The main tables report PSNR for each cross-domain setting and cross-domain averages of the other five metrics (tables for every train/test pair in the supplementary).

\begin{figure*}[t]
    \centering
    \setlength{\tabcolsep}{1pt}
    \renewcommand{\arraystretch}{0.6}
    \newcommand{\qualimg}[1]{\includegraphics[width=0.162\textwidth]{figs/Qualitative/#1}}
    \newcommand{\qualpsnr}[2]{\begin{tikzpicture}[baseline=(img.base)]
        \node[inner sep=0pt] (img) {\qualimg{#1}};
        \node[anchor=south west, inner sep=1.5pt, fill=black, fill opacity=0.55, text opacity=1, text=white,
              font=\scriptsize] at (img.south west) {#2\,dB};
    \end{tikzpicture}}
    \begin{tabular}{cccccc}
    \small Input & \small Baseline 1 & \small Baseline 2 &
    \small Ours (per-image) & \small Ours (predictor) & \small Ground truth \\
    \qualpsnr{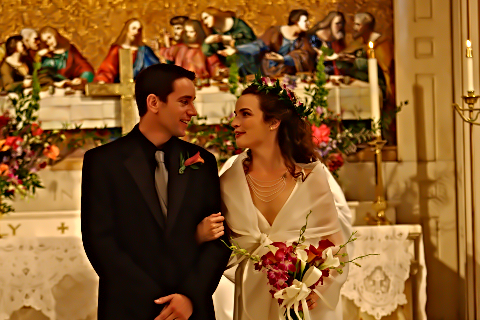}{11.69} & \qualpsnr{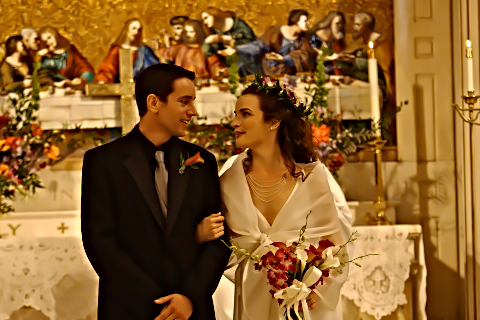}{12.07} & \qualpsnr{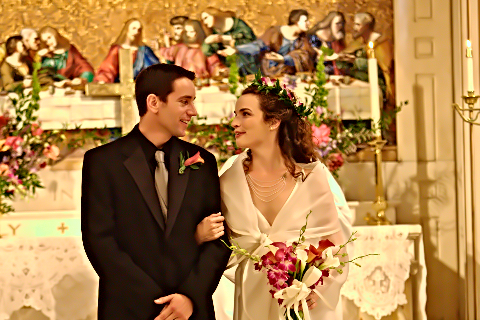}{14.95} &
    \qualpsnr{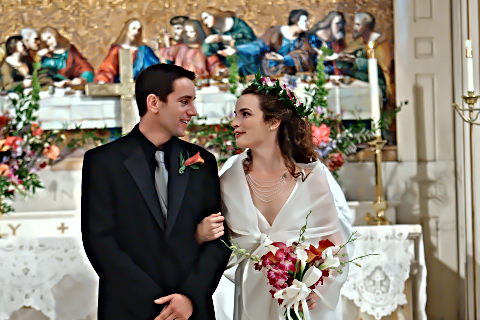}{22.47} & \qualpsnr{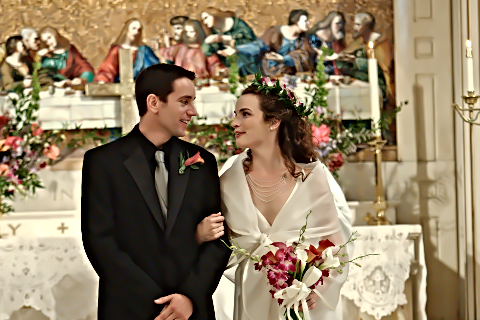}{19.76} & \qualimg{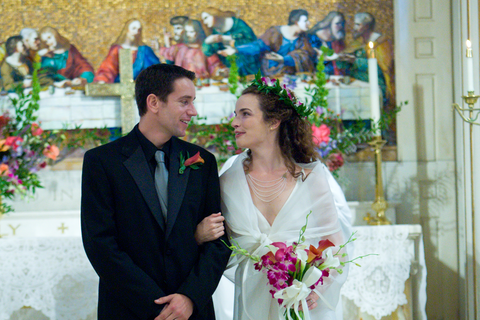} \\
    \qualpsnr{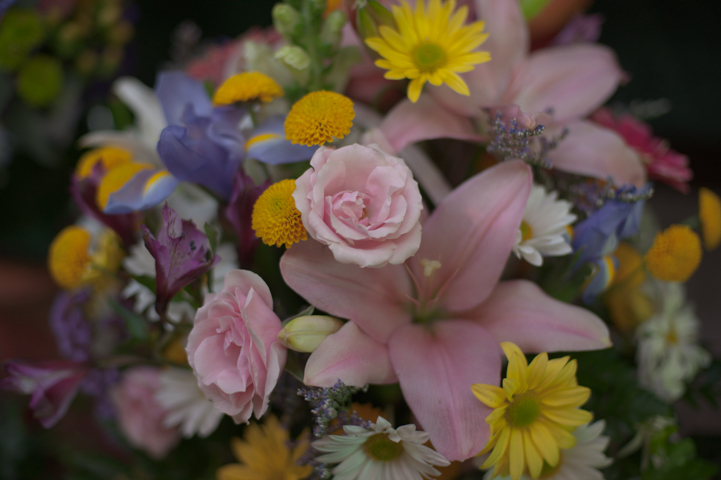}{18.47} & \qualpsnr{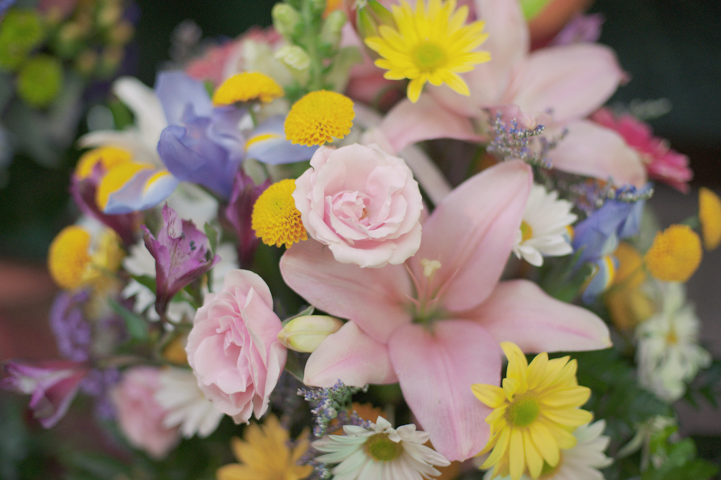}{16.83} & \qualpsnr{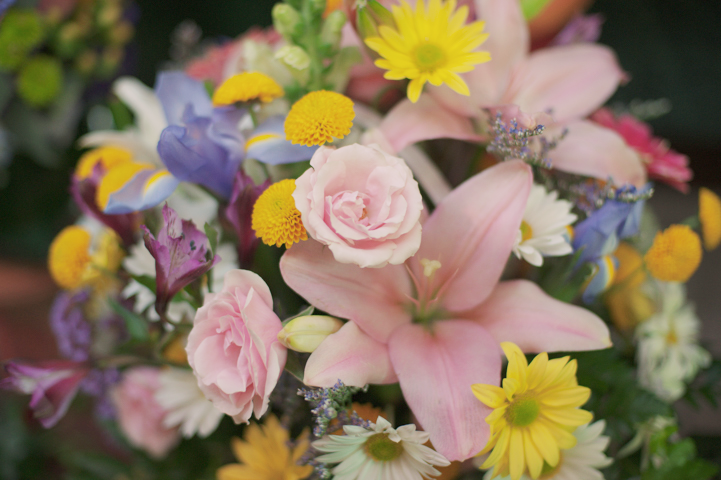}{18.08} &
    \qualpsnr{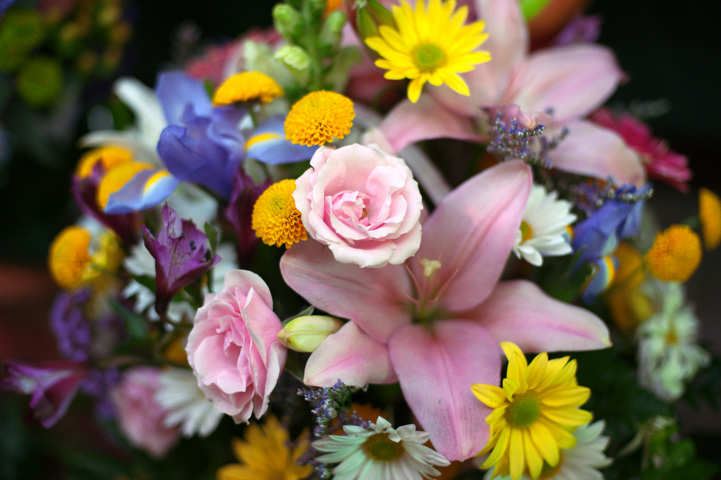}{23.93} & \qualpsnr{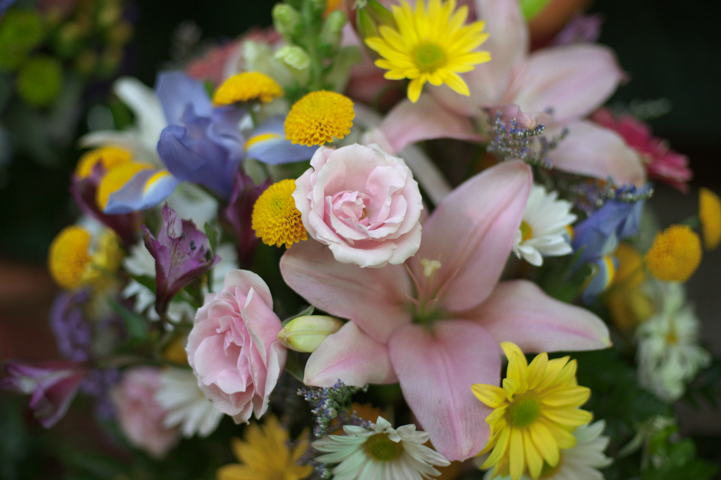}{23.28} & \qualimg{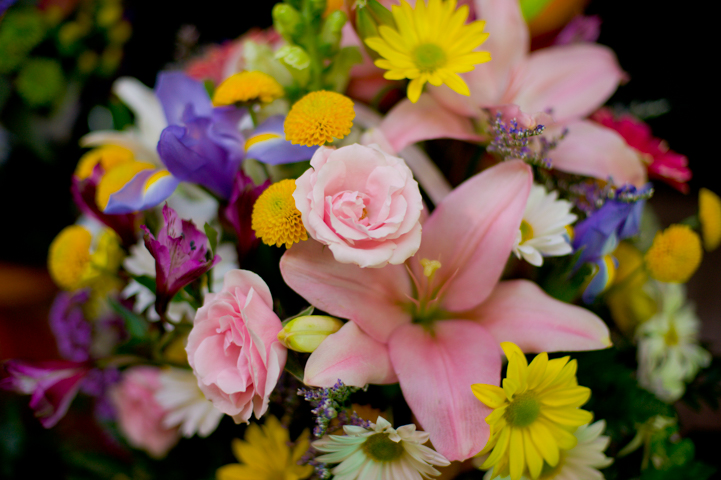} \\
    \qualpsnr{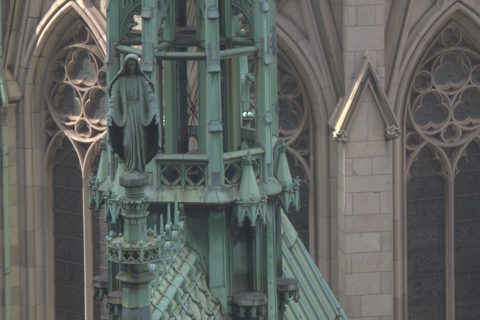}{20.75} & \qualpsnr{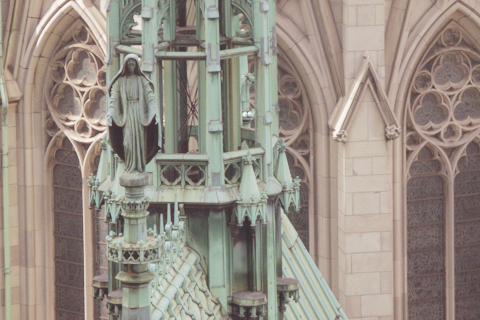}{15.02} & \qualpsnr{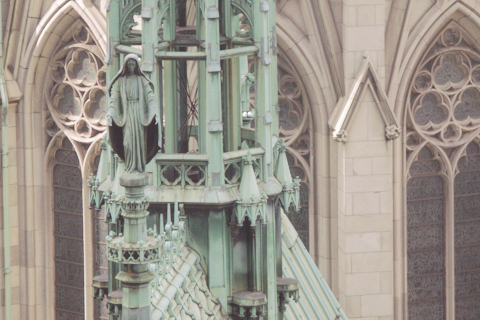}{14.20} &
    \qualpsnr{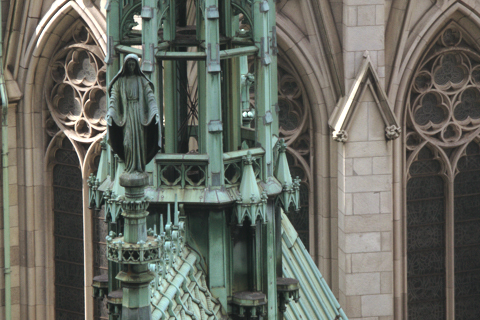}{25.70} & \qualpsnr{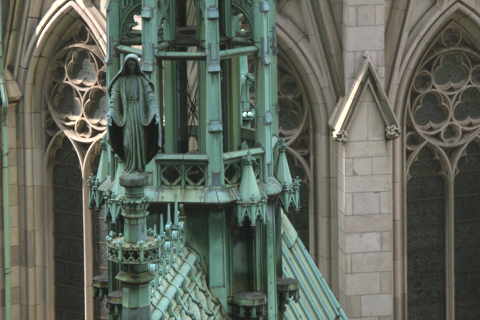}{25.14} & \qualimg{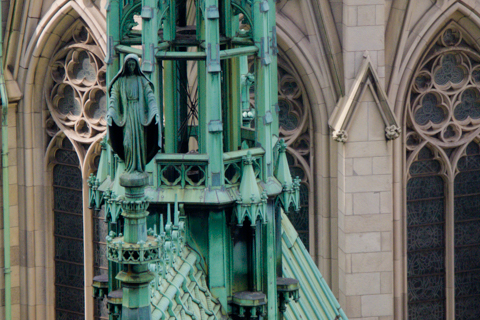} \\
    \end{tabular}

    \vspace{-5pt}
    \caption{\textbf{Qualitative comparison.} The top row shows ISP rendering on FiveK with learned methods trained on HDR+. The middle and bottom rows show retouching on FiveK with learned methods trained on PPR10K and HDR+. Baseline 1 is CSRNet~\cite{he2020conditional}, respectively. Baseline 2 is Exposure~\cite{hu2018exposure} for ISP in the top row and Qin~\etal~\cite{qin2022attention} for retouching in the other two rows. Numbers give PSNR in dB. Both SAKI modes produce colors and exposure closer to those of the ground truth than the baselines.}
    \label{fig:qualitative}
\end{figure*}

\subsection{Results}
\label{sec:exp_results}

Across both tasks, per-image tuning ranks first and the predictor second on all six cross-domain averages (\cref{tab:crossispresults,tab:crossretouchingresults,tab:crossdomain_nr}). Per-image tuning improves average PSNR over Default by 2.54~dB for ISP and 3.60~dB for retouching. In retouching, 15 of the 42 trained baseline results fall below Default (the unmodified input). SAKI's per-image mode applies the same quality prior directly to each test image. The predictor learns from these optimized settings and outperforms baselines trained on the same source images, suggesting that quality-based supervision transfers across collections. Neither MANIQA nor MUSIQ is used for tuning. Both assign higher scores to SAKI outputs, showing that the gains extend beyond the optimized quality objective. LangColor~\cite{mayer2025language} performs poorly on both tasks, consistent with a gap between text alignment and rendered quality.

\noindent\textbf{Qualitative results.}\label{sec:exp_qual_res}
Both SAKI modes better match the reference images in \cref{fig:qualitative}, reducing the wedding scene's yellow cast and improving flower colors and architectural contrast (more examples in the supplementary).

\begin{table}[t]
\setlength{\abovecaptionskip}{3pt}
\centering
\captionsetup{font=small,labelfont=bf}
\footnotesize
\renewcommand{\arraystretch}{1}
\setlength{\tabcolsep}{1.5pt}
\setlength{\aboverulesep}{0.4ex}
\setlength{\belowrulesep}{0.65ex}
\caption{User study. Preference shares (\%) from three-alternative forced-choice comparisons. The best result is shaded in \rankkey{rankfirst}{red} color.}
\label{tab:userstudy}
\begin{tabularx}{\columnwidth}{l@{\hspace{6pt}}l|>{\hsize=1.0\hsize\linewidth=\hsize\centering\arraybackslash}X>{\hsize=1.3\hsize\linewidth=\hsize\centering\arraybackslash}X>{\hsize=0.7\hsize\linewidth=\hsize\centering\arraybackslash}X}
\toprule
\textbf{Task} & \textbf{Test set} & {\fontsize{6}{7}\selectfont\textbf{Ours (per-image)}} & {\fontsize{6}{7}\selectfont\textbf{Exposure / Qin~\etal}} & {\fontsize{6}{7}\selectfont\textbf{CSRNet}} \\
\midrule
\multirow{3}{*}{\shortstack[l]{ISP\\rendering}} & FiveK & \rankA 57.20\% & 18.40\% & 24.40\% \\
 & HDR+ & \rankA 51.20\% & 16.60\% & 32.20\% \\
 & Overall & \rankA 54.20\% & 17.50\% & 28.30\% \\
\midrule
\multirow{4}{*}{\shortstack[l]{Photo\\retouching}} & FiveK & \rankA 54.80\% & 20.80\% & 24.40\% \\
 & HDR+ & \rankA 57.80\% & 23.20\% & 19.00\% \\
 & PPR10K & \rankA 72.20\% & 15.60\% & 12.20\% \\
 & Overall & \rankA 61.60\% & 19.87\% & 18.53\% \\
\bottomrule
\end{tabularx}
\end{table}

% Source: outputs/campaigns/user-study-2026-10 (protocol.md D10; formal/selection.md; pilot responses not analysed).
% Baselines = the two with the highest cross-domain mean raw PSNR per task (ISP: Exposure = WhiteBox-RL, CSRNet;
% retouching: Qin et al., CSRNet). Ours (per-image): ISP K = 100 (rerun-2026-10), retouching K = 25 (rerun-2026-09).
% 2026-11-15: per-test-set rows added from tables/supp/UserStudyDetails.tex (500 judgments per test set,
% 50 participants x 10 images); Overall rows are the previous two task totals (1,000 ISP / 1,500 retouching judgments).

\noindent\textbf{User study.}\label{sec:exp_user_study} We compared per-image SAKI with the two baselines with the highest cross-domain PSNR: Exposure and CSRNet (ISP), and Qin~\etal and CSRNet (retouching). Each was trained on a different dataset from the test image. Following EMOVIS~\cite{barber2026emovis} and prior works~\cite{zeng2022learning,ouyang2023rsfnet,he2020conditional}, we used a blind three-alternative forced-choice task~\cite{chen2018deep,jiang2021enlightengan,mantiuk2012comparison}. For each image, participants viewed three unlabeled outputs side by side and chose the rendition they would keep. We sampled 10 images uniformly per test set~\cite{kosugi2020unpaired,he2020conditional}. All 50 participants rated all 20 ISP and 30 retouching images. SAKI received 54.2\% and 61.6\% of choices, respectively (\cref{tab:userstudy}), exceeding each baseline on both tasks (Holm-corrected $p<0.005$~\cite{holm1979simple}). Details are provided in the supplementary.

\subsection{Ablation study}
\label{sec:exp_ablation}

\begin{table}[t]
\setlength{\abovecaptionskip}{3pt}
\centering
\captionsetup{font=small,labelfont=bf}
\footnotesize
\renewcommand{\arraystretch}{1}
\setlength{\tabcolsep}{3.5pt}
\setlength{\aboverulesep}{0.4ex}
\setlength{\belowrulesep}{0.65ex}
\caption{Ablation of the neutrality and highlight priors of the ISP objective (Eq.~\ref{eq:isp_objective})
in the per-image mode in PSNR (dB). The best, second, and third results are shaded by \rankkey{rankfirst}{red}, \rankkey{ranksecond}{orange}, and \rankkey{rankthird}{yellow}.}
\label{tab:ablation_loss}
\begin{tabularx}{\columnwidth}{>{\hsize=.75\hsize\linewidth=\hsize\centering\arraybackslash}X>{\hsize=.75\hsize\linewidth=\hsize\centering\arraybackslash}X|>{\hsize=1.1666667\hsize\linewidth=\hsize\centering\arraybackslash}X>{\hsize=1.1666667\hsize\linewidth=\hsize\centering\arraybackslash}X>{\hsize=1.1666667\hsize\linewidth=\hsize\centering\arraybackslash}X}
\toprule
$\mathcal{L}_{\mathrm{neutral}}$ & $\mathcal{L}_{\mathrm{clip}}$ & FiveK~\cite{bychkovsky2011learning} & HDR+~\cite{hasinoff2016burst} & Avg. \\
\midrule
 &  & 18.594 & 18.435 & 18.514 \\
\checkmark &  & \rankC 18.681 & \rankC 18.673 & \rankC 18.677 \\
 & \checkmark & \rankB 19.278 & \rankB 18.753 & \rankB 19.015 \\
\checkmark & \checkmark & \rankA 19.423 & \rankA 18.964 & \rankA 19.194 \\
\bottomrule
\end{tabularx}
\end{table}

% Source: reports/saki_benchmark/rerun-2026-10/isp_ablation.md, section "Prior terms: on / off and weights",
% camera-matrix base, filled 2026-10-21 from reports/saki_benchmark/isp_ablation.md (rerun-2026-10).
% FiveK clip-only cell (arm D2CAMAX_e0p01_w0p01_c0p1_cl1, n=492, 19.277581 / 10.560738) filled 2026-10-28.
% 2026-11-04: main text reports PSNR only; the $\Delta E_{00}$ columns were dropped (all four metrics in supp PenaltySweep).
% 2026-11-04: PSNR header row removed; the unit moved into the caption.
% Avg. = the report's "Cross-domain mean (FiveK, HDR+)" column (mean of the two test-set values).
% 2026-10-29: the ours row uses the 5-run mean of the main tables (formal run + repeats 2-5); ranks recomputed.

\begin{table}[t]
\setlength{\abovecaptionskip}{3pt}
\centering
\captionsetup{font=small,labelfont=bf}
\footnotesize
\renewcommand{\arraystretch}{1}
\setlength{\tabcolsep}{1.5pt}
\setlength{\aboverulesep}{0.4ex}
\setlength{\belowrulesep}{0.65ex}
\caption{Ablation of the optimizer and the evaluator of the per-image mode in PSNR (dB).
The upper block fixes RALI and replaces the optimizer, the middle block fixes gradient ascent with Adam and replaces RALI, and the last row is ours. The best, second, and third results are shaded by \rankkey{rankfirst}{red}, \rankkey{ranksecond}{orange}, and \rankkey{rankthird}{yellow}.}
\label{tab:ablation_opt_reward}
\begin{tabularx}{\columnwidth}{l|>{\centering\arraybackslash}X>{\centering\arraybackslash}X|>{\centering\arraybackslash}X>{\centering\arraybackslash}X>{\centering\arraybackslash}X}
\toprule
 & \multicolumn{2}{c|}{\textbf{ISP}} & \multicolumn{3}{c}{\textbf{Retouching}} \\
\textbf{Setting} & FiveK & HDR+ & FiveK & HDR+ & PPR10K \\
\midrule
CMA-ES~\cite{hansen2001cmaes} & \rankC 19.208 & \rankC 18.668 & 17.958 & 16.670 & 20.684 \\
TPE~\cite{bergstra2011tpe} & \rankB 19.228 & \rankB 18.684 & 17.664 & 16.111 & 20.710 \\
REINFORCE~\cite{williams1992reinforce} & 19.042 & 18.246 & 17.782 & 15.753 & 20.535 \\
\midrule
CLIP-IQA~\cite{wang2023exploring} & 17.281 & 16.151 & 19.149 & 16.453 & 19.223 \\
LIQE~\cite{zhang2023liqe} & 19.014 & 18.252 & \rankC 20.071 & \rankB 19.823 & \rankB 23.031 \\
LAION Aesthetics~\cite{schuhmann2022laion} & 16.677 & 15.780 & 19.736 & 18.284 & 20.630 \\
FGAesQ~\cite{yang2026finegrained} & 16.605 & 15.751 & 18.113 & 16.452 & 20.174 \\
NIMA~\cite{talebi2018nima} & 15.191 & 14.715 & 16.877 & 15.173 & 18.445 \\
TOPIQ (IAA)~\cite{chen2024topiq} & 15.404 & 14.903 & 17.583 & 15.715 & 18.980 \\
NIQE~\cite{mittal2012making} & 15.070 & 14.668 & 16.235 & 17.278 & 18.864 \\
ARNIQA~\cite{agnolucci2024arniqa} & 16.854 & 16.113 & 19.495 & 18.678 & 19.959 \\
NIMA (KonIQ)~\cite{talebi2018nima} & 17.946 & 16.821 & 19.958 & \rankC 19.637 & 20.837 \\
QualiCLIP+~\cite{agnolucci2024qualityclip} & 18.341 & 16.848 & \rankB 20.250 & 18.366 & \rankC 22.671 \\
TOPIQ (KonIQ)~\cite{chen2024topiq} & 18.109 & 16.971 & 19.916 & 19.478 & 20.757 \\
\midrule
Adam + RALI (Ours) & \rankA 19.423 & \rankA 18.964 & \rankA 20.553 & \rankA 20.394 & \rankA 23.534 \\
\bottomrule
\end{tabularx}
\end{table}

% Source: reports/saki_benchmark/rerun-2026-10/isp_ablation.md (ISP) and
% reports/saki_benchmark/retouching_ablation.md (retouching, rerun-2026-09). Filled 2026-10-21.
% 2026-10-29: the ours row uses the 5-run mean of the main tables (formal run + repeats 2-5); ranks recomputed.
% 2026-11-04: single column; the ours row merged into one separate last row; dataset cites dropped from the header (cited in Tab. 4 and the main tables).

% 2026-11-11: include NIMA, NIMA (AVA), TOPIQ (IAA) and NIQE from the
% registry-derived supplementary evaluator tables; MUSIQ variants and MANIQA
% remain in the supplementary evaluator comparison.
% 2026-11-12: NIMA (AVA) (pyiqa nima-vgg16-ava, same AVA aesthetics model as NIMA with a VGG16 backbone)
% removed; ARNIQA, NIMA (KonIQ), QualiCLIP+ and TOPIQ (KonIQ) added from reports/saki_benchmark/
% isp_ablation.md and retouching_ablation.md (raw PSNR, n = 492 / 384 / 2,286); ranks recomputed.

\begin{table}[t]
\setlength{\abovecaptionskip}{3pt}
\centering
\captionsetup{font=small,labelfont=bf}
\footnotesize
\renewcommand{\arraystretch}{1}
\setlength{\tabcolsep}{1.5pt}
\setlength{\aboverulesep}{0.4ex}
\setlength{\belowrulesep}{0.65ex}
\caption{Predictor backbone ablation. Each cell is the PSNR (dB) averaged over the
cross-domain train/test pairs. The best, second, and third results are shaded by \rankkey{rankfirst}{red}, \rankkey{ranksecond}{orange} and \rankkey{rankthird}{yellow}.}
\label{tab:ablation_arch}
\begin{tabularx}{\columnwidth}{l|>{\centering\arraybackslash}X>{\centering\arraybackslash}X}
\toprule
\textbf{Backbone} & {\scriptsize\textbf{ISP rendering}} & {\scriptsize\textbf{Photo retouching}} \\
\midrule
Lightweight CNN + MLP & 18.790 & \rankC 20.247  \\
Hybrid conv.--attention & 18.692 & 20.102 \\
Mamba-T~\cite{gu2024mamba} & 18.836 & \rankB 20.282  \\
ConvNeXt-S~\cite{liu2022convnet} & \rankB 19.115 & 19.879  \\
SwinV2-T~\cite{liu2022swinv2} & \rankA 19.191 & 19.977  \\
EfficientNetV2-S~\cite{tan2021efficientnetv2} (ours) & \rankC 19.005 & \rankA 20.780  \\
\bottomrule
\end{tabularx}
\end{table}

% Source: reports/saki_benchmark/rerun-2026-10/isp_d28.md and the retouching d28 report;
% cross-domain cells only. Filled 2026-10-21 from reports/saki_benchmark/{isp,retouching}_main.md.

\noindent\textbf{Prior terms.} Table~\ref{tab:ablation_loss} switches the neutrality and highlight priors of the ISP objective on and off. Each prior alone raises PSNR on both test sets, and the full objective is best on both. This matches the role the priors take in Sec.~\ref{sec:quality_guided_tuning}. A RAW input leaves white balance and exposure open, and the two priors help determine them.

\noindent\textbf{Optimizer.} The upper block of Table~\ref{tab:ablation_opt_reward} keeps RALI as the evaluator and replaces the optimizer with two black-box optimizers, CMA-ES~\cite{hansen2001cmaes} and TPE~\cite{bergstra2011tpe}, and with the score-function estimator REINFORCE~\cite{williams1992reinforce}. Gradient ascent performs best on every test set. It uses gradients of the coupled renderer parameters, whereas black-box optimizers infer their interactions from sampled scores and REINFORCE relies on noisy estimates (details in the supplementary).

\noindent\textbf{Evaluator.} The middle block of \cref{tab:ablation_opt_reward} keeps the optimizer and replaces RALI with eleven other quality models. RALI achieves the highest PSNR on every test set. The poor performance of CLIP-IQA, LAION Aesthetics, and FGAesQ, especially on ISP, is consistent with the failures in Fig.~\ref{fig:iqa_failure} (details in the supplementary).

\noindent\textbf{Predictor backbone.} Table~\ref{tab:ablation_arch} trains the predictor with six backbones on the same teacher targets. All six backbones outperform the strongest baseline in cross-domain average on both tasks, suggesting that the predictor's advantage is not specific to a particular choice of backbone architecture.

\subsection{Inference time}
\label{sec:exp_time}
On 50 FiveK test images with one NVIDIA RTX 5080, per-image parameter generation takes 15.72~s for ISP ($K=100$) and 1.154~s for retouching ($K=25$). The predictor takes 0.250~s and 0.049~s, respectively, giving speedups of about $63{\times}$ and $24{\times}$. Predictor timings include feature extraction and the base rendering required for ISP.
\section{Conclusion}
\label{sec:conclusion}

We presented SAKI, a zero-reference framework that tunes ISP and retouching parameters per image using a shared visual quality prior. Its Distilled Parameter Predictor replaces iterative tuning with a single forward pass. Both modes outperform the baselines in cross-domain averages on both tasks, supporting a shared quality criterion for scene-adaptive tuning across cameras and photo collections without target images from new domains.

\noindent\textbf{Limitations and future work.} SAKI's gradient-based tuning requires a differentiable path through the renderer; differentiable surrogates or hybrid continuous and discrete optimization could extend it to non-differentiable operations. While the fixed visual prior in the quality objective guides tuning toward shared preferences, customizing this prior could accommodate specific styles. 

% Extending SAKI to video would additionally require temporal consistency.
\section*{LLM Usage Statement}
We used Anthropic Claude models (Claude Opus and Claude Fable) through Claude Code and OpenAI GPT models (GPT-5.6 and GPT-6) through the Codex command-line tool as coding and writing assistants. In the research, these assistants wrote and revised the experiment code under the authors' specifications, including the implementations of main methods and evaluation scripts. They also assisted with literature search. The authors designed the method, the benchmark protocol, and all experiments, and every reported number comes from executed code rather than from model output. In writing the paper, the assistants drafted and revised text from the authors' outlines. The authors determined the content and every claim, and they reviewed and edited all text. No generative AI tool was used to create figures or images. The authors take full responsibility for the content of this paper.

{
    \small
    \bibliographystyle{ieeenat_fullname}
    \bibliography{main}
}

\end{document}

\maketitlesupplementary
\appendix
\renewcommand{\thetable}{S\arabic{table}}
\renewcommand{\thefigure}{S\arabic{figure}}
\renewcommand{\thealgorithm}{S\arabic{algorithm}}
\renewcommand{\theequation}{S\arabic{equation}}
% Float pages are filled from the top with a fixed gap, so several wide tables share one page.
\makeatletter
\setlength{\@dblfptop}{0pt}
\setlength{\@dblfpsep}{14pt plus 2pt}
\setlength{\@dblfpbot}{0pt plus 1fil}
\setlength{\@fptop}{0pt}
\setlength{\@fpsep}{14pt plus 2pt}
\setlength{\@fpbot}{0pt plus 1fil}
\setlength{\textfloatsep}{12pt plus 2pt minus 2pt}
\setlength{\dbltextfloatsep}{12pt plus 2pt minus 2pt}
\setcounter{dbltopnumber}{4}
% Flush pending floats; \clearpage after a run of float pages can leave a stale column height,
% so restore it to the full text height.
\newcommand{\suppflushfloats}{\clearpage\global\@colroom\@colht\global\vsize\@colht}
\makeatother
\ifdefined\suppTableStyle\else% Fixed supplementary table typography, matched to the rendered Table S20.
\newsavebox{\suppTableBox}
\newcommand{\suppTableStyle}{%
  \small
  \setlength{\tabcolsep}{6pt}%
  \renewcommand{\arraystretch}{1}%
  \setlength{\extrarowheight}{0pt}}
\newcommand{\suppTableSD}{\scriptsize}
% A constant scale reproduces S20's effective 7.2 bp type in every table.
\newcommand{\suppTableScale}{0.80325}
\captionsetup[table]{font=small,skip=3pt}
\fi
\section{Quality gap analysis}
\label{sec:supp_math}
\label{sec:supp_method_analysis}
This section derives the quality gap bound in \cref{M-sec:analysis}
and explains how its terms relate to SAKI's design.
\Cref{tab:supp_notation} summarizes the notation used throughout the
supplement.

A tuning framework's quality gap is bounded by agreement terms and a
search term. We place the human criterion $H$ and objective $J$ on a common
numerical scale. For input $\mathbf{x}$, the framework produces
$\mathbf{y}_{\mathcal{F}}=\mathcal{R}(\mathbf{x},\mathcal{F}(\mathbf{x}))$.
The highest objective value reachable by the renderer is
\begin{equation}
    \bar{J}(\mathbf{x})
    =\sup_{\mathbf{y}\in\mathcal{Y}(\mathbf{x})}J(\mathbf{y}).
    \label{eq:supp_evaluator_supremum}
\end{equation}

\paragraph{Decomposition.} Adding and subtracting the objective values
at the ideal and returned output images yields
\begin{equation}
    \begin{aligned}
    H(\mathbf{y}^{*})-H(\mathbf{y}_{\mathcal{F}})
    ={}&[H(\mathbf{y}^{*})-J(\mathbf{y}^{*})]\\
    &+[J(\mathbf{y}^{*})-J(\mathbf{y}_{\mathcal{F}})]\\
    &+[J(\mathbf{y}_{\mathcal{F}})-H(\mathbf{y}_{\mathcal{F}})].
    \end{aligned}
    \label{eq:supp_quality_decomposition}
\end{equation}
As defined in \cref{M-eq:goal}, $\mathbf y^*$ maximizes $H$ over
$\mathcal Y(\mathbf x)$, the outputs attainable by the fixed renderer.
Hence $J(\mathbf{y}^{*})\leq\bar{J}(\mathbf{x})$. Bounding the middle term
using this supremum and replacing the outer terms with their positive
parts gives the per-image bound in \cref{M-eq:gap_decomposition},
\begin{equation}
\begin{aligned}
\delta(\mathbf{x};\mathcal F)
&\leq (H(\mathbf y^*)-J(\mathbf y^*))_+
 +\bar J(\mathbf x)-J(\mathbf y_{\mathcal F})\\
&\quad+(J(\mathbf y_{\mathcal F})-H(\mathbf y_{\mathcal F}))_+\\
&=u(\mathbf x)+r(\mathbf x;\mathcal F)+o(\mathbf x;\mathcal F).
\end{aligned}
\label{eq:supp_pointwise_gap}
\end{equation}
The term $u$ measures how much the objective underrates the ideal
output, $r$ measures the returned output's shortfall from the best
reachable score, and $o$ measures how much the objective overrates the
returned output. All three terms are nonnegative. The bound holds for
any feasible framework, including supervised, per-image optimization
and distilled frameworks. Let $u_d$, $r_d(\mathcal{F})$ and
$o_d(\mathcal{F})$ denote their expectations under $p_d$. Taking
expectations and then the maximum over domains gives
\begin{equation}
    \Delta_d(\mathcal{F})
    \leq u_d+r_d(\mathcal{F})+o_d(\mathcal{F}),
    \qquad d\in\mathcal{T},
    \label{eq:quality_gap_bound}
\end{equation}
\begin{equation}
\max_{d\in\mathcal T}\Delta_d(\mathcal F)
\leq\max_{d\in\mathcal T}\{u_d+r_d(\mathcal F)+o_d(\mathcal F)\}.
\label{eq:supp_actual_worst_domain}
\end{equation}
The agreement and search terms are coupled through the returned image.
When the objective overrates this image,
$J(\mathbf y_{\mathcal F})\geq H(\mathbf y_{\mathcal F})$, the search
and overrating terms satisfy
$r+o=\bar J(\mathbf x)-H(\mathbf y_{\mathcal F})$.
In this regime, a higher objective score with unchanged human quality
reduces the search term while increasing the overrating term by the same amount.
This connects the two parts of SAKI's design. The visual quality
objective determines which outputs receive high scores, while per-image
optimization searches for parameters that produce those outputs
(\cref{M-sec:quality_guided_tuning,M-sec:per_image_opt}).

\begin{table*}[t]
\centering
\caption{Summary of the notation used in this supplement.}
\label{tab:supp_notation}
\suppTableStyle
\begin{lrbox}{\suppTableBox}\begin{tabular}{ll}
\toprule
Symbol & Meaning\\\midrule
$\mathcal R,\mathcal Y(\mathbf x)$ & Renderer mapping $\mathbf x$ and $\boldsymbol\theta$ to an sRGB image; set of output images reachable from $\mathbf x$.\\
$\boldsymbol\theta,\Theta$ & Renderer parameter vector and feasible set defined by its allowed ranges.\\
$H,Q,J$ & Expected human quality rating, frozen RALI score, tuning objective.\\
$\mathbf z,b_{\mathbf x}$ & Unconstrained variables and their bounded map to the parameters.\\
$\mathcal F,\delta$ & Tuning framework assigning parameters to each input; per-image quality gap $\delta=\max_{\mathbf y\in\mathcal Y(\mathbf x)}H(\mathbf y)-H(\mathbf y_{\mathcal F})$.\\
$\mathbf y^*,\mathbf y_{\mathcal F}$ & Ideal output image, a maximizer of $H$ over $\mathcal Y(\mathbf x)$, and output image of the framework.\\
$\bar J$ & Supremum of $J$ over feasible output images of this input.\\
$u,r,o$ & Agreement term at the ideal, search term, agreement term at the returned output image.\\
$p_d,\Delta_d,\mathcal T$ & Input distribution of domain $d\in\mathcal T$ and domain quality gap $\Delta_d=\mathbb E_{\mathbf x\sim p_d}[\delta]$; $\mathcal T$ is the set of domains.\\
$s,t,\mathcal D_s$ & Source domain with dataset $\mathcal D_s$ and target domain $t\neq s$.\\
$K$ & Number of updates per image.\\
$T,g_{\phi_s}$ & Teacher $T=\boldsymbol\theta_{\mathrm{teacher}}$ and source-trained predictor with weights $\phi_s$ learned on $\mathcal D_s$, both returning parameter vectors in $\Theta$.\\
\bottomrule
\end{tabular}\end{lrbox}
\scalebox{\suppTableScale}{\usebox{\suppTableBox}}
\end{table*}

\section{SAKI implementation details}
\label{sec:supp_impl}
This section specifies the components of SAKI described in the main
paper, namely the learned quality score, the output priors, the
renderer implementation, and teacher distillation.

\subsection{Learned quality score}
\label{sec:supp_reward}
We use the released RALI scorer~\cite{zhao2025reasoning} with its
official checkpoint. Its preprocessing, image encoder, PCA projection
and prototype-based scoring follow the official implementation, and all
weights remain frozen. We make two changes so that the score can guide
gradient-based tuning. First, the official implementation preprocesses
PIL images, so we reimplement the same resizing, cropping and
normalization (short side resized to 336, $336\times336$ center crop,
CLIP mean and standard deviation) on tensors with antialiased bicubic
interpolation.
Second, the official implementation computes scores without gradients,
so we enable backpropagation through the scorer and preprocessing,
which provides the gradient $\nabla_{\mathbf y}Q$ with respect to the
rendered image.

\subsection{Output priors}
\label{sec:supp_penalties}
\label{sec:supp_prior_tradeoff}

Let $\mathbf{y}$ denote the rendered sRGB image,
$\mathbf{y}^{\mathrm{lin}}$ its linear-light decoding, and $\Omega$ the
pixel set, with $|\Omega|$ pixels. For $c\in\{R,G,B\}$, corresponding
to red, green and blue, $y_c(p)\in[0,1]$ is the sRGB value of channel
$c$ at pixel $p$, and $y_c^{\mathrm{lin}}(p)$ is its decoded value.
Decoding uses the standard sRGB transfer function, with $f(y)=y/12.92$
for $y\leq0.04045$ and $f(y)=((y+0.055)/1.055)^{2.4}$ otherwise.

\paragraph{Neutrality prior.} The gray-edge hypothesis of color
constancy assumes that the average edge difference in a scene is
achromatic~\cite{vandeweijer2007edge}. We use this assumption as a
soft preference on the spatially averaged edge magnitudes in
linear-light RGB. The preference concerns aggregate channel
statistics, leaving individual pixel colors free. The log-ratio form
in \cref{M-eq:neutral_prior} compares relative channel strengths and
assigns equal penalties to a ratio and its reciprocal. Its weight
controls the trade-off between this preference and the learned quality
score, so the objective balances edge neutrality with the overall
appearance of the rendered image.

The penalty and its edge statistic are
\begin{equation}
\begin{aligned}
\mathcal{L}_{\mathrm{neutral}}(\mathbf{y})
&=\sum_{c\in\{R,B\}}\left(\log\frac{m_c(\mathbf{y})}{m_G(\mathbf{y})}\right)^2,\\
m_c(\mathbf{y})
&=\frac{1}{|\Omega_{\nabla}|}\sum_{p\in\Omega_{\nabla}}\left\|\nabla y_c^{\mathrm{lin}}(p)\right\|_2,
\end{aligned}
\label{eq:supp_neutral_prior}
\end{equation}
where $\nabla$ contains horizontal and vertical forward differences,
$\|\cdot\|_2$ is their Euclidean magnitude, and $\Omega_{\nabla}$
contains pixels with both forward neighbors. Its cardinality
$|\Omega_{\nabla}|$ normalizes the spatial mean. The green-channel
mean edge magnitude $m_G$ serves as the reference for $m_R$ and
$m_B$, and $\log$ denotes the natural logarithm. This specifies the
edge statistic in \cref{M-eq:neutral_prior}. For numerical stability,
a constant $10^{-12}$ is added inside the square root of the gradient
magnitude and $m_c$ is clamped below at $10^{-8}$.

\paragraph{Highlight prior.} We use the largest sRGB channel value
at each pixel to identify proximity to the output limit. This makes
the penalty sensitive to any channel approaching saturation,
including pixels whose overall luminance remains moderate. The
quadratic form in \cref{M-eq:clip_prior} contributes zero below the
threshold and increases progressively above it, concentrating the
penalty on the brightest channel values. This soft penalty expresses
a preference for highlight headroom while allowing the learned
quality score to favor bright content.

The penalty is
\begin{equation}
\begin{aligned}
\mathcal{L}_{\mathrm{clip}}(\mathbf{y})
&=\frac{1}{|\Omega|}\sum_{p\in\Omega}
\left(\frac{(\max_c y_c(p)-\tau)_{+}}{1-\tau}\right)^2,\\
\tau&=0.95.
\end{aligned}
\label{eq:supp_clip_prior}
\end{equation}
Here, $\max_c$ is taken over the three RGB channels and
$(a)_{+}=\max(a,0)$. The ISP objective subtracts these terms from
$Q(\mathbf{y})$ using global weights $\lambda_n=0.1$ and
$\lambda_c=1$.

The two priors supplement the learned score with explicit preferences
for chromatic balance and highlight headroom, using only the rendered
image. The ablation in \cref{M-tab:ablation_loss} evaluates their
individual and combined contributions, and
\cref{tab:supp_penalty_sweep} examines sensitivity to their weights.

\subsection{Renderer implementation}
\label{sec:supp_notation}
\label{sec:supp_algorithms}

\paragraph{Differentiable ISP implementation.} We use a differentiable implementation of
Infinite-ISP~\cite{bilal2025infinite}, optimizing the exposure,
red/blue WB gains and CCM entries in \cref{tab:supp_isp_maps}.
The default CCM $C_0$ is the camera's color matrix exposed by LibRaw,
with independent offsets for its nine entries.
Bayer noise reduction, color-space conversion, sharpening and
non-local-means denoising retain their Infinite-ISP defaults.
Local contrast enhancement remains disabled, as in the default
Infinite-ISP configuration.

The exposure and WB bounds provide reasonable adjustment ranges
around the camera defaults while keeping the gains positive.
Each CCM offset is limited to 0.25, following
LangColor's coefficient clipping level~\cite{mayer2025language}, to
keep the color transform near the camera matrix. The bounded maps
recover the default parameters at $\mathbf z=\mathbf 0$.

Following the straight-through estimation approach of
Bengio \etal~\cite{bengio2013estimating} and the backward pass
differentiable approximation of Athalye \etal~\cite{athalye2018obfuscated},
we retain quantization and rounding in the forward renderer and use
differentiable surrogates for backpropagation. For an exact
operation $q$ with input $v$ and a differentiable surrogate $s$, we
implement this rule through the stop-gradient construction
\begin{equation}
\widetilde q(v)=s(v)+\operatorname{stopgrad}(q(v)-s(v))
\label{eq:supp_ste}
\end{equation}
where $\operatorname{stopgrad}$ passes its argument forward and blocks
its gradient. The forward value is exactly $q(v)$ because the correction
term cancels $s(v)$. During backpropagation, the correction contributes
no gradient, leaving $Ds(v)$, the Jacobian of the surrogate $s$ at $v$.
Rounding uses $s(v)=v$, recovering the identity backward rule used in
VQ-VAE~\cite{oord2017neural}; lookup tables and quantized filter weights use their smooth
counterparts. Range clamps use their actual piecewise derivative.

\paragraph{Retouching chain implementation.} We adapt
Exposure's white-box filters~\cite{hu2018exposure} into a differentiable
retouching chain with the 32 parameters in \cref{tab:supp_ret_maps}.
The fixed chain applies exposure, WB, contrast, gamma, tone,
per-channel color curves and saturation in that order. The operators
follow Exposure's implementation, including luminance normalization
for WB, except for the tone and saturation modifications described below.

Let $\mathbf x$ denote the current RGB value at a pixel and $x\in[0,1]$
one of its channels. For tone, we use the smoothstep curve
$3x^2-2x^3$ employed by Brooks \etal~\cite{brooks2019unprocessing}
and control its strength with $s$, giving $(1-s)x+s(3x^2-2x^3)$.
This map is monotone for $s\in[-1,1]$, preserves the endpoints and
recovers the identity at $s=0$.
Saturation returns $L(\mathbf x)+q(\mathbf x-L(\mathbf x))$, where $q$
is the saturation factor and
$L(\mathbf x)=0.27x_R+0.67x_G+0.06x_B$ is the luminance.
RGB values are clamped to $[0,1]$ before contrast, gamma and color
curves, and after saturation. Automatic differentiation is applied
to these operators directly.

The exposure, WB and contrast ranges follow Exposure~\cite{hu2018exposure},
while the saturation range follows Kosugi and
Yamasaki~\cite{kosugi2020unpaired}. We set the gamma, tone-strength
and color-curve ranges to allow reasonable adjustments around
their neutral settings. The bounded maps recover the
default parameters at $\mathbf z=\mathbf 0$.
As in \cref{M-sec:per_image_opt}, each parameter is obtained from an
unconstrained variable, and the update is applied to these variables
$\mathbf z$ of \cref{alg:supp_teacher_algorithm} with
$\boldsymbol\theta=b_{\mathbf x}(\mathbf z)$, so the step sizes $\eta$
apply to $\mathbf z$.

\begin{table}[t]
\centering
\caption{Complete set of 12 ISP parameters. The default parameters are $e_0=1$, the as-shot white balance $\bar w_c$ and the camera matrix $C_0$. The green white-balance (WB) gain is fixed at one. The as-shot white balance is read from the DNG file and expressed as R/G and B/G gains.}
\label{tab:supp_isp_maps}

\suppTableStyle
\setlength{\tabcolsep}{3pt}
\begin{lrbox}{\suppTableBox}\begin{tabular}{l c l l}
\toprule
Control & Count & Map & Interval\\\midrule
Exposure & 1 & $e=e_0 3^{\tanh z}$ & $[e_0/3,3e_0]$\\
WB & 2 & $w_c=\bar w_ce^{0.7\tanh z_c}$ & $[\bar w_ce^{-0.7},\bar w_ce^{0.7}]$\\
CCM & 9 & $C_{ij}=C_{0,ij}+0.25\tanh z_{ij}$ & $[C_{0,ij}-0.25,C_{0,ij}+0.25]$\\
\bottomrule
\end{tabular}\end{lrbox}
\scalebox{\suppTableScale}{\usebox{\suppTableBox}}
\end{table}

\begin{table}[t]
\centering

\caption{Complete set of 32 retouching parameters. Intervals are stated before the normalization inside the operators, where the WB gains are normalized to preserve luminance and each channel's curve weights are divided by their sum. The 24 curve controls $a_{c,i}$ are eight positive segment weights per channel, with $c\in\{R,G,B\}$ and $i=0,\ldots,7$.}
\label{tab:supp_ret_maps}

\suppTableStyle
\begin{lrbox}{\suppTableBox}\begin{tabular}{l c l l}
\toprule
Control & Count & Map & Interval\\\midrule
Exposure (EV) & 1 & $v=3.5\tanh z$ & $[-3.5,3.5]$\\
White balance & 3 & $w_c=e^{0.5\tanh z_c}$ & $[e^{-0.5},e^{0.5}]$\\
Contrast & 1 & $k=\tanh z$ & $[-1,1]$\\
Gamma & 1 & $\gamma=e^{1.266\tanh z}$ & $[0.282,3.548]$\\
Tone curve & 1 & $s=\tanh z$ & $[-1,1]$\\
Color curves & 24 & $a_{c,i}=1+0.9\tanh z_{c,i}$ & $[0.1,1.9]$\\
Saturation & 1 & $q=1+\tanh z$ & $[0,2]$\\
\bottomrule
\end{tabular}\end{lrbox}
\scalebox{\suppTableScale}{\usebox{\suppTableBox}}
\end{table}

\begin{algorithm}[t]
\small
\caption{Per-image teacher and deployment}
\label{alg:supp_teacher_algorithm}
\begin{algorithmic}[1]
\Require Image $\mathbf x$, renderer $\mathcal R$, map $b_{\mathbf x}$, objective $J$, step sizes $\boldsymbol\eta$, number of updates $K$
\Ensure Renderer parameters $\boldsymbol\theta\in\Theta$ and rendered image $\mathbf y$
\Function{Tune}{$\mathbf x,\mathcal R,b_{\mathbf x},J,\boldsymbol\eta,K$}
    \State $\mathbf z\gets\mathbf 0$
    \State $\mathcal A\gets\Call{AdamInit}{\mathbf z,\boldsymbol\eta}$
    \For{$t=0,\ldots,K-1$}
        \State $\boldsymbol\theta\gets b_{\mathbf x}(\mathbf z)$
        \State $\mathbf y\gets\mathcal R(\mathbf x,\boldsymbol\theta)$
        \State $\mathbf g\gets\Call{Backward}{J(\mathbf y),\mathbf z}$
        \State $(\mathbf z,\mathcal A)\gets\Call{AdamAscent}{\mathbf z,\mathbf g,\mathcal A}$
    \EndFor
    \State $\boldsymbol\theta\gets b_{\mathbf x}(\mathbf z)$
    \State \Return $\boldsymbol\theta,\mathcal R(\mathbf x,\boldsymbol\theta)$
\EndFunction
\end{algorithmic}
\end{algorithm}

\subsection{Teacher distillation}
\label{sec:supp_predictor_transfer}
As in \cref{M-sec:predictor}, the teacher target is
$T(\mathbf x)=\boldsymbol\theta_{\mathrm{teacher}}(\mathbf x)
=\boldsymbol\theta_K(\mathbf x)\in\Theta$, returned by
\cref{alg:supp_teacher_algorithm}. The predictor output
$g_{\phi_s}(\mathbf x)\in\Theta$ is supplied directly to the renderer.
For both tasks, $\Theta$ is the feasible set defined by the allowed
parameter ranges in \cref{tab:supp_isp_maps,tab:supp_ret_maps}.

The regression loss $\mathcal L_{\mathrm{dist}}$ in
\cref{M-eq:predictor_distillation} compares these two renderer parameter
vectors using standardized smooth-$L_1$ regression. Standardization
prevents parameters with larger numerical scales from dominating the
loss. For each parameter $j$, we compute the mean $\mu_{s,j}$ and sample
standard deviation $\sigma_{s,j}$, clamped below at $10^{-6}$, across
the optimized teacher vectors
$\{T(\mathbf x)\mid\mathbf x\in\mathcal D_s^{\mathrm{tr}}\}$.
These statistics are estimated once and remain fixed for training,
validation and target domains.

The same statistics standardize the prediction and teacher target,
\begin{equation}
\begin{aligned}
\widetilde\theta_{\mathrm{pred},j}
&=\frac{g_{\phi_s}(\mathbf x)_j-\mu_{s,j}}{\sigma_{s,j}},\\
\widetilde\theta_{\mathrm{teacher},j}
&=\frac{T(\mathbf x)_j-\mu_{s,j}}{\sigma_{s,j}}.
\end{aligned}
\label{eq:supp_parameter_standardization}
\end{equation}
For a scalar standardized residual $u$, the smooth-$L_1$ penalty with
unit threshold is
\begin{equation}
\rho(u)=
\begin{cases}
\tfrac12u^2,& |u|<1,\\
|u|-\tfrac12,& |u|\geq1.
\end{cases}
\label{eq:supp_smooth_l1}
\end{equation}
The shared distillation loss is
\begin{equation}
\begin{aligned}
&\mathcal L_{\mathrm{dist}}\!\left(g_{\phi_s}(\mathbf x),T(\mathbf x)\right)\\
&=\frac1d\sum_{j=1}^{d}
\rho\!\left(
\widetilde\theta_{\mathrm{pred},j}
-\widetilde\theta_{\mathrm{teacher},j}
\right).
\end{aligned}
\label{eq:supp_distillation_regression}
\end{equation}
Here, $j$ indexes the $d$ parameters, with $d=12$ for ISP and $d=32$
for retouching. The loss is averaged over training images.
The mean of the same loss on
the source validation split selects the checkpoint.
The predictor training in \cref{alg:supp_predictor_algorithm} uses
this loss and the optimizer and schedules in
\cref{sec:supp_predictor_training}.

\begin{algorithm}[t]
\small
\caption{Distillation and predictor inference}
\label{alg:supp_predictor_algorithm}
\begin{algorithmic}[1]
\Require Source training and validation splits $\mathcal D_s^{\mathrm{tr}},\mathcal D_s^{\mathrm{val}}$, number of training epochs $E$, settings $\mathcal R,b_{\mathbf x},J,\boldsymbol\eta,K$, new input $\mathbf x_*$
\Ensure Predictor weights $\phi_s^*$, statistics $\boldsymbol\mu_s,\boldsymbol\sigma_s$, renderer parameters $\boldsymbol\theta_*\in\Theta$ and rendered image $\mathbf y_*$
\Statex \textbf{Teacher generation}
\ForAll{$\mathbf x\in\mathcal D_s^{\mathrm{tr}}\cup\mathcal D_s^{\mathrm{val}}$}
    \State $(T(\mathbf x),\_)\gets\Call{Tune}{\mathbf x,\mathcal R,b_{\mathbf x},J,\boldsymbol\eta,K}$
\EndFor
\State $(\boldsymbol\mu_s,\boldsymbol\sigma_s)\gets\Call{FitStats}{T,\mathcal D_s^{\mathrm{tr}}}$
\Statex \textbf{Predictor training}
\State $(\phi_s,\mathcal O)\gets\Call{InitializePredictor}{}$
\State $v_{\mathrm{best}}\gets+\infty$
\For{$e=1,\ldots,E$}
    \State $(\phi_s,\mathcal O)\gets\Call{TrainEpoch}{\phi_s,\mathcal O,\mathcal D_s^{\mathrm{tr}},e}$
    \State $v\gets\Call{ValidationLoss}{g_{\phi_s},T,\mathcal D_s^{\mathrm{val}}}$
    \If{$v<v_{\mathrm{best}}$}
        \State $v_{\mathrm{best}}\gets v$; $\phi_s^*\gets\Call{Copy}{\phi_s}$
    \EndIf
\EndFor
\Statex \textbf{Predictor inference}
\State $\boldsymbol\theta_*\gets g_{\phi_s^*}(\mathbf x_*)$
\State \Return $\phi_s^*,\boldsymbol\mu_s,\boldsymbol\sigma_s,\boldsymbol\theta_*,\mathcal R(\mathbf x_*,\boldsymbol\theta_*)$
\end{algorithmic}
\end{algorithm}

\section{Datasets and splits}
\label{sec:supp_data}

This section details the data protocol summarized in
\cref{M-sec:exp_settings}.

\subsection{FiveK}
\label{sec:supp_data_fivek}

For the ISP task, the ground truth is an expert-C PNG generated from the
expert's ProPhoto-RGB TIFF using a full ICC color-space conversion to
sRGB. This conversion comprises ROMM linearization, conversion to XYZ
with Bradford D50$\to$D65 adaptation, and sRGB companding. Following
AdaInt~\cite{yang2022adaint}, the image is resized to a short side of 480
while preserving its aspect ratio. For the retouching task, the ground
truth is the corresponding 480p expert-C JPEG provided by
Zeng~\etal~\cite{zeng2022learning}.

Of the 5,000 RAW files, Infinite-ISP cannot process 101 due to
unsupported bit depths, unsupported Bayer patterns, non-Bayer sensors,
or decoding failures. We exclude these images from both tasks for all
methods. Consequently, our FiveK results are not directly comparable
with those reported in the original papers.

\subsection{HDR+}
\label{sec:supp_data_hdrplus}

\paragraph{Input and ground truth.} HDR+~\cite{hasinoff2016burst}
contains 3,640 bursts comprising 28,461 frames. For each burst, we use
\texttt{merged.dng}, the Bayer DNG produced after alignment and merging
but before finishing, as the input.
The officially released finished output, \texttt{final.jpg}, serves as
the ground truth.

\paragraph{Zoom exclusion.} Following the alignment filtering used in
prior HDR+ work~\cite{liang2021cameranet,wang2021realtime}, we exclude
bursts whose finished outputs are digitally zoomed crops of the inputs.
For each pair, we register the ISP output at the default parameters to
the finished output at 480p, fitting per-axis scale and translation.
Bursts with estimated magnification outside $[1/1.05, 1.05]$ are
excluded, removing 180 of the 3,640 bursts. This threshold lies within
a gap in the magnification distribution, between the maximum retained
value of 1.018 and the minimum excluded value of 1.075.

\paragraph{Retouching input.} For retouching, we generate a neutral
sRGB rendering from the same active sensor area used
for ISP. We apply camera white balance with auto-brightening disabled,
use LibRaw's default sRGB output, which combines sRGB primaries with
a BT.709 transfer curve, and downsample with
LANCZOS to a short side of 480 pixels.
% Verified against scripts/stages/stage35/build_hdrplus_neutral_demosaic.py.

\paragraph{Comparability.} Prior work uses different subsets of HDR+.
For example, LLF-LUT~\cite{zhang2023lookup} uses 922 images whose
identifiers cannot be mapped back to the original HDR+ burst names.
These differences, together with our exclusion rule, prevent direct
comparison between our HDR+ results and any published HDR+ table.

\subsection{PPR10K}
\label{sec:supp_data_ppr10k}

We use the official 360p \texttt{source} TIFF images, preserving their
native 16-bit precision throughout processing, and the
\texttt{target\_a} retouched images, one of the three retoucher versions,
following Kosugi~\cite{kosugi2024pgianilut}.
As for FiveK and HDR+, we compute metrics over the full frame without
human-region masks. Our results are therefore not comparable with those
obtained using the mask-weighted protocol of PPR10K.

\subsection{Split construction}
\label{sec:supp_data_split}

For FiveK, we adopt the 4,500/500 training/test split of
AdaInt~\cite{yang2022adaint}. After the exclusion in
\cref{sec:supp_data_fivek}, 4,407 training and 492 test images remain. We randomly select 10\% of
these training images as the validation split, so the training,
validation and test splits contain 3,966, 441 and 492 images,
respectively.

Random per-sample splitting would introduce data leakage in both PPR10K
and HDR+~\cite{saeb2017need,roberts2017cross,kapoor2023leakage}. We therefore
retain the official group-disjoint training/test split of PPR10K and select the validation split from the training pool by whole groups.
The training, validation and test splits contain 1,220, 136 and 325
groups, respectively.

In HDR+, consecutive bursts captured by the same phone often depict the
same scene. We therefore split at the capture-session level, defining a
session as \texttt{\textless device\textgreater:\textless
date\textgreater}. The 3,460 retained bursts belong to 433 sessions.
We assign these sessions through camera-stratified
sampling with a target ratio of about 78/11/11\% of bursts, so the
training, validation and test splits contain 2,700, 376 and 384
bursts from 225, 98 and 110 sessions, respectively. In each split, the proportion of images from each camera differs by
less than 2 percentage points from its proportion in the full pool.

\subsection{Cross-domain image distributions}
\label{sec:supp_crossdomain}

The distribution analysis in \cref{M-fig:crossdomain} of the main paper
motivates the use of a shared quality criterion for sRGB images from
FiveK, HDR+ and PPR10K. Although input distributions differ across datasets, expert
or ground-truth images exhibit greater overlap in entropy and luminance
standard deviation. This observation suggests a shared component of
visual preference.

\paragraph{Statistics and distance.} For an sRGB image, we define the luminance of pixel $p$ as
$l(p)=0.2126R(p)+0.7152G(p)+0.0722B(p)$, where $R(p)$, $G(p)$ and
$B(p)$ are its encoded channel values scaled to $[0,1]$. We compute the
population standard deviation of $l$ over all pixels and its entropy as
$-\sum_{b:q_b>0}q_b\log_2 q_b$, where $q_b$ is the fraction of pixels
whose $l$ falls in bin $b$ of 256 equal-width bins on $[0,1]$.

For each dataset, we fit a two-dimensional Gaussian to
$(\mathrm{entropy},\log_{10}\mathrm{std})$ using the sample covariance.
For means $\boldsymbol\mu_a,\boldsymbol\mu_b$ and covariances
$\Sigma_a,\Sigma_b$, the displayed distance is
\begin{equation}
\begin{aligned}
D^2={}&\|\boldsymbol\mu_a-\boldsymbol\mu_b\|_2^2\\
&+\operatorname{tr}\!\left(\Sigma_a+\Sigma_b
-2(\Sigma_a^{1/2}\Sigma_b\Sigma_a^{1/2})^{1/2}\right).
\end{aligned}
\end{equation}
We report $D$, the Gaussian 2-Wasserstein/Fr\'echet
distance~\cite{dowson1982frechet}. 
From the inputs to the ground truths, $D$ decreases from 0.38 to 0.13
between FiveK and HDR+; from 0.43 to 0.05 between FiveK and PPR10K; and
from 0.69 to 0.11 between PPR10K and HDR+. Averaged over the three
pairs, $D$ decreases from 0.50 to 0.10, a reduction of about 81\%. This
convergence, despite distinct input distributions, suggests a shared component of visual preference across domains.

\FloatBarrier
\ifdefined\suppTableStyle\else% Fixed supplementary table typography, matched to the rendered Table S20.
\newsavebox{\suppTableBox}
\newcommand{\suppTableStyle}{%
  \small
  \setlength{\tabcolsep}{6pt}%
  \renewcommand{\arraystretch}{1}%
  \setlength{\extrarowheight}{0pt}}
\newcommand{\suppTableSD}{\scriptsize}
% A constant scale reproduces S20's effective 7.2 bp type in every table.
\newcommand{\suppTableScale}{0.80325}
\captionsetup[table]{font=small,skip=3pt}
\fi
\section{Baseline selection and adaptation}
\label{sec:supp_baselines}

This section provides further details of the baseline protocol described
in \cref{M-sec:exp_baselines}.

\subsection{Adaptation}
\label{sec:supp_baselines_porting}

Each adaptation retains the original method's network, loss and training
algorithm while replacing its outputs with the parameters of the shared
renderer, with 12 entries for ISP and 32 for retouching,
except for the renderer-specific changes described below.
Methods that take an image as input receive the renderer output at the
default parameters for ISP and the input sRGB image for retouching. Settings not stated in the
original papers follow the official implementations. All methods are trained on our training split, and we select the
checkpoint with the lowest validation loss. Following the original methods, we randomly divide the training split into
an input half and a style half for the three unpaired methods. The
targets in the style half define the target distribution.

\paragraph{CSRNet.} CSRNet~\cite{he2020conditional} uses a three-layer
convolutional network to predict a condition vector that modulates a
per-pixel base network. We replace the modulation layers and base
network with a single linear layer that predicts parameters for the
shared renderer, which performs the image transformation. The base
network is itself a per-pixel renderer, so this change only swaps the
renderer, while the condition network that adapts to each image is kept. 
Remaining settings follow the original paper and official implementation.

\paragraph{Qin et al.} Qin \etal~\cite{qin2022attention} predict 32 ISP
hyperparameters from a RAW image using five encoders and a
multi-attention path, trained through a frozen proxy ISP. As no code is
released, we implement the architecture described in the paper with 12
or 32 outputs. Training backpropagates through our shared renderer,
which replaces the learned proxy ISP. Remaining settings follow
the original paper.

\paragraph{PQDynamicISP.}
PQDynamicISP~\cite{yoshimura2024pqdynamicisp}, for which no code is
released, encodes the input at $224{\times}224$ and uses a sequential
controller to predict the settings of its ISP. We use one controller
step per parameter group of our renderer, three for ISP and seven for
retouching. Local control and the denoiser are removed, because they would 
change the renderer. The sequential controller, the contribution of the 
method, is kept. Remaining settings follow the original paper.

\paragraph{Harmonizer.} Harmonizer~\cite{ke2022harmonizer} uses a cascade
of prediction heads on an EfficientNet-B0 backbone to regress one
parameter per filter. We use one head per parameter group, three for
ISP and seven for retouching, with each head predicting all parameters
in its group, so the cascade follows the stages of our renderers. As the
trainer for the enhancement variant is not released, we follow the
released harmonization trainer. Each stage is supervised against the
final target rather than the per-stage targets of the original method,
which exist only because its inputs are synthesized from the target.
Remaining settings follow the original paper and official implementation.

\paragraph{Zeng et al.} The unpaired method of Zeng \etal~\cite{zeng2022learning} trains a small
CNN that predicts weights to blend three basis 3D LUTs under a WGAN-GP
critic, with a pixel loss that keeps the output close to the input. We replace the three basis LUTs with three learnable
basis parameter vectors, so the CNN blends parameter vectors as
it blended LUTs. We remove the total variation and monotonicity terms,
which are defined on the LUT lattice and have no counterpart for
parameter vectors. Remaining settings follow the original paper and
official implementation.

\paragraph{Kosugi and Yamasaki.} Kosugi and
Yamasaki~\cite{kosugi2020unpaired} train a policy that selects one of
33 levels for each of 12 Lightroom parameters from a $64{\times}64$
image. Training uses advantage actor-critic with a WGAN-GP critic and a
reward that also penalizes deviation from the input. We replace the 12
Lightroom parameters with the 12 or 32 renderer parameters, each still
quantized into 33 levels, so the policy and its action space keep their
original form. Remaining settings follow the original paper and official
implementation.

\paragraph{Exposure.} Exposure~\cite{hu2018exposure} is a reinforcement
learning agent that selects one of eight filters and its parameters at
each of five steps, trained using actor-critic against a WGAN critic.
Its contribution lies in this decision mechanism, which we preserve
when replacing its filters with the parameter groups of our renderers.
These groups comprise exposure, white balance and the color matrix for
ISP, and the seven filters in the retouching chain. Remaining settings
follow the original paper and official implementation.

\subsection{Excluded methods}
\label{sec:supp_baselines_excluded}

We include a method only when its tuning framework is the contribution and
it can be adapted to the shared renderer without removing or replacing a
framework component (\cref{M-sec:exp_baselines}). The main reasons a
method fails this criterion are as follows.

\paragraph{Output representation.} Some methods contribute the output
representation itself. HDRNet~\cite{gharbi2017deep} relies on a
bilateral grid with guided slicing, and
Zero-DCE~\cite{guo2020zeroreference} estimates per-pixel curve maps.
Replacing these outputs with the shared parameter vector would remove
the central contribution, and the same holds for LUT methods whose
contribution is the lattice design and for later curve and local
filter variants.

\paragraph{Pixel generators.} Methods such as
CycleGAN~\cite{zhu2017unpaired}, EnlightenGAN~\cite{jiang2021enlightengan}
and neural ISPs that replace the pipeline~\cite{ignatov2020replacing}
generate output pixels directly and expose no parameter vector to replace.

\paragraph{Unavailable supervision.} Some methods require signals that our
datasets cannot provide or that are unavailable at test time.
DynamicISP~\cite{yoshimura2023dynamicisp} is trained with downstream
detection losses, RL-SeqISP~\cite{sun2024rlseqisp} accesses a ground-truth
metric at test time, and JarvisArt~\cite{lin2025jarvisart} relies on user
instructions and recorded tool parameters.

\paragraph{Single-module methods.} Illuminant estimators such as
FC4~\cite{hu2017fc4} adjust only white balance and are trained with
measured illuminant labels.

\subsection{LangColor settings}
\label{sec:supp_baselines_langcolor}

\emph{LangColor (original)} follows the optimization settings in the
paper~\cite{mayer2025language}. It optimizes a $3{\times}3$ color matrix
for each image, with six free off-diagonal entries and rows that sum to
one. Optimization uses Adam with a step size of $2{\times}10^{-3}$ for
1,000 steps, clipping the off-diagonal entries to $[-0.25, 0.25]$ after each step.

\emph{LangColor (our space)} optimizes all 12 ISP or 32 retouching
parameters. For ISP, it uses 100 steps with a step size of 0.01 for
exposure and white balance and 0.1 for the CCM. For retouching, it uses
25 steps with a step size of 0.01. Initialization and bounded maps match
SAKI, but the objective consists solely of the text score, without
either output prior. Both versions use the authors' two-prompt
formulation, with ``A high-quality professional photo.'' as the positive
prompt and ``A low-quality amateur photo.'' as the negative prompt.
The score uses the two-prompt softmax in their Eq.~5 ($\alpha = 1$).
Following the paper, the text score uses the OpenCLIP ViT-B/32 model
with \texttt{laion2b\_s34b\_b79k} weights.

\FloatBarrier
\section{Predictor backbones}
\label{sec:supp_predictor}

This section describes the six backbones compared in
\cref{M-tab:ablation_arch}. Three are pretrained image classifiers from
\texttt{timm}; the remaining three are small networks that we design
and train from scratch. All six use the same input interface,
regression targets and loss, and differ in the image encoder,
statistics fusion and training procedure.

\subsection{Shared interface}
\label{sec:supp_predictor_interface}

Each predictor takes an image and a vector of global image statistics
and returns a renderer parameter vector
$g_{\phi_s}(\mathbf x)\in\Theta$, with 12 entries for ISP or 32 for
retouching, following \cref{M-sec:predictor}. The image input is the
renderer output at the default parameters for ISP and the input sRGB
image for retouching. From-scratch backbones use a $64{\times}64$ input, and pretrained backbones use
their native resolutions, $224{\times}224$ for ConvNeXt-S and SwinV2-T
and $300{\times}300$ for EfficientNetV2-S. All are obtained from the same image using bilinear
interpolation.

For ISP, statistics are computed on the black-level corrected Bayer
plane. For each of the four
CFA positions, we compute the 1st, 5th, 25th, 50th, 75th, 95th and
99th percentiles and the mean. These are followed by the gray-world
ratios $R/G$ and $B/G$ and the normalized bit depth, giving 35 values
in total. For retouching, statistics are computed on the input sRGB image. For
each color channel and for luma, they include the mean, standard
deviation and the same seven percentiles, followed by the gray-world
ratios, fractions of dark and bright pixels, 5th to 95th percentile
luma range, chroma magnitude and colorfulness measure, giving 43 values
in total.

\ifdefined\suppTableStyle\else% Fixed supplementary table typography, matched to the rendered Table S20.
\newsavebox{\suppTableBox}
\newcommand{\suppTableStyle}{%
  \small
  \setlength{\tabcolsep}{6pt}%
  \renewcommand{\arraystretch}{1}%
  \setlength{\extrarowheight}{0pt}}
\newcommand{\suppTableSD}{\scriptsize}
% A constant scale reproduces S20's effective 7.2 bp type in every table.
\newcommand{\suppTableScale}{0.80325}
\captionsetup[table]{font=small,skip=3pt}
\fi
\begin{table*}[t]

\centering

\caption{Overview of the predictor backbones. Feature denotes the dimension of the image feature supplied to the fusion head. Typewriter text indicates \texttt{timm} model names.}
\label{tab:supp_predictor_backbones}
\suppTableStyle
\begin{lrbox}{\suppTableBox}\begin{tabular}{l|l|l|c|c}
\toprule
\textbf{Backbone} & \textbf{Image encoder} & \textbf{Initialization} & \textbf{Input} & \textbf{Feature} \\
\midrule
Lightweight CNN + MLP & 3 conv.\ layers & random & $64^2$ & 64 \\
Hybrid conv.--attention & conv.\ stem + 3 Transformer layers & random & $64^2$ & 128 \\
Mamba-T & patch embedding + 4 Mamba blocks & random & $64^2$ & 128 \\
ConvNeXt-S~\cite{liu2022convnet} & \texttt{convnext\_small} & ImageNet-22k & $224^2$ & 768 \\
SwinV2-T~\cite{liu2022swinv2} & \texttt{swinv2\_cr\_tiny\_ns\_224} & ImageNet-1k & $224^2$ & 768 \\
EfficientNetV2-S~\cite{tan2021efficientnetv2} & \texttt{tf\_efficientnetv2\_s} & ImageNet-21k & $300^2$ & 1280 \\
\bottomrule
\end{tabular}\end{lrbox}
\scalebox{\suppTableScale}{\usebox{\suppTableBox}}
\end{table*}

\subsection{Pretrained backbones}
\label{sec:supp_predictor_pretrained}

We remove the classification layers of ConvNeXt-S~\cite{liu2022convnet},
SwinV2-T~\cite{liu2022swinv2} and
EfficientNetV2-S~\cite{tan2021efficientnetv2} to obtain globally pooled
image features (\cref{tab:supp_predictor_backbones}). Images are
normalized using the mean and standard deviation of the pretraining
data.  The statistics are processed by a two-layer MLP with
64 units and ReLU. The pooled image feature and 64-dimensional
statistics feature are concatenated, normalized with LayerNorm and
mapped to the output by an MLP with two hidden layers of 256 units and
GELU. The entire network, including the backbone, is fine-tuned.

\subsection{From-scratch backbones}
\label{sec:supp_predictor_scratch}

\paragraph{Lightweight CNN + MLP.} The image branch contains three
$3{\times}3$ convolutions with 16, 32 and 64 channels, each followed by
ReLU. The first two also use $2{\times}2$ max pooling, while the last
uses global average pooling to produce a 64-dimensional feature. The
statistics branch is a two-layer MLP with 64 units and ReLU. The two
features are concatenated and mapped to the output by an MLP with
hidden widths of 128 and 64 and ReLU activations.

\paragraph{Hybrid convolution and attention.} A convolutional stem
with two stride-2 $3{\times}3$ convolutions, with 32 and 128 channels,
reduces the $64{\times}64$ image to a $16{\times}16$ grid of
128-dimensional tokens. Each convolution uses batch normalization and
ReLU. A linear projection of the statistics provides an additional
class token, and a learned position embedding is added to all 257
tokens. The sequence is processed by three pre-norm Transformer encoder
layers with four heads, an MLP width of 256 and GELU. The class token
is normalized with LayerNorm and mapped to the output by an MLP with
hidden widths of 128 and 64 and ReLU activations. The statistics thus
enter every attention layer through the class token.

\paragraph{Mamba-T.} The $64{\times}64$ image is divided into
$8{\times}8$ patches, and each patch is linearly embedded as a
128-dimensional token. The 64 tokens form a sequence in raster order. Four pre-norm residual
Mamba blocks~\cite{gu2024mamba}, with state size 16, convolution width
4 and expansion factor 2, process the sequence. After a final LayerNorm,
the tokens are averaged and concatenated with a 128-dimensional
statistics feature from a two-layer MLP. An MLP with hidden widths of
128 and 64 and ReLU activations maps the combined feature to the output.

\subsection{Training}
\label{sec:supp_predictor_training}

For each source dataset, teacher targets are generated by the per-image mode on its training and validation images, using the
main paper's settings. The five EfficientNetV2-S predictor seeds share these
targets and the fixed training/validation split. Each seed determines
the mini-batch order and the initialization of layers not initialized from pretrained weights.

All backbones predict renderer parameters in $\Theta$ and regress the
same optimized teacher parameter vectors using the standardized smooth-$L_1$
loss in \cref{eq:supp_distillation_regression}.
We select the checkpoint with the lowest validation loss
on the validation split of the source dataset. From-scratch backbones use
Adam with a constant learning rate of $10^{-3}$. Pretrained backbones use AdamW with weight decay
0.05 and batch size 32 (24 for ConvNeXt-S), with two warm-up epochs
followed by cosine learning rate decay from $10^{-4}$ to
$3{\times}10^{-5}$. For ISP, from-scratch backbones are trained for
400 epochs and pretrained backbones for 100 epochs. For retouching,
all backbones are trained for 200 epochs.

\FloatBarrier
\ifdefined\suppTableStyle\else% Fixed supplementary table typography, matched to the rendered Table S20.
\newsavebox{\suppTableBox}
\newcommand{\suppTableStyle}{%
  \small
  \setlength{\tabcolsep}{6pt}%
  \renewcommand{\arraystretch}{1}%
  \setlength{\extrarowheight}{0pt}}
\newcommand{\suppTableSD}{\scriptsize}
% A constant scale reproduces S20's effective 7.2 bp type in every table.
\newcommand{\suppTableScale}{0.80325}
\captionsetup[table]{font=small,skip=3pt}
\fi
\section{Evaluation details}
\label{sec:supp_evaluation}

This section details the evaluation protocol of \cref{M-sec:exp_metrics}.

\subsection{Aggregation and repeated runs}
\label{sec:supp_protocol}
For an image metric $M$ evaluated on a target test set $\mathcal D_t$
of size $n_t$, the reported cell value is
\begin{equation}
\widehat M_{s\to t}=\frac1{n_t}\sum_{\mathbf x\in\mathcal D_t}
M(\mathbf y_{\mathcal F_s}(\mathbf x),\mathbf y_{\mathrm{ref},t}(\mathbf x)).
\end{equation}
For no-reference metrics, the reference argument is omitted. The cross-domain average is the
arithmetic mean over all cross-domain train/test pairs, two for ISP and
six for retouching. For training-free methods, the result on a test set
does not depend on the training set, so their average equals the mean
over the test sets.

For the five runs of the per-image mode or the five predictor seeds
(\cref{M-sec:exp_metrics}), let $a_j$ denote an
image-averaged cell value. We report $\bar a=\sum_{j=1}^5a_j/5$ and
the sample standard deviation $\sqrt{\sum_j(a_j-\bar a)^2/4}$. For an
average column, we first average the domain pairs within each run or
seed and then compute these statistics.

\subsection{Full-reference metrics}
\label{sec:supp_metrics}

The four full-reference metrics compare each output image $\mathbf{y}$
with the ground truth $\mathbf{g}$ from its test set. Scores are computed
per image and averaged over the test split. Images are read on a
$[0,255]$ scale, preserving fractional values for 16-bit references such
as those of PPR10K.

\paragraph{PSNR.} The mean squared error is computed over all $N$ pixels and three color
channels, giving
\begin{equation}
    \begin{aligned}
    \mathrm{PSNR}(\mathbf{y},\mathbf{g}) &= 10\log_{10}\frac{255^{2}}{\mathrm{MSE}(\mathbf{y},\mathbf{g})},\\
    \mathrm{MSE}(\mathbf{y},\mathbf{g}) &= \frac{1}{3N}\sum_{i=1}^{N}\sum_{c=1}^{3}\left(y_{i,c}-g_{i,c}\right)^{2}.
    \end{aligned}
\end{equation}

\paragraph{SSIM.} For local windows $\mathbf{u}$ and $\mathbf{v}$ at corresponding
positions in $\mathbf{y}$ and $\mathbf{g}$, respectively,
\begin{equation}
    \mathrm{SSIM}(\mathbf{u},\mathbf{v}) =
    \frac{(2\mu_{u}\mu_{v}+C_{1})(2\sigma_{uv}+C_{2})}{(\mu_{u}^{2}+\mu_{v}^{2}+C_{1})(\sigma_{u}^{2}+\sigma_{v}^{2}+C_{2})},
\end{equation}
with $C_{1}=(0.01\cdot255)^{2}$ and
$C_{2}=(0.03\cdot255)^{2}$~\cite{wang2004image}. We use the
\texttt{scikit-image} implementation with its default settings. Scores are averaged over window positions within each
channel and then over the three channels.

\paragraph{$\Delta E_{00}$.} Both images are converted from sRGB through linear RGB and CIE XYZ
under the D65 white point to CIELAB. The per-pixel CIEDE2000
difference~\cite{sharma2005ciede2000} is
\begin{equation}
    \begin{aligned}
    \Delta E_{00}^{2} ={}& \left(\frac{\Delta L'}{k_{L}S_{L}}\right)^{2}
    + \left(\frac{\Delta C'}{k_{C}S_{C}}\right)^{2}
    + \left(\frac{\Delta H'}{k_{H}S_{H}}\right)^{2}\\
    &+ R_{T}\frac{\Delta C'}{k_{C}S_{C}}\frac{\Delta H'}{k_{H}S_{H}},
    \end{aligned}
\end{equation}
where $\Delta L'$, $\Delta C'$ and $\Delta H'$ are the lightness, chroma and hue differences, $S_{L}$,
$S_{C}$, $S_{H}$ and the rotation term $R_{T}$ follow Sharma~\etal~\cite{sharma2005ciede2000}, and
$k_{L}=k_{C}=k_{H}=1$. The image score is the mean of the per-pixel differences.

\paragraph{LPIPS.} Let $\hat{\mathbf{y}}^{l}$ and $\hat{\mathbf{g}}^{l}$ denote the
channel-normalized activations at layer $l$ of a pretrained network. Then
\begin{equation}
    \mathrm{LPIPS}(\mathbf{y},\mathbf{g}) = \sum_{l}\frac{1}{H_{l}W_{l}}\sum_{h,w}
    \left\lVert \mathbf{w}_{l}\odot\left(\hat{\mathbf{y}}^{l}_{hw}-\hat{\mathbf{g}}^{l}_{hw}\right)\right\rVert_{2}^{2},
\end{equation}
where $\mathbf{w}_{l}$ denotes the learned channel
weights~\cite{zhang2018unreasonable}. We use the AlexNet backbone with
v0.1 weights, loaded through pyiqa from
\texttt{LPIPS\_v0.1\_alex-df73285e.pth}.

\subsection{No-reference metrics}
\label{sec:supp_nr_metrics}
We evaluate MANIQA~\cite{yang2022maniqa} and MUSIQ~\cite{ke2021musiq}. Both metrics
use only the rendered output, with higher scores indicating better
quality. They are computed using pyiqa~0.1.15 with default settings and
KonIQ-10k weights, \texttt{ckpt\_koniq10k.pt} for MANIQA and
\texttt{musiq\_koniq\_ckpt-e95806b9.pth} for MUSIQ. Each saved 8-bit
output image is read at its native resolution. MANIQA averages scores
over 20 crops of $224{\times}224$ pixels at evenly spaced grid
positions, without random sampling. MUSIQ combines the native image
with two resized copies whose longer sides are 224 and 384 pixels.

\subsection{Ablation settings}
\label{sec:supp_ablation_settings}

\begin{table}[t]

\centering

\caption{Implementations and weights of the evaluators in \cref{tab:supp_eval_isp,tab:supp_eval_retouching}. Typewriter text indicates pyiqa~0.1.15 model names.}
\label{tab:supp_evaluator_sources}
\suppTableStyle
\setlength{\tabcolsep}{5pt}%
\begin{lrbox}{\suppTableBox}\begin{tabular}{@{}lll@{}}
\toprule
\textbf{Evaluator} & \textbf{Implementation} & \textbf{Weights} \\
\midrule
RALI~\cite{zhao2025reasoning} & official code & authors' release \\
LIQE~\cite{zhang2023liqe} & \texttt{liqe} & KonIQ-10k \\
CLIP-IQA~\cite{wang2023exploring} & \texttt{clipiqa} & CLIP RN50, zero-shot prompts \\
NIQE~\cite{mittal2012making} & \texttt{niqe} & pristine-image statistics \\
ARNIQA~\cite{agnolucci2024arniqa} & \texttt{arniqa} & KonIQ-10k regressor \\
NIMA (KonIQ)~\cite{talebi2018nima} & \texttt{nima-koniq} & KonIQ-10k \\
QualiCLIP+~\cite{agnolucci2024qualityclip} & \texttt{qualiclip+} & KonIQ-10k \\
TOPIQ (KonIQ)~\cite{chen2024topiq} & \texttt{topiq\_nr} & KonIQ-10k \\
NIMA~\cite{talebi2018nima} & \texttt{nima} & AVA \\
TOPIQ (IAA)~\cite{chen2024topiq} & \texttt{topiq\_iaa} & AVA \\
LAION Aesthetics~\cite{schuhmann2022laion} & OpenCLIP ViT-L/14 & LAION linear head \\
FGAesQ~\cite{yang2026finegrained} & official code & authors' release \\
\bottomrule
\end{tabular}\end{lrbox}
\scalebox{\suppTableScale}{\usebox{\suppTableBox}}
\end{table}

\paragraph{Evaluator sources and gradients.}
\Cref{tab:supp_evaluator_sources} lists the implementation and weights
of each evaluator. RALI uses the authors' released
checkpoint~\cite{zhao2025reasoning} with the preprocessing described in \cref{sec:supp_reward}. LAION Aesthetics applies the
released linear aesthetic head to the image embedding of the OpenAI
CLIP ViT-L/14 model, loaded through OpenCLIP. Its input is resized and center-cropped to 224 pixels. FGAesQ uses the authors' released
checkpoint~\cite{yang2026finegrained}; outputs with a short side below
384 pixels are first upsampled to 384 using bicubic interpolation.

The remaining nine evaluators are instantiated through pyiqa~0.1.15
with the default weights for each model name and evaluated with
gradients enabled. As NIQE is lower-is-better, its
score enters the objective with a negative sign.

All twelve evaluators are frozen, and their preprocessing preserves
the gradient path to the rendered image. Each evaluator row uses the Adam updates, step
sizes and number of steps of the per-image mode and differs from it only in the
evaluator. For ISP, the replacement evaluator substitutes
for $Q$, and the two output priors retain the weights in
\cref{M-eq:isp_objective}.

\paragraph{Black-box optimizer settings.} The three optimizers used in
place of Adam retain RALI and the ISP output priors. Like the per-image
mode, each evaluates the objective $K$ times per image, with $K=100$ for
ISP and $K=25$ for retouching. All three search a unit cube using one normalized value $(\tanh z+1)/2$ per
parameter, where 0 and 1 correspond to the parameter's lower and upper
bounds, and start from the same default parameters as Adam.

CMA-ES~\cite{hansen2001cmaes} uses the \texttt{pycma} implementation
with an initial step size of 0.2, population size 4 and unit-cube bounds.
TPE~\cite{bergstra2011tpe} uses the default Optuna sampler, with the
default parameters evaluated as the first trial.
REINFORCE~\cite{williams1992reinforce} samples from a Gaussian policy
with a fixed standard deviation of 0.15 and a mean initialized at the
default parameters. Each sample is clipped to the unit cube before rendering, and the
policy mean is kept inside the cube after each update.
The running mean of the scores serves as the baseline, and the policy
mean is updated by SGD with a step size of 0.1. All three optimizers
return the evaluated candidate with the highest
objective value, whereas Adam returns its final iterate.

\FloatBarrier
\section{Additional results}
\label{sec:supp_benchmark}

All tables in this section follow the main paper's protocol, using a
shared renderer for each task. Each cell is scored on the full test set of its
column.

\subsection{SSIM, $\Delta E_{00}$ and LPIPS}
\label{sec:supp_fidelity}
\Cref{tab:crossispssim,tab:crossispdeltae,tab:crossisplpips,tab:crossretouchingssim,tab:crossretouchingdeltae,tab:crossretouchinglpips}
report SSIM, $\Delta E_{00}$ and LPIPS for individual cross-domain
train/test pairs, expanding the averages in
\cref{M-tab:crossdomain_nr} to examine whether the gains hold
across individual pairs. Both modes of SAKI outperform every
baseline on all three metrics in the cross-domain averages.
For individual pairs, SAKI matches or exceeds the strongest
baseline on every ISP pair and nearly every retouching pair
across all three metrics. This advantage holds
across individual pairs, although neither mode uses the ground truth
during optimization.

\subsection{No-reference quality metrics}
\label{sec:supp_nr}
MANIQA and MUSIQ are no-reference quality models that are not used
in our optimization (\cref{sec:supp_nr_metrics}). We report their
scores for individual cross-domain train/test pairs, expanding
the averages in \cref{M-tab:crossdomain_nr} to assess the outputs
using quality criteria other than the optimized objective.
Across
\cref{tab:supp_crossisp_nr1,tab:supp_crossisp_nr2,tab:supp_crossretouching_nr1,tab:supp_crossretouching_nr2},
SAKI outperforms every baseline on both metrics on every ISP pair
and nearly every retouching pair. These results show that the
gains extend beyond the quality score used for tuning.

\subsection{Training-set sensitivity}
\label{sec:supp_sensitivity}

\Cref{tab:supp_sensitivity} measures how much each trained method's
output depends on its training set. For each test set, we train
the method separately on the two other datasets and average the
PSNR between their corresponding outputs over the test set.
Higher PSNR therefore indicates more consistent outputs across
training sources. Training-free methods, including the per-image
mode and LangColor, do not depend on a training set and are
omitted. The comparison is limited to retouching because ISP has
only one training source for each test set. Our predictor produces
the most consistent outputs on every test set, with examples in
\cref{fig:supp_sensitivity}. Its teacher targets are generated
using the same quality objective across source datasets.
The observed consistency supports the transfer of this shared
quality-based supervision across datasets.

\ifdefined\suppTableStyle\else% Fixed supplementary table typography, matched to the rendered Table S20.
\newsavebox{\suppTableBox}
\newcommand{\suppTableStyle}{%
  \small
  \setlength{\tabcolsep}{6pt}%
  \renewcommand{\arraystretch}{1}%
  \setlength{\extrarowheight}{0pt}}
\newcommand{\suppTableSD}{\scriptsize}
% A constant scale reproduces S20's effective 7.2 bp type in every table.
\newcommand{\suppTableScale}{0.80325}
\captionsetup[table]{font=small,skip=3pt}
\fi
\begin{table*}[t]

\centering

\caption{Training-set sensitivity for retouching, in PSNR (dB, $\uparrow$). Each column fixes one test set. Each entry is the mean PSNR over that test set between the outputs of the same method trained separately on the two training sets listed in parentheses below it. Higher values indicate outputs that depend less on the training set. Avg. denotes the mean over the three test sets. The best, second and third results are shaded \rankkey{rankfirst}{red}, \rankkey{ranksecond}{orange} and \rankkey{rankthird}{yellow}.}
\label{tab:supp_sensitivity}
\suppTableStyle
\begin{lrbox}{\suppTableBox}\begin{tabular}{l|l|ccc|c}
\toprule
\multicolumn{1}{c|}{\multirow{3}{*}{\textbf{Type}}}
 & \multicolumn{1}{c|}{\multirow{3}{*}{\textbf{Method}}}
 & \multicolumn{3}{c|}{\textbf{Test set}}
 & \multirow{3}{*}{\textbf{Avg.}} \\
\cmidrule(lr){3-5}
 & & \textbf{FiveK} & \textbf{HDR+} & \textbf{PPR10K} & \\
 & & { (HDR+ vs.\ PPR10K)} & { (FiveK vs.\ PPR10K)} & { (FiveK vs.\ HDR+)} & \\
\midrule
\multirow{4}{*}{\textbf{Paired supervision}}
 & CSRNet~\cite{he2020conditional} & \rankB 22.87 & \rankB 22.44 & 17.76 & \rankB 21.03 \\
 & Harmonizer~\cite{ke2022harmonizer} & 21.97 & 19.91 & 17.47 & 19.78 \\
 & Qin~\etal~\cite{qin2022attention} & \rankC 22.50 & 20.54 & \rankC 18.21 & \rankC 20.42 \\
 & PQDynamicISP~\cite{yoshimura2024pqdynamicisp} & 21.52 & 19.87 & 17.24 & 19.54 \\
\midrule
\multirow{3}{*}{\textbf{Unpaired supervision}}
 & Zeng~\etal~(unpaired)~\cite{zeng2022learning} & 18.63 & 19.79 & \rankB 19.41 & 19.28 \\
 & Exposure~\cite{hu2018exposure} & 21.78 & 20.49 & 17.76 & 20.01 \\
 & Kosugi and Yamasaki~\cite{kosugi2020unpaired} & 20.99 & \rankC 20.97 & 18.17 & 20.04 \\
\midrule
\textbf{Zero reference}
 & Ours (predictor) & \rankA 26.39 & \rankA 25.72 & \rankA 24.79 & \rankA 25.63 \\
\bottomrule
\end{tabular}\end{lrbox}
\scalebox{\suppTableScale}{\usebox{\suppTableBox}}
\end{table*}

\subsection{Further ablations}
\label{sec:supp_ablation}

\paragraph{Optimizers.}
This ablation examines whether the per-image mode benefits from the
gradients of the renderer parameters.
\Cref{tab:supp_eval_isp,tab:supp_eval_retouching,tab:supp_eval_nr} extend
\cref{M-tab:ablation_opt_reward} to all metrics, with the settings in
\cref{sec:supp_ablation_settings}. The second block keeps RALI and
replaces Adam with three optimizers that do not use these gradients.
Adam outperforms all three on every test set of both tasks in PSNR,
SSIM, $\Delta E_{00}$, MANIQA and MUSIQ. For retouching, it does so
in all six metrics. These results support gradient-based
parameter tuning under the same evaluator and number of objective
evaluations.

\paragraph{Evaluators.}
The third block keeps Adam and replaces RALI with the eleven other
quality models of \cref{M-tab:ablation_opt_reward}, extending the
evaluator comparison of \cref{M-sec:exp_ablation} to all six metrics.
Among the evaluator variants, RALI achieves the highest SSIM and
lowest $\Delta E_{00}$ and LPIPS on every test set, complementing
its PSNR advantage reported in the main paper. Its outputs also
remain competitive on MANIQA and MUSIQ, neither of which is used
during tuning. CLIP-IQA, LAION Aesthetics and FGAesQ generally yield lower
reference fidelity, consistent with the failures illustrated in
\cref{M-fig:iqa_failure}. The consistent reference fidelity across
both tasks, together with the independent quality scores,
supports using RALI as the shared visual quality prior.

\paragraph{Prior weights.}
\Cref{tab:supp_penalty_sweep} examines the sensitivity of the
per-image mode to the two prior weights in the ISP objective.
PSNR varies by less than 0.1~dB across a tenfold change in the
neutrality weight and by less than 0.3~dB across a fourfold change
in the highlight weight. Every tested setting with at least one
prior outperforms the objective without priors on both test sets,
suggesting that the gains do not require precise tuning of the
weights within the tested ranges.

\paragraph{Sensitivity to camera metadata.} 
The ISP default parameters are derived from camera metadata.
To assess sensitivity to errors in this metadata, we add Gaussian
noise with a standard deviation of 0.5 to the unconstrained
variables at initialization. A perturbation of one standard
deviation changes the initial exposure by approximately 0.7~EV
and the white-balance gains by approximately 38\%.
We perform five perturbed runs on 100 randomly selected images
per test set and compare them with a run initialized at the
default parameters. On both FiveK and HDR+, the final mean PSNR
of each perturbed run differs from this reference run by less
than 0.2~dB, while the average over the five runs differs by at
most 0.06~dB. These results indicate that the per-image mode
tolerates initialization errors of this magnitude.

\paragraph{Number of optimization steps.}
\label{sec:supp_finite_budget}
The number of steps $K$ trades optimization of $J$ against
computational cost, and this analysis examines how the gain over
Default develops along the trajectory. \Cref{tab:supp_steps} reports
PSNR at different steps of the per-image mode over the full test sets,
where the Default row corresponds to step 0, rendered with the default
parameters. PSNR already exceeds Default by at least 0.8~dB at step 5
and by at least 2.3~dB at step $K$ on every test set. For ISP, PSNR
remains stable on FiveK after step 25 and continues to rise on HDR+
through step 100. The gain over Default is present at every saved
step on every test set.

\paragraph{Predictor backbones.}
This ablation examines whether the predictor's cross-domain
advantage depends on its backbone. The six backbones regress
the same teacher targets with the same loss but differ in
architecture, capacity and initialization. They range from a
three-layer CNN trained from scratch on $64{\times}64$ inputs
to ImageNet-pretrained convolutional and Transformer encoders
(\cref{tab:supp_predictor_backbones}).
\Cref{tab:supp_arch_isp,tab:supp_arch_retouching} expand
\cref{M-tab:ablation_arch} with results for individual cross-domain
train/test pairs on all six metrics.

Across both tasks, all six backbones outperform the strongest
baseline in cross-domain average SSIM and MANIQA
(\cref{M-tab:crossdomain_nr}). For retouching, this advantage
also holds for $\Delta E_{00}$, LPIPS and MUSIQ.
These gains beyond PSNR are shared by all six backbones,
including those trained from scratch, supporting the use of
the shared teacher supervision across different predictor
architectures.

\ifdefined\suppTableStyle\else% Fixed supplementary table typography, matched to the rendered Table S20.
\newsavebox{\suppTableBox}
\newcommand{\suppTableStyle}{%
  \small
  \setlength{\tabcolsep}{6pt}%
  \renewcommand{\arraystretch}{1}%
  \setlength{\extrarowheight}{0pt}}
\newcommand{\suppTableSD}{\scriptsize}
% A constant scale reproduces S20's effective 7.2 bp type in every table.
\newcommand{\suppTableScale}{0.80325}
\captionsetup[table]{font=small,skip=3pt}
\fi
\begin{table}[t]

\centering

\caption{Prior-weight sweep for the ISP objective (\cref{M-eq:isp_objective}) in per-image mode, in PSNR (dB, $\uparrow$). Ours denotes the weights used in the main experiments. The best, second and third results in each column are shaded \rankkey{rankfirst}{red}, \rankkey{ranksecond}{orange} and \rankkey{rankthird}{yellow}.}
\label{tab:supp_penalty_sweep}
\suppTableStyle
\begin{lrbox}{\suppTableBox}\begin{tabular}{cc|cc}
\toprule
$\lambda_{n}$ & $\lambda_{c}$ & \textbf{FiveK} & \textbf{HDR+} \\
\midrule
off & off & 18.594 & 18.435 \\
0.05 & off & 18.730 & 18.579 \\
0.1 & off & 18.681 & 18.673 \\
0.25 & off & 18.724 & 18.653 \\
0.5 & off & 18.677 & 18.621 \\
off & 1 & \rankC 19.278 & 18.753 \\
0.1 & 0.5 & 19.193 & \rankB 18.924 \\
0.1 & 1 (ours) & \rankB 19.423 & \rankA 18.964 \\
0.1 & 2 & \rankA 19.480 & \rankC 18.881 \\
\bottomrule
\end{tabular}\end{lrbox}
\scalebox{\suppTableScale}{\usebox{\suppTableBox}}
\end{table}

% Source: reports/saki_benchmark/isp_ablation.md, "Prior terms" camera-matrix base tables (n = 492 / 384), filled 2026-10-28.
% 2026-10-29: the ours row uses the 5-run mean of the main tables (formal run + repeats 2-5); ranks recomputed.
% 2026-11-21: reduced to PSNR only (USER); SSIM / Delta E00 / LPIPS remain in reports/saki_benchmark/isp_ablation.md.

\ifdefined\suppTableStyle\else% Fixed supplementary table typography, matched to the rendered Table S20.
\newsavebox{\suppTableBox}
\newcommand{\suppTableStyle}{%
  \small
  \setlength{\tabcolsep}{6pt}%
  \renewcommand{\arraystretch}{1}%
  \setlength{\extrarowheight}{0pt}}
\newcommand{\suppTableSD}{\scriptsize}
% A constant scale reproduces S20's effective 7.2 bp type in every table.
\newcommand{\suppTableScale}{0.80325}
\captionsetup[table]{font=small,skip=3pt}
\fi
\begin{table}[t]

\centering
\caption{PSNR (dB, $\uparrow$) over per-image optimization trajectories, from the default parameters (step 0) to $K=100$ for ISP and $K=25$ for retouching.}
\label{tab:supp_steps}
\suppTableStyle
\begin{lrbox}{\suppTableBox}\begin{tabular}{l|cc|ccc}
\toprule
\multirow{2}{*}{Step} & \multicolumn{2}{c|}{ISP} & \multicolumn{3}{c}{Retouching} \\
\cmidrule(lr){2-3}\cmidrule(lr){4-6}
 & FiveK & HDR+ & FiveK & HDR+ & PPR10K \\
\midrule
Default & 17.113 & 16.188 & 18.003 & 15.239 & 20.437 \\
5 & 17.974 & 17.167 & 19.802 & 17.243 & 22.125 \\
10 & 18.689 & 17.903 & 20.827 & 19.171 & 22.944 \\
25 & 19.447 & 18.711 & 20.553 & 20.394 & 23.534 \\
50 & 19.492 & 18.925 & -- & -- & -- \\
75 & 19.470 & 18.944 & -- & -- & -- \\
100 & 19.423 & 18.964 & -- & -- & -- \\
\bottomrule
\end{tabular}\end{lrbox}
\scalebox{\suppTableScale}{\usebox{\suppTableBox}}
\end{table}
% 2026-11-22: step-K rows (ISP 100, retouching 25) = 5-run means from reports/saki_benchmark/{isp,retouching}_main.md "Ours GD - 5 runs"; other rows = run 1 trajectory.

% Wide tables of this section, placed together on float pages after its text.
\ifdefined\suppTableStyle\else% Fixed supplementary table typography, matched to the rendered Table S20.
\newsavebox{\suppTableBox}
\newcommand{\suppTableStyle}{%
  \small
  \setlength{\tabcolsep}{6pt}%
  \renewcommand{\arraystretch}{1}%
  \setlength{\extrarowheight}{0pt}}
\newcommand{\suppTableSD}{\scriptsize}
% A constant scale reproduces S20's effective 7.2 bp type in every table.
\newcommand{\suppTableScale}{0.80325}
\captionsetup[table]{font=small,skip=3pt}
\fi
\begin{table*}[htbp]

\centering

\caption{Cross-domain SSIM ($\uparrow$) for ISP tuning, scored against each test set's ground truth. Both modes of ours are the mean $\pm$ std over five runs. Default renders each image with the default parameters, from which the per-image mode starts. The best, second and third results are shaded \rankkey{rankfirst}{red}, \rankkey{ranksecond}{orange} and \rankkey{rankthird}{yellow}. Avg.\ denotes the arithmetic mean over the two cross-domain train/test pairs.}
\label{tab:crossispssim}
\suppTableStyle
\begin{lrbox}{\suppTableBox}\begin{tabular}{l|l|cc|c}
\toprule
\multicolumn{1}{c|}{\multirow{2}{*}{{\textbf{Type}}}}
 & \multicolumn{1}{c|}{\multirow{2}{*}{{\textbf{Method}}}}
 & \multicolumn{1}{c}{\textbf{Train: FiveK}}
 & \multicolumn{1}{c|}{\textbf{Train: HDR+}}
 & \multirow{2}{*}{{\textbf{Avg.}}} \\
\cmidrule(lr){3-3} \cmidrule(lr){4-4}
 & & {Test: HDR+}
 & {Test: FiveK}
 & \\

\midrule
 & Default & 0.565 & 0.718 & 0.642  \\

\midrule
\multirow{4}{*}{\textbf{Paired supervision}}
 & CSRNet~\cite{he2020conditional} & \rankC 0.679 & 0.761 & \rankC 0.720  \\
 & Harmonizer~\cite{ke2022harmonizer} & 0.665 & \rankC 0.764 & 0.714  \\
 & Qin~\etal~\cite{qin2022attention} & 0.659 & 0.757 & 0.708  \\
 & PQDynamicISP~\cite{yoshimura2024pqdynamicisp} & 0.653 & 0.741 & 0.697  \\

\midrule
\multirow{3}{*}{\textbf{Unpaired supervision}}
 & Zeng~\etal~(unpaired)~\cite{zeng2022learning} & 0.645 & 0.745 & 0.695  \\
 & Exposure~\cite{hu2018exposure} & 0.659 & 0.763 & 0.711  \\
 & Kosugi and Yamasaki~\cite{kosugi2020unpaired} & 0.676 & 0.756 & 0.716  \\

\midrule
\multirow{2}{*}{\textbf{Language guided}}
 & LangColor~\cite{mayer2025language} (original) & 0.568 & 0.707 & 0.637  \\
 & LangColor~\cite{mayer2025language} (our space) & 0.513 & 0.613 & 0.563  \\

\midrule
\multirow{2}{*}{\textbf{Zero reference}}
 & Ours (per-image) & \rankA 0.698{\suppTableSD$\pm$0.000} & \rankB 0.775{\suppTableSD$\pm$0.000} & \rankA 0.737{\suppTableSD$\pm$0.000}  \\
 & Ours (predictor) & \rankB 0.691{\suppTableSD$\pm$0.002} & \rankA 0.777{\suppTableSD$\pm$0.001} & \rankB 0.734{\suppTableSD$\pm$0.001}  \\
\bottomrule
\end{tabular}\end{lrbox}
\scalebox{\suppTableScale}{\usebox{\suppTableBox}}
\end{table*}

% Numbers are filled ONLY from the formal cell registry
% (outputs/analysis/formal_cell_registry/registry.json); cross-domain cells only.
% 2026-10-29: Ours (per-image) = mean and sample std of the 5 GD runs (formal run + repeats 2-5, REF-4
% scores_summary_icc.json at the reported step); ranks recomputed on the 3-decimal means.

\ifdefined\suppTableStyle\else% Fixed supplementary table typography, matched to the rendered Table S20.
\newsavebox{\suppTableBox}
\newcommand{\suppTableStyle}{%
  \small
  \setlength{\tabcolsep}{6pt}%
  \renewcommand{\arraystretch}{1}%
  \setlength{\extrarowheight}{0pt}}
\newcommand{\suppTableSD}{\scriptsize}
% A constant scale reproduces S20's effective 7.2 bp type in every table.
\newcommand{\suppTableScale}{0.80325}
\captionsetup[table]{font=small,skip=3pt}
\fi
\begin{table*}[htbp]

\centering

\caption{Cross-domain $\Delta E_{00}$ ($\downarrow$) for ISP tuning, scored against each test set's ground truth. Both modes of ours are the mean $\pm$ std over five runs. Default renders each image with the default parameters, from which the per-image mode starts. The best, second and third results are shaded \rankkey{rankfirst}{red}, \rankkey{ranksecond}{orange} and \rankkey{rankthird}{yellow}. Avg.\ denotes the arithmetic mean over the two cross-domain train/test pairs.}
\label{tab:crossispdeltae}
\suppTableStyle
\begin{lrbox}{\suppTableBox}\begin{tabular}{l|l|cc|c}
\toprule
\multicolumn{1}{c|}{\multirow{2}{*}{{\textbf{Type}}}}
 & \multicolumn{1}{c|}{\multirow{2}{*}{{\textbf{Method}}}}
 & \multicolumn{1}{c}{\textbf{Train: FiveK}}
 & \multicolumn{1}{c|}{\textbf{Train: HDR+}}
 & \multirow{2}{*}{{\textbf{Avg.}}} \\
\cmidrule(lr){3-3} \cmidrule(lr){4-4}
 & & {Test: HDR+}
 & {Test: FiveK}
 & \\

\midrule
 & Default & 13.980 & 13.123 & 13.552  \\

\midrule
\multirow{4}{*}{\textbf{Paired supervision}}
 & CSRNet~\cite{he2020conditional} & 11.610 & 11.595 & 11.603  \\
 & Harmonizer~\cite{ke2022harmonizer} & \rankC 11.566 & 11.212 & \rankC 11.389  \\
 & Qin~\etal~\cite{qin2022attention} & 11.846 & 11.893 & 11.869  \\
 & PQDynamicISP~\cite{yoshimura2024pqdynamicisp} & 12.410 & 12.953 & 12.681  \\

\midrule
\multirow{3}{*}{\textbf{Unpaired supervision}}
 & Zeng~\etal~(unpaired)~\cite{zeng2022learning} & 12.214 & 12.607 & 12.410  \\
 & Exposure~\cite{hu2018exposure} & 13.004 & \rankC 10.958 & 11.981  \\
 & Kosugi and Yamasaki~\cite{kosugi2020unpaired} & 12.059 & 11.995 & 12.027  \\

\midrule
\multirow{2}{*}{\textbf{Language guided}}
 & LangColor~\cite{mayer2025language} (original) & 14.601 & 14.393 & 14.497  \\
 & LangColor~\cite{mayer2025language} (our space) & 19.034 & 21.541 & 20.288  \\

\midrule
\multirow{2}{*}{\textbf{Zero reference}}
 & Ours (per-image) & \rankA 11.096{\suppTableSD$\pm$0.021} & \rankA 10.160{\suppTableSD$\pm$0.019} & \rankA 10.628{\suppTableSD$\pm$0.008}  \\
 & Ours (predictor) & \rankB 11.099{\suppTableSD$\pm$0.100} & \rankB 10.913{\suppTableSD$\pm$0.095} & \rankB 11.006{\suppTableSD$\pm$0.077}  \\
\bottomrule
\end{tabular}\end{lrbox}
\scalebox{\suppTableScale}{\usebox{\suppTableBox}}
\end{table*}

% Numbers are filled ONLY from the formal cell registry
% (outputs/analysis/formal_cell_registry/registry.json); cross-domain cells only.
% 2026-10-29: Ours (per-image) = mean and sample std of the 5 GD runs (formal run + repeats 2-5, REF-4
% scores_summary_icc.json at the reported step); ranks recomputed on the 3-decimal means.

\ifdefined\suppTableStyle\else% Fixed supplementary table typography, matched to the rendered Table S20.
\newsavebox{\suppTableBox}
\newcommand{\suppTableStyle}{%
  \small
  \setlength{\tabcolsep}{6pt}%
  \renewcommand{\arraystretch}{1}%
  \setlength{\extrarowheight}{0pt}}
\newcommand{\suppTableSD}{\scriptsize}
% A constant scale reproduces S20's effective 7.2 bp type in every table.
\newcommand{\suppTableScale}{0.80325}
\captionsetup[table]{font=small,skip=3pt}
\fi
\begin{table*}[htbp]

\centering

\caption{Cross-domain LPIPS ($\downarrow$) for ISP tuning, scored against each test set's ground truth. Both modes of ours are the mean $\pm$ std over five runs. Default renders each image with the default parameters, from which the per-image mode starts. The best, second and third results are shaded \rankkey{rankfirst}{red}, \rankkey{ranksecond}{orange} and \rankkey{rankthird}{yellow}. Avg.\ denotes the arithmetic mean over the two cross-domain train/test pairs.}
\label{tab:crossisplpips}
\suppTableStyle
\begin{lrbox}{\suppTableBox}\begin{tabular}{l|l|cc|c}
\toprule
\multicolumn{1}{c|}{\multirow{2}{*}{{\textbf{Type}}}}
 & \multicolumn{1}{c|}{\multirow{2}{*}{{\textbf{Method}}}}
 & \multicolumn{1}{c}{\textbf{Train: FiveK}}
 & \multicolumn{1}{c|}{\textbf{Train: HDR+}}
 & \multirow{2}{*}{{\textbf{Avg.}}} \\
\cmidrule(lr){3-3} \cmidrule(lr){4-4}
 & & {Test: HDR+}
 & {Test: FiveK}
 & \\

\midrule
 & Default & 0.278 & 0.215 & 0.246  \\

\midrule
\multirow{4}{*}{\textbf{Paired supervision}}
 & CSRNet~\cite{he2020conditional} & \rankC 0.227 & 0.209 & 0.218  \\
 & Harmonizer~\cite{ke2022harmonizer} & 0.229 & \rankC 0.199 & \rankC 0.214  \\
 & Qin~\etal~\cite{qin2022attention} & 0.240 & 0.213 & 0.227  \\
 & PQDynamicISP~\cite{yoshimura2024pqdynamicisp} & 0.245 & 0.242 & 0.243  \\

\midrule
\multirow{3}{*}{\textbf{Unpaired supervision}}
 & Zeng~\etal~(unpaired)~\cite{zeng2022learning} & 0.240 & 0.213 & 0.227  \\
 & Exposure~\cite{hu2018exposure} & 0.244 & \rankA 0.189 & 0.216  \\
 & Kosugi and Yamasaki~\cite{kosugi2020unpaired} & 0.237 & 0.202 & 0.220  \\

\midrule
\multirow{2}{*}{\textbf{Language guided}}
 & LangColor~\cite{mayer2025language} (original) & 0.303 & 0.252 & 0.277  \\
 & LangColor~\cite{mayer2025language} (our space) & 0.377 & 0.358 & 0.367  \\

\midrule
\multirow{2}{*}{\textbf{Zero reference}}
 & Ours (per-image) & \rankA 0.211{\suppTableSD$\pm$0.000} & \rankA 0.189{\suppTableSD$\pm$0.000} & \rankA 0.200{\suppTableSD$\pm$0.000}  \\
 & Ours (predictor) & \rankB 0.216{\suppTableSD$\pm$0.002} & \rankB 0.194{\suppTableSD$\pm$0.001} & \rankB 0.205{\suppTableSD$\pm$0.002}  \\
\bottomrule
\end{tabular}\end{lrbox}
\scalebox{\suppTableScale}{\usebox{\suppTableBox}}
\end{table*}

% Numbers are filled ONLY from the formal cell registry
% (outputs/analysis/formal_cell_registry/registry.json); cross-domain cells only.
% 2026-10-29: Ours (per-image) = mean and sample std of the 5 GD runs (formal run + repeats 2-5, REF-4
% scores_summary_icc.json at the reported step); ranks recomputed on the 3-decimal means.

\ifdefined\suppTableStyle\else% Fixed supplementary table typography, matched to the rendered Table S20.
\newsavebox{\suppTableBox}
\newcommand{\suppTableStyle}{%
  \small
  \setlength{\tabcolsep}{6pt}%
  \renewcommand{\arraystretch}{1}%
  \setlength{\extrarowheight}{0pt}}
\newcommand{\suppTableSD}{\scriptsize}
% A constant scale reproduces S20's effective 7.2 bp type in every table.
\newcommand{\suppTableScale}{0.80325}
\captionsetup[table]{font=small,skip=3pt}
\fi
\begin{table*}[t]

\centering

\caption{Cross-domain MANIQA~\cite{yang2022maniqa} ($\uparrow$) for ISP tuning. The metric uses only the rendered output. Both modes of ours are the mean $\pm$ std over five runs. Default renders each image with the default parameters, from which the per-image mode starts. The best, second and third results are shaded \rankkey{rankfirst}{red}, \rankkey{ranksecond}{orange} and \rankkey{rankthird}{yellow}. Avg.\ denotes the arithmetic mean over the two cross-domain train/test pairs.}
\label{tab:supp_crossisp_nr1}
\suppTableStyle
\begin{lrbox}{\suppTableBox}\begin{tabular}{l|l|cc|c}
\toprule
\multicolumn{1}{c|}{\multirow{2}{*}{{\textbf{Type}}}}
 & \multicolumn{1}{c|}{\multirow{2}{*}{{\textbf{Method}}}}
 & \multicolumn{1}{c}{\textbf{Train: FiveK}}
 & \multicolumn{1}{c|}{\textbf{Train: HDR+}}
 & \multirow{2}{*}{{\textbf{Avg.}}} \\
\cmidrule(lr){3-3} \cmidrule(lr){4-4}
 & & {Test: HDR+}
 & {Test: FiveK}
 & \\

\midrule
 & Default & 0.539 & 0.548 & 0.543 \\

\midrule
\multirow{4}{*}{\textbf{Paired supervision}}
 & CSRNet~\cite{he2020conditional} & 0.579 & 0.573 & 0.576 \\
 & Harmonizer~\cite{ke2022harmonizer} & \rankC 0.584 & \rankC 0.574 & \rankC 0.579 \\
 & Qin~\etal~\cite{qin2022attention} & 0.578 & 0.573 & 0.575 \\
 & PQDynamicISP~\cite{yoshimura2024pqdynamicisp} & 0.573 & 0.564 & 0.568 \\

\midrule
\multirow{3}{*}{\textbf{Unpaired supervision}}
 & Zeng~\etal~(unpaired)~\cite{zeng2022learning} & 0.564 & 0.563 & 0.563 \\
 & Exposure~\cite{hu2018exposure} & 0.570 & 0.565 & 0.568 \\
 & Kosugi and Yamasaki~\cite{kosugi2020unpaired} & 0.576 & 0.564 & 0.570 \\

\midrule
\multirow{2}{*}{\textbf{Language guided}}
 & LangColor~\cite{mayer2025language} (original) & 0.555 & 0.556 & 0.556 \\
 & LangColor~\cite{mayer2025language} (our space) & 0.524 & 0.515 & 0.519 \\

\midrule
\multirow{2}{*}{\textbf{Zero reference}}
 & Ours (per-image) & \rankA 0.601{\suppTableSD$\pm$0.000} & \rankA 0.586{\suppTableSD$\pm$0.000} & \rankA 0.593{\suppTableSD$\pm$0.000} \\
 & Ours (predictor) & \rankB 0.596{\suppTableSD$\pm$0.001} & \rankB 0.579{\suppTableSD$\pm$0.000} & \rankB 0.587{\suppTableSD$\pm$0.000} \\
\bottomrule
\end{tabular}\end{lrbox}
\scalebox{\suppTableScale}{\usebox{\suppTableBox}}
\end{table*}

% Numbers are filled ONLY from the formal cell registry
% (outputs/analysis/formal_cell_registry/registry.json); cross-domain cells only.
% Filled 2026-10-29 from reports/saki_benchmark/isp_main.md (formal): SOTA rows from the main table;
% Ours (per-image) = mean and sample std of the 5 GD runs (formal run + repeats 2-5, the "Ours GD - 5 runs" NR-9 table);
% predictor = effnetv2_s 5-seed mean and sample std; Avg. std over the per-run / per-seed averages; LangColor rows from the
% LangColor section. Train-free rows fill each column with that column's test set. Ranks on the 3-decimal means; ties share a shade.

\ifdefined\suppTableStyle\else% Fixed supplementary table typography, matched to the rendered Table S20.
\newsavebox{\suppTableBox}
\newcommand{\suppTableStyle}{%
  \small
  \setlength{\tabcolsep}{6pt}%
  \renewcommand{\arraystretch}{1}%
  \setlength{\extrarowheight}{0pt}}
\newcommand{\suppTableSD}{\scriptsize}
% A constant scale reproduces S20's effective 7.2 bp type in every table.
\newcommand{\suppTableScale}{0.80325}
\captionsetup[table]{font=small,skip=3pt}
\fi
\begin{table*}[t]

\centering

\caption{Cross-domain MUSIQ~\cite{ke2021musiq} ($\uparrow$) for ISP tuning. The metric uses only the rendered output. Both modes of ours are the mean $\pm$ std over five runs. Default renders each image with the default parameters, from which the per-image mode starts. The best, second and third results are shaded \rankkey{rankfirst}{red}, \rankkey{ranksecond}{orange} and \rankkey{rankthird}{yellow}. Avg.\ denotes the arithmetic mean over the two cross-domain train/test pairs.}
\label{tab:supp_crossisp_nr2}
\suppTableStyle
\begin{lrbox}{\suppTableBox}\begin{tabular}{l|l|cc|c}
\toprule
\multicolumn{1}{c|}{\multirow{2}{*}{{\textbf{Type}}}}
 & \multicolumn{1}{c|}{\multirow{2}{*}{{\textbf{Method}}}}
 & \multicolumn{1}{c}{\textbf{Train: FiveK}}
 & \multicolumn{1}{c|}{\textbf{Train: HDR+}}
 & \multirow{2}{*}{{\textbf{Avg.}}} \\
\cmidrule(lr){3-3} \cmidrule(lr){4-4}
 & & {Test: HDR+}
 & {Test: FiveK}
 & \\

\midrule
 & Default & 64.161 & 68.175 & 66.168 \\

\midrule
\multirow{4}{*}{\textbf{Paired supervision}}
 & CSRNet~\cite{he2020conditional} & \rankC 67.510 & 69.590 & \rankC 68.550 \\
 & Harmonizer~\cite{ke2022harmonizer} & 67.335 & \rankC 69.676 & 68.506 \\
 & Qin~\etal~\cite{qin2022attention} & 67.133 & 69.481 & 68.307 \\
 & PQDynamicISP~\cite{yoshimura2024pqdynamicisp} & 66.869 & 68.427 & 67.648 \\

\midrule
\multirow{3}{*}{\textbf{Unpaired supervision}}
 & Zeng~\etal~(unpaired)~\cite{zeng2022learning} & 66.319 & 68.982 & 67.650 \\
 & Exposure~\cite{hu2018exposure} & 66.953 & 69.540 & 68.246 \\
 & Kosugi and Yamasaki~\cite{kosugi2020unpaired} & 66.800 & 69.153 & 67.976 \\

\midrule
\multirow{2}{*}{\textbf{Language guided}}
 & LangColor~\cite{mayer2025language} (original) & 64.263 & 67.706 & 65.985 \\
 & LangColor~\cite{mayer2025language} (our space) & 62.150 & 64.637 & 63.393 \\

\midrule
\multirow{2}{*}{\textbf{Zero reference}}
 & Ours (per-image) & \rankA 67.974{\suppTableSD$\pm$0.004} & \rankA 70.372{\suppTableSD$\pm$0.013} & \rankA 69.173{\suppTableSD$\pm$0.007} \\
 & Ours (predictor) & \rankB 67.819{\suppTableSD$\pm$0.057} & \rankB 69.764{\suppTableSD$\pm$0.031} & \rankB 68.792{\suppTableSD$\pm$0.037} \\
\bottomrule
\end{tabular}\end{lrbox}
\scalebox{\suppTableScale}{\usebox{\suppTableBox}}
\end{table*}

% Numbers are filled ONLY from the formal cell registry
% (outputs/analysis/formal_cell_registry/registry.json); cross-domain cells only.
% Filled 2026-10-29 from reports/saki_benchmark/isp_main.md (formal): SOTA rows from the main table;
% Ours (per-image) = mean and sample std of the 5 GD runs (formal run + repeats 2-5, the "Ours GD - 5 runs" NR-9 table);
% predictor = effnetv2_s 5-seed mean and sample std; Avg. std over the per-run / per-seed averages; LangColor rows from the
% LangColor section. Train-free rows fill each column with that column's test set. Ranks on the 3-decimal means; ties share a shade.

\ifdefined\suppTableStyle\else% Fixed supplementary table typography, matched to the rendered Table S20.
\newsavebox{\suppTableBox}
\newcommand{\suppTableStyle}{%
  \small
  \setlength{\tabcolsep}{6pt}%
  \renewcommand{\arraystretch}{1}%
  \setlength{\extrarowheight}{0pt}}
\newcommand{\suppTableSD}{\scriptsize}
% A constant scale reproduces S20's effective 7.2 bp type in every table.
\newcommand{\suppTableScale}{0.80325}
\captionsetup[table]{font=small,skip=3pt}
\fi
\begin{table*}[htbp]

\centering

\caption{Cross-domain SSIM ($\uparrow$) for retouching tuning. Both modes of ours are the mean $\pm$ std over five runs. Default renders each image with the default parameters, which leave it unchanged and from which the per-image mode starts. Default already performs well on PPR10K because the inputs of this dataset have already been adjusted and its expert retouches only make finer adjustments to them. Default is not ranked. The best, second and third results are shaded \rankkey{rankfirst}{red}, \rankkey{ranksecond}{orange} and \rankkey{rankthird}{yellow}. Since Default, LangColor and Ours (per-image) are training-free, their values repeat across all columns that share the same test set. Avg.\ denotes the arithmetic mean over the six cross-domain train/test pairs.}
\label{tab:crossretouchingssim}
\suppTableStyle\setlength{\tabcolsep}{5.5pt}
\begin{lrbox}{\suppTableBox}\begin{tabular}{l|l|cccccc|c}
\toprule
\multicolumn{1}{c|}{\multirow{2}{*}{{\textbf{Type}}}}
 & \multicolumn{1}{c|}{\multirow{2}{*}{{\textbf{Method}}}}
 & \multicolumn{2}{c}{\textbf{Train: FiveK}}
 & \multicolumn{2}{c}{\textbf{Train: HDR+}}
 & \multicolumn{2}{c|}{\textbf{Train: PPR10K}}
 & \multirow{2}{*}{{\textbf{Avg.}}} \\
\cmidrule(lr){3-4} \cmidrule(lr){5-6} \cmidrule(lr){7-8}
 & & {Test: HDR+}
 & {Test: PPR10K}
 & {Test: FiveK}
 & {Test: PPR10K}
 & {Test: FiveK}
 & {Test: HDR+}
 & \\

\midrule
 & Default & 0.608 & 0.868 & 0.772 & 0.868 & 0.772 & 0.608 & 0.750  \\

\midrule
\multirow{4}{*}{\textbf{Paired supervision}}
 & CSRNet~\cite{he2020conditional} & 0.650 & 0.806 & \rankC 0.812 & 0.851 & 0.801 & 0.736 & 0.776  \\
 & Harmonizer~\cite{ke2022harmonizer} & \rankC 0.669 & 0.824 & 0.809 & 0.864 & 0.794 & 0.737 & \rankC 0.783  \\
 & Qin~\etal~\cite{qin2022attention} & 0.654 & 0.833 & 0.808 & 0.862 & \rankC 0.806 & 0.736 & \rankC 0.783  \\
 & PQDynamicISP~\cite{yoshimura2024pqdynamicisp} & 0.661 & 0.818 & 0.790 & 0.872 & 0.798 & 0.736 & 0.779  \\

\midrule
\multirow{3}{*}{\textbf{Unpaired supervision}}
 & Zeng~\etal~(unpaired)~\cite{zeng2022learning} & 0.565 & 0.784 & 0.752 & 0.856 & 0.775 & 0.713 & 0.741  \\
 & Exposure~\cite{hu2018exposure} & 0.604 & 0.807 & 0.751 & \rankC 0.902 & 0.769 & 0.707 & 0.757  \\
 & Kosugi and Yamasaki~\cite{kosugi2020unpaired} & 0.663 & 0.860 & 0.747 & 0.839 & 0.789 & \rankC 0.741 & 0.773  \\

\midrule
\multirow{2}{*}{\textbf{Language guided}}
 & LangColor~\cite{mayer2025language} (original) & 0.604 & 0.861 & 0.760 & 0.861 & 0.760 & 0.604 & 0.742  \\
 & LangColor~\cite{mayer2025language} (our space) & 0.502 & \rankB 0.874 & 0.659 & 0.874 & 0.659 & 0.502 & 0.678  \\

\midrule
\multirow{2}{*}{\textbf{Zero reference}}
 & Ours (per-image) & \rankA 0.782{\suppTableSD$\pm$0.000} & \rankA 0.932{\suppTableSD$\pm$0.000} & \rankA 0.826{\suppTableSD$\pm$0.000} & \rankA 0.932{\suppTableSD$\pm$0.000} & \rankA 0.826{\suppTableSD$\pm$0.000} & \rankA 0.782{\suppTableSD$\pm$0.000} & \rankA 0.847{\suppTableSD$\pm$0.000}  \\
 & Ours (predictor) & \rankB 0.751{\suppTableSD$\pm$0.005} & \rankC 0.873{\suppTableSD$\pm$0.010} & \rankB 0.821{\suppTableSD$\pm$0.002} & \rankB 0.919{\suppTableSD$\pm$0.001} & \rankB 0.824{\suppTableSD$\pm$0.001} & \rankB 0.749{\suppTableSD$\pm$0.002} & \rankB 0.823{\suppTableSD$\pm$0.002}  \\
\bottomrule
\end{tabular}\end{lrbox}
\scalebox{\suppTableScale}{\usebox{\suppTableBox}}
\end{table*}

% Numbers are filled ONLY from the formal cell registry
% (outputs/analysis/formal_cell_registry/registry.json); cross-domain cells only.
% LangColor rows: reports/saki_benchmark/retouching_main.md LangColor section (formal), filled 2026-10-28;
% train-free, so each test-set value fills both columns with that test set.
% 2026-10-29: Ours (per-image) = mean and sample std of the 5 GD runs (formal run + repeats 2-5, REF-4
% scores_summary_icc.json at the reported step); ranks recomputed on the 3-decimal means.

\ifdefined\suppTableStyle\else% Fixed supplementary table typography, matched to the rendered Table S20.
\newsavebox{\suppTableBox}
\newcommand{\suppTableStyle}{%
  \small
  \setlength{\tabcolsep}{6pt}%
  \renewcommand{\arraystretch}{1}%
  \setlength{\extrarowheight}{0pt}}
\newcommand{\suppTableSD}{\scriptsize}
% A constant scale reproduces S20's effective 7.2 bp type in every table.
\newcommand{\suppTableScale}{0.80325}
\captionsetup[table]{font=small,skip=3pt}
\fi
\begin{table*}[htbp]

\centering

\caption{Cross-domain $\Delta E_{00}$ ($\downarrow$) for retouching tuning. Both modes of ours are the mean $\pm$ std over five runs. Default renders each image with the default parameters, which leave it unchanged and from which the per-image mode starts. Default already performs well on PPR10K because the inputs of this dataset have already been adjusted and its expert retouches only make finer adjustments to them. Default is not ranked. The best, second and third results are shaded \rankkey{rankfirst}{red}, \rankkey{ranksecond}{orange} and \rankkey{rankthird}{yellow}. Since Default, LangColor and Ours (per-image) are training-free, their values repeat across all columns that share the same test set. Avg.\ denotes the arithmetic mean over the six cross-domain train/test pairs.}
\label{tab:crossretouchingdeltae}
\suppTableStyle\setlength{\tabcolsep}{5.5pt}
\begin{lrbox}{\suppTableBox}\begin{tabular}{l|l|cccccc|c}
\toprule
\multicolumn{1}{c|}{\multirow{2}{*}{{\textbf{Type}}}}
 & \multicolumn{1}{c|}{\multirow{2}{*}{{\textbf{Method}}}}
 & \multicolumn{2}{c}{\textbf{Train: FiveK}}
 & \multicolumn{2}{c}{\textbf{Train: HDR+}}
 & \multicolumn{2}{c|}{\textbf{Train: PPR10K}}
 & \multirow{2}{*}{{\textbf{Avg.}}} \\
\cmidrule(lr){3-4} \cmidrule(lr){5-6} \cmidrule(lr){7-8}
 & & {Test: HDR+}
 & {Test: PPR10K}
 & {Test: FiveK}
 & {Test: PPR10K}
 & {Test: FiveK}
 & {Test: HDR+}
 & \\

\midrule
 & Default & 15.522 & 9.778 & 12.386 & 9.778 & 12.386 & 15.522 & 12.562  \\

\midrule
\multirow{4}{*}{\textbf{Paired supervision}}
 & CSRNet~\cite{he2020conditional} & \rankC 11.030 & 10.584 & 10.795 & 12.419 & \rankB 9.131 & \rankA 10.132 & \rankC 10.682  \\
 & Harmonizer~\cite{ke2022harmonizer} & 11.262 & 9.951 & \rankC 10.672 & 11.537 & 11.067 & 11.691 & 11.030  \\
 & Qin~\etal~\cite{qin2022attention} & 11.476 & \rankC 9.443 & 11.121 & 11.883 & \rankC 9.557 & 10.629 & 10.685  \\
 & PQDynamicISP~\cite{yoshimura2024pqdynamicisp} & 11.164 & 10.040 & 11.458 & 11.466 & 10.477 & 11.007 & 10.935  \\

\midrule
\multirow{3}{*}{\textbf{Unpaired supervision}}
 & Zeng~\etal~(unpaired)~\cite{zeng2022learning} & 12.628 & 10.561 & 13.458 & 11.782 & 11.710 & 12.868 & 12.168  \\
 & Exposure~\cite{hu2018exposure} & 12.672 & 12.519 & 13.600 & 10.831 & 12.651 & 14.014 & 12.714  \\
 & Kosugi and Yamasaki~\cite{kosugi2020unpaired} & 12.675 & 9.497 & 14.883 & 13.795 & 11.166 & 11.566 & 12.263  \\

\midrule
\multirow{2}{*}{\textbf{Language guided}}
 & LangColor~\cite{mayer2025language} (original) & 16.323 & 10.617 & 13.860 & 10.617 & 13.860 & 16.323 & 13.600  \\
 & LangColor~\cite{mayer2025language} (our space) & 19.383 & 10.596 & 20.104 & \rankC 10.596 & 20.104 & 19.383 & 16.694  \\

\midrule
\multirow{2}{*}{\textbf{Zero reference}}
 & Ours (per-image) & \rankA 10.427{\suppTableSD$\pm$0.007} & \rankA 6.896{\suppTableSD$\pm$0.003} & \rankB 10.060{\suppTableSD$\pm$0.026} & \rankA 6.896{\suppTableSD$\pm$0.003} & 10.060{\suppTableSD$\pm$0.026} & \rankB 10.427{\suppTableSD$\pm$0.007} & \rankA 9.128{\suppTableSD$\pm$0.009}  \\
 & Ours (predictor) & \rankB 10.873{\suppTableSD$\pm$0.166} & \rankB 8.632{\suppTableSD$\pm$0.359} & \rankA 9.970{\suppTableSD$\pm$0.284} & \rankB 8.451{\suppTableSD$\pm$0.171} & \rankA 8.695{\suppTableSD$\pm$0.051} & \rankC 10.450{\suppTableSD$\pm$0.175} & \rankB 9.512{\suppTableSD$\pm$0.139}  \\
\bottomrule
\end{tabular}\end{lrbox}
\scalebox{\suppTableScale}{\usebox{\suppTableBox}}
\end{table*}

% Numbers are filled ONLY from the formal cell registry
% (outputs/analysis/formal_cell_registry/registry.json); cross-domain cells only.
% LangColor rows: reports/saki_benchmark/retouching_main.md LangColor section (formal), filled 2026-10-28;
% train-free, so each test-set value fills both columns with that test set.
% 2026-10-29: Ours (per-image) = mean and sample std of the 5 GD runs (formal run + repeats 2-5, REF-4
% scores_summary_icc.json at the reported step); ranks recomputed on the 3-decimal means.

\ifdefined\suppTableStyle\else% Fixed supplementary table typography, matched to the rendered Table S20.
\newsavebox{\suppTableBox}
\newcommand{\suppTableStyle}{%
  \small
  \setlength{\tabcolsep}{6pt}%
  \renewcommand{\arraystretch}{1}%
  \setlength{\extrarowheight}{0pt}}
\newcommand{\suppTableSD}{\scriptsize}
% A constant scale reproduces S20's effective 7.2 bp type in every table.
\newcommand{\suppTableScale}{0.80325}
\captionsetup[table]{font=small,skip=3pt}
\fi
\begin{table*}[htbp]

\centering

\caption{Cross-domain LPIPS ($\downarrow$) for retouching tuning. Both modes of ours are the mean $\pm$ std over five runs. Default renders each image with the default parameters, which leave it unchanged and from which the per-image mode starts. Default already performs well on PPR10K because the inputs of this dataset have already been adjusted and its expert retouches only make finer adjustments to them. Default is not ranked. The best, second and third results are shaded \rankkey{rankfirst}{red}, \rankkey{ranksecond}{orange} and \rankkey{rankthird}{yellow}. Since Default, LangColor and Ours (per-image) are training-free, their values repeat across all columns that share the same test set. Avg.\ denotes the arithmetic mean over the six cross-domain train/test pairs.}
\label{tab:crossretouchinglpips}
\suppTableStyle\setlength{\tabcolsep}{5.5pt}
\begin{lrbox}{\suppTableBox}\begin{tabular}{l|l|cccccc|c}
\toprule
\multicolumn{1}{c|}{\multirow{2}{*}{{\textbf{Type}}}}
 & \multicolumn{1}{c|}{\multirow{2}{*}{{\textbf{Method}}}}
 & \multicolumn{2}{c}{\textbf{Train: FiveK}}
 & \multicolumn{2}{c}{\textbf{Train: HDR+}}
 & \multicolumn{2}{c|}{\textbf{Train: PPR10K}}
 & \multirow{2}{*}{{\textbf{Avg.}}} \\
\cmidrule(lr){3-4} \cmidrule(lr){5-6} \cmidrule(lr){7-8}
 & & {Test: HDR+}
 & {Test: PPR10K}
 & {Test: FiveK}
 & {Test: PPR10K}
 & {Test: FiveK}
 & {Test: HDR+}
 & \\

\midrule
 & Default & 0.236 & 0.091 & 0.146 & 0.091 & 0.146 & 0.236 & 0.158  \\

\midrule
\multirow{4}{*}{\textbf{Paired supervision}}
 & CSRNet~\cite{he2020conditional} & 0.205 & 0.118 & \rankA 0.123 & 0.165 & \rankC 0.119 & \rankB 0.169 & 0.150  \\
 & Harmonizer~\cite{ke2022harmonizer} & 0.208 & 0.115 & 0.134 & 0.147 & 0.141 & 0.192 & 0.156  \\
 & Qin~\etal~\cite{qin2022attention} & 0.215 & 0.109 & \rankC 0.130 & 0.152 & \rankB 0.114 & 0.172 & \rankC 0.149  \\
 & PQDynamicISP~\cite{yoshimura2024pqdynamicisp} & \rankC 0.200 & 0.114 & 0.173 & 0.144 & 0.123 & 0.179 & 0.155  \\

\midrule
\multirow{3}{*}{\textbf{Unpaired supervision}}
 & Zeng~\etal~(unpaired)~\cite{zeng2022learning} & 0.249 & 0.135 & 0.191 & 0.171 & 0.158 & 0.223 & 0.188  \\
 & Exposure~\cite{hu2018exposure} & 0.255 & 0.146 & 0.211 & \rankC 0.108 & 0.184 & 0.225 & 0.188  \\
 & Kosugi and Yamasaki~\cite{kosugi2020unpaired} & 0.220 & \rankC 0.098 & 0.251 & 0.202 & 0.157 & 0.186 & 0.186  \\

\midrule
\multirow{2}{*}{\textbf{Language guided}}
 & LangColor~\cite{mayer2025language} (original) & 0.265 & 0.115 & 0.194 & 0.115 & 0.194 & 0.265 & 0.192  \\
 & LangColor~\cite{mayer2025language} (our space) & 0.336 & 0.114 & 0.281 & 0.114 & 0.281 & 0.336 & 0.244  \\

\midrule
\multirow{2}{*}{\textbf{Zero reference}}
 & Ours (per-image) & \rankA 0.161{\suppTableSD$\pm$0.000} & \rankA 0.065{\suppTableSD$\pm$0.000} & \rankB 0.126{\suppTableSD$\pm$0.000} & \rankA 0.065{\suppTableSD$\pm$0.000} & 0.126{\suppTableSD$\pm$0.000} & \rankA 0.161{\suppTableSD$\pm$0.000} & \rankA 0.118{\suppTableSD$\pm$0.000}  \\
 & Ours (predictor) & \rankB 0.174{\suppTableSD$\pm$0.003} & \rankB 0.088{\suppTableSD$\pm$0.004} & \rankA 0.123{\suppTableSD$\pm$0.002} & \rankB 0.080{\suppTableSD$\pm$0.001} & \rankA 0.112{\suppTableSD$\pm$0.001} & \rankC 0.171{\suppTableSD$\pm$0.002} & \rankB 0.125{\suppTableSD$\pm$0.001}  \\
\bottomrule
\end{tabular}\end{lrbox}
\scalebox{\suppTableScale}{\usebox{\suppTableBox}}
\end{table*}

% Numbers are filled ONLY from the formal cell registry
% (outputs/analysis/formal_cell_registry/registry.json); cross-domain cells only.
% LangColor rows: reports/saki_benchmark/retouching_main.md LangColor section (formal), filled 2026-10-28;
% train-free, so each test-set value fills both columns with that test set.
% 2026-10-29: Ours (per-image) = mean and sample std of the 5 GD runs (formal run + repeats 2-5, REF-4
% scores_summary_icc.json at the reported step); ranks recomputed on the 3-decimal means.

\ifdefined\suppTableStyle\else% Fixed supplementary table typography, matched to the rendered Table S20.
\newsavebox{\suppTableBox}
\newcommand{\suppTableStyle}{%
  \small
  \setlength{\tabcolsep}{6pt}%
  \renewcommand{\arraystretch}{1}%
  \setlength{\extrarowheight}{0pt}}
\newcommand{\suppTableSD}{\scriptsize}
% A constant scale reproduces S20's effective 7.2 bp type in every table.
\newcommand{\suppTableScale}{0.80325}
\captionsetup[table]{font=small,skip=3pt}
\fi
\begin{table*}[t]

\centering

\caption{Cross-domain MANIQA~\cite{yang2022maniqa} ($\uparrow$) for retouching tuning. The metric uses only the rendered output. Both modes of ours are the mean $\pm$ std over five runs. Default renders each image with the default parameters, which leave it unchanged and from which the per-image mode starts. Default already performs well on PPR10K because the inputs of this dataset have already been adjusted and its expert retouches only make finer adjustments to them. Default is not ranked. The best, second and third results are shaded \rankkey{rankfirst}{red}, \rankkey{ranksecond}{orange} and \rankkey{rankthird}{yellow}. Since Default, LangColor and Ours (per-image) are training-free, their values repeat across all columns that share the same test set. Avg.\ denotes the arithmetic mean over the six cross-domain train/test pairs.}
\label{tab:supp_crossretouching_nr1}
\suppTableStyle\setlength{\tabcolsep}{5.5pt}
\begin{lrbox}{\suppTableBox}\begin{tabular}{l|l|cccccc|c}
\toprule
\multicolumn{1}{c|}{\multirow{2}{*}{{\textbf{Type}}}}
 & \multicolumn{1}{c|}{\multirow{2}{*}{{\textbf{Method}}}}
 & \multicolumn{2}{c}{\textbf{Train: FiveK}}
 & \multicolumn{2}{c}{\textbf{Train: HDR+}}
 & \multicolumn{2}{c|}{\textbf{Train: PPR10K}}
 & \multirow{2}{*}{{\textbf{Avg.}}} \\
\cmidrule(lr){3-4} \cmidrule(lr){5-6} \cmidrule(lr){7-8}
 & & {Test: HDR+}
 & {Test: PPR10K}
 & {Test: FiveK}
 & {Test: PPR10K}
 & {Test: FiveK}
 & {Test: HDR+}
 & \\

\midrule
 & Default & 0.396 & 0.509 & 0.385 & 0.509 & 0.385 & 0.396 & 0.430 \\

\midrule
\multirow{4}{*}{\textbf{Paired supervision}}
 & CSRNet~\cite{he2020conditional} & \rankC 0.420 & 0.522 & \rankC 0.390 & 0.496 & 0.386 & 0.411 & \rankC 0.438 \\
 & Harmonizer~\cite{ke2022harmonizer} & 0.417 & 0.517 & 0.383 & 0.480 & 0.382 & 0.412 & 0.432 \\
 & Qin~\etal~\cite{qin2022attention} & 0.417 & \rankB 0.526 & 0.387 & 0.497 & 0.387 & 0.412 & \rankC 0.438 \\
 & PQDynamicISP~\cite{yoshimura2024pqdynamicisp} & \rankB 0.421 & \rankC 0.524 & 0.382 & 0.496 & \rankC 0.388 & \rankC 0.413 & 0.437 \\

\midrule
\multirow{3}{*}{\textbf{Unpaired supervision}}
 & Zeng~\etal~(unpaired)~\cite{zeng2022learning} & 0.411 & 0.513 & 0.382 & 0.499 & 0.384 & 0.405 & 0.432 \\
 & Exposure~\cite{hu2018exposure} & 0.412 & 0.513 & 0.366 & 0.499 & 0.380 & 0.407 & 0.429 \\
 & Kosugi and Yamasaki~\cite{kosugi2020unpaired} & 0.411 & 0.507 & 0.382 & 0.480 & 0.383 & 0.411 & 0.429 \\

\midrule
\multirow{2}{*}{\textbf{Language guided}}
 & LangColor~\cite{mayer2025language} (original) & 0.395 & 0.508 & 0.382 & \rankC 0.508 & 0.382 & 0.395 & 0.428 \\
 & LangColor~\cite{mayer2025language} (our space) & 0.370 & 0.500 & 0.365 & 0.500 & 0.365 & 0.370 & 0.412 \\

\midrule
\multirow{2}{*}{\textbf{Zero reference}}
 & Ours (per-image) & \rankA 0.425{\suppTableSD$\pm$0.000} & \rankA 0.527{\suppTableSD$\pm$0.000} & \rankA 0.401{\suppTableSD$\pm$0.000} & \rankA 0.527{\suppTableSD$\pm$0.000} & \rankA 0.401{\suppTableSD$\pm$0.000} & \rankA 0.425{\suppTableSD$\pm$0.000} & \rankA 0.451{\suppTableSD$\pm$0.000} \\
 & Ours (predictor) & \rankC 0.420{\suppTableSD$\pm$0.000} & 0.518{\suppTableSD$\pm$0.002} & \rankB 0.396{\suppTableSD$\pm$0.001} & \rankB 0.515{\suppTableSD$\pm$0.002} & \rankB 0.395{\suppTableSD$\pm$0.001} & \rankB 0.418{\suppTableSD$\pm$0.000} & \rankB 0.444{\suppTableSD$\pm$0.001} \\
\bottomrule
\end{tabular}\end{lrbox}
\scalebox{\suppTableScale}{\usebox{\suppTableBox}}
\end{table*}

% Numbers are filled ONLY from the formal cell registry
% (outputs/analysis/formal_cell_registry/registry.json); cross-domain cells only.
% Filled 2026-10-29 from reports/saki_benchmark/retouching_main.md (formal): SOTA rows from the main table;
% Ours (per-image) = mean and sample std of the 5 GD runs (formal run + repeats 2-5, the "Ours GD - 5 runs" NR-9 table);
% predictor = effnetv2_s 5-seed mean and sample std; Avg. std over the per-run / per-seed averages; LangColor rows from the
% LangColor section. Train-free rows fill each column with that column's test set. Ranks on the 3-decimal means; ties share a shade.

\ifdefined\suppTableStyle\else% Fixed supplementary table typography, matched to the rendered Table S20.
\newsavebox{\suppTableBox}
\newcommand{\suppTableStyle}{%
  \small
  \setlength{\tabcolsep}{6pt}%
  \renewcommand{\arraystretch}{1}%
  \setlength{\extrarowheight}{0pt}}
\newcommand{\suppTableSD}{\scriptsize}
% A constant scale reproduces S20's effective 7.2 bp type in every table.
\newcommand{\suppTableScale}{0.80325}
\captionsetup[table]{font=small,skip=3pt}
\fi
\begin{table*}[t]

\centering

\caption{Cross-domain MUSIQ~\cite{ke2021musiq} ($\uparrow$) for retouching tuning. The metric uses only the rendered output. Both modes of ours are the mean $\pm$ std over five runs. Default renders each image with the default parameters, which leave it unchanged and from which the per-image mode starts. Default already performs well on PPR10K because the inputs of this dataset have already been adjusted and its expert retouches only make finer adjustments to them. Default is not ranked. The best, second and third results are shaded \rankkey{rankfirst}{red}, \rankkey{ranksecond}{orange} and \rankkey{rankthird}{yellow}. Since Default, LangColor and Ours (per-image) are training-free, their values repeat across all columns that share the same test set. Avg.\ denotes the arithmetic mean over the six cross-domain train/test pairs.}
\label{tab:supp_crossretouching_nr2}
\suppTableStyle\setlength{\tabcolsep}{5.5pt}
\begin{lrbox}{\suppTableBox}\begin{tabular}{l|l|cccccc|c}
\toprule
\multicolumn{1}{c|}{\multirow{2}{*}{{\textbf{Type}}}}
 & \multicolumn{1}{c|}{\multirow{2}{*}{{\textbf{Method}}}}
 & \multicolumn{2}{c}{\textbf{Train: FiveK}}
 & \multicolumn{2}{c}{\textbf{Train: HDR+}}
 & \multicolumn{2}{c|}{\textbf{Train: PPR10K}}
 & \multirow{2}{*}{{\textbf{Avg.}}} \\
\cmidrule(lr){3-4} \cmidrule(lr){5-6} \cmidrule(lr){7-8}
 & & {Test: HDR+}
 & {Test: PPR10K}
 & {Test: FiveK}
 & {Test: PPR10K}
 & {Test: FiveK}
 & {Test: HDR+}
 & \\

\midrule
 & Default & 61.051 & 70.601 & 65.250 & 70.601 & 65.250 & 61.051 & 65.634 \\

\midrule
\multirow{4}{*}{\textbf{Paired supervision}}
 & CSRNet~\cite{he2020conditional} & 63.992 & 70.518 & \rankA 67.482 & 69.181 & 66.833 & 65.119 & 67.188 \\
 & Harmonizer~\cite{ke2022harmonizer} & 63.863 & 70.267 & 66.851 & 68.726 & 66.364 & 65.551 & 66.937 \\
 & Qin~\etal~\cite{qin2022attention} & 63.835 & \rankC 70.672 & 67.272 & 69.171 & \rankC 66.916 & \rankB 65.699 & \rankC 67.261 \\
 & PQDynamicISP~\cite{yoshimura2024pqdynamicisp} & \rankC 64.127 & 70.449 & 67.221 & 69.112 & 66.666 & 65.581 & 67.193 \\

\midrule
\multirow{3}{*}{\textbf{Unpaired supervision}}
 & Zeng~\etal~(unpaired)~\cite{zeng2022learning} & 62.182 & 69.306 & 65.638 & 69.305 & 66.112 & 63.601 & 66.024 \\
 & Exposure~\cite{hu2018exposure} & 62.114 & 69.294 & 65.247 & 70.082 & 65.869 & 63.897 & 66.084 \\
 & Kosugi and Yamasaki~\cite{kosugi2020unpaired} & 63.219 & 70.084 & 65.448 & 68.479 & 65.884 & 64.465 & 66.263 \\

\midrule
\multirow{2}{*}{\textbf{Language guided}}
 & LangColor~\cite{mayer2025language} (original) & 60.851 & 70.315 & 64.823 & \rankC 70.315 & 64.823 & 60.851 & 65.330 \\
 & LangColor~\cite{mayer2025language} (our space) & 56.473 & 69.871 & 60.448 & 69.871 & 60.448 & 56.473 & 62.264 \\

\midrule
\multirow{2}{*}{\textbf{Zero reference}}
 & Ours (per-image) & \rankA 65.935{\suppTableSD$\pm$0.004} & \rankA 72.556{\suppTableSD$\pm$0.002} & \rankC 67.383{\suppTableSD$\pm$0.004} & \rankA 72.556{\suppTableSD$\pm$0.002} & \rankA 67.383{\suppTableSD$\pm$0.004} & \rankA 65.935{\suppTableSD$\pm$0.004} & \rankA 68.625{\suppTableSD$\pm$0.001} \\
 & Ours (predictor) & \rankB 64.896{\suppTableSD$\pm$0.104} & \rankB 70.787{\suppTableSD$\pm$0.190} & \rankB 67.469{\suppTableSD$\pm$0.065} & \rankB 71.362{\suppTableSD$\pm$0.273} & \rankB 67.317{\suppTableSD$\pm$0.045} & \rankC 65.601{\suppTableSD$\pm$0.114} & \rankB 67.905{\suppTableSD$\pm$0.042} \\
\bottomrule
\end{tabular}\end{lrbox}
\scalebox{\suppTableScale}{\usebox{\suppTableBox}}
\end{table*}

% Numbers are filled ONLY from the formal cell registry
% (outputs/analysis/formal_cell_registry/registry.json); cross-domain cells only.
% Filled 2026-10-29 from reports/saki_benchmark/retouching_main.md (formal): SOTA rows from the main table;
% Ours (per-image) = mean and sample std of the 5 GD runs (formal run + repeats 2-5, the "Ours GD - 5 runs" NR-9 table);
% predictor = effnetv2_s 5-seed mean and sample std; Avg. std over the per-run / per-seed averages; LangColor rows from the
% LangColor section. Train-free rows fill each column with that column's test set. Ranks on the 3-decimal means; ties share a shade.

\ifdefined\suppTableStyle\else% Fixed supplementary table typography, matched to the rendered Table S20.
\newsavebox{\suppTableBox}
\newcommand{\suppTableStyle}{%
  \small
  \setlength{\tabcolsep}{6pt}%
  \renewcommand{\arraystretch}{1}%
  \setlength{\extrarowheight}{0pt}}
\newcommand{\suppTableSD}{\scriptsize}
% A constant scale reproduces S20's effective 7.2 bp type in every table.
\newcommand{\suppTableScale}{0.80325}
\captionsetup[table]{font=small,skip=3pt}
\fi
\begin{table*}[t]

\centering
\caption{Ablation of the optimizer and of the evaluator of the per-image mode for ISP tuning. MANIQA~\cite{yang2022maniqa} and MUSIQ~\cite{ke2021musiq} use only the rendered output. The first row is ours, the second block fixes RALI and replaces the optimizer, and the third block fixes gradient ascent with Adam and replaces RALI. All other settings follow \cref{M-sec:exp_implementation}.  The best, second and third results in each column are shaded \rankkey{rankfirst}{red}, \rankkey{ranksecond}{orange} and \rankkey{rankthird}{yellow}; values tied at the displayed precision share the same shade.}
\label{tab:supp_eval_isp}
\suppTableStyle
\begin{lrbox}{\suppTableBox}\begin{tabular}{l|cccccc|cccccc}
\toprule
\multirow{2}{*}{\textbf{Setting}} & \multicolumn{6}{c|}{\textbf{FiveK}} & \multicolumn{6}{c}{\textbf{HDR+}} \\
\cmidrule(lr){2-7} \cmidrule(lr){8-13}
 & PSNR$\uparrow$ & SSIM$\uparrow$ & $\Delta E_{00}$$\downarrow$ & LPIPS$\downarrow$ & MANIQA$\uparrow$ & MUSIQ$\uparrow$ & PSNR$\uparrow$ & SSIM$\uparrow$ & $\Delta E_{00}$$\downarrow$ & LPIPS$\downarrow$ & MANIQA$\uparrow$ & MUSIQ$\uparrow$ \\
\midrule
Adam + RALI~\cite{zhao2025reasoning} (Ours) & \rankA 19.423 & \rankA 0.775 & \rankA 10.160 & \rankC 0.189 & \rankA 0.586 & \rankA 70.372 & \rankA 18.964 & \rankA 0.698 & \rankA 11.096 & \rankA 0.211 & \rankA 0.601 & \rankA 67.974 \\
\midrule
CMA-ES~\cite{hansen2001cmaes} & \rankC 19.208 & \rankB 0.772 & \rankC 10.787 & \rankA 0.186 & \rankB 0.582 & \rankC 70.085 & \rankC 18.668 & \rankB 0.686 & 11.942 & \rankB 0.216 & \rankB 0.598 & \rankB 67.916 \\
TPE~\cite{bergstra2011tpe} & \rankB 19.228 & \rankB 0.772 & 10.891 & \rankB 0.188 & \rankB 0.582 & 70.058 & \rankB 18.684 & \rankC 0.683 & \rankC 11.895 & \rankC 0.217 & \rankC 0.597 & \rankC 67.854 \\
REINFORCE~\cite{williams1992reinforce} & 19.042 & \rankC 0.769 & 11.517 & 0.197 & 0.579 & 69.853 & 18.246 & 0.678 & 12.710 & 0.228 & 0.593 & 67.667 \\
\midrule
CLIP-IQA~\cite{wang2023exploring} & 17.281 & 0.718 & 14.066 & 0.238 & 0.560 & 68.555 & 16.151 & 0.578 & 15.647 & 0.306 & 0.560 & 64.969 \\
LIQE~\cite{zhang2023liqe} & 19.014 & 0.765 & \rankB 10.786 & 0.196 & \rankC 0.581 & \rankB 70.237 & 18.252 & 0.676 & \rankB 11.600 & 0.224 & \rankC 0.597 & 67.824 \\
LAION Aesthetics~\cite{schuhmann2022laion} & 16.677 & 0.703 & 16.502 & 0.269 & 0.548 & 67.456 & 15.780 & 0.564 & 17.141 & 0.327 & 0.536 & 63.350 \\
FGAesQ~\cite{yang2026finegrained} & 16.605 & 0.698 & 16.196 & 0.277 & 0.555 & 67.940 & 15.751 & 0.573 & 16.997 & 0.323 & 0.552 & 64.163 \\
NIMA~\cite{talebi2018nima} & 15.191 & 0.650 & 18.947 & 0.312 & 0.533 & 66.609 & 14.715 & 0.534 & 19.096 & 0.355 & 0.532 & 63.143 \\
TOPIQ (IAA)~\cite{chen2024topiq} & 15.404 & 0.658 & 18.580 & 0.297 & 0.540 & 67.240 & 14.903 & 0.525 & 18.336 & 0.343 & 0.535 & 63.561 \\
NIQE~\cite{mittal2012making} & 15.070 & 0.618 & 18.669 & 0.305 & 0.510 & 65.917 & 14.668 & 0.488 & 18.758 & 0.355 & 0.496 & 61.689 \\
ARNIQA~\cite{agnolucci2024arniqa} & 16.854 & 0.713 & 14.880 & 0.253 & 0.548 & 67.918 & 16.113 & 0.591 & 15.659 & 0.296 & 0.555 & 64.686 \\
NIMA (KonIQ)~\cite{talebi2018nima} & 17.946 & 0.741 & 13.121 & 0.228 & 0.562 & 68.969 & 16.821 & 0.625 & 14.540 & 0.276 & 0.575 & 66.350 \\
QualiCLIP+~\cite{agnolucci2024qualityclip} & 18.341 & 0.741 & 12.052 & 0.219 & 0.566 & 69.166 & 16.848 & 0.607 & 14.181 & 0.277 & 0.571 & 65.853 \\
TOPIQ (KonIQ)~\cite{chen2024topiq} & 18.109 & 0.745 & 12.360 & 0.216 & 0.570 & 69.671 & 16.971 & 0.634 & 13.831 & 0.261 & 0.579 & 66.828 \\
\bottomrule
\end{tabular}\end{lrbox}
\scalebox{\suppTableScale}{\usebox{\suppTableBox}}
\end{table*}
% Source: reports/saki_benchmark/{isp,retouching}_ablation.md (ISP rerun-2026-10, retouching rerun-2026-09; n = 492 / 384 / 2286).
% Ours = mean of the 5 GD runs ("Ours GD - 5 runs" in reports/saki_benchmark/{isp,retouching}_main.md). Optimizer rows and
% MANIQA / MUSIQ added 2026-11-13; earlier evaluator REF-4 values kept from the 2026-11-12 table; ranks recomputed (dense on shown precision).
% 2026-11-21: MANIQA and MUSIQ evaluator rows removed (USER); remaining ranks unchanged (removed rows held no shaded rank).
% 2026-11-22: MUSIQ (AVA) evaluator row removed (USER); the row held no shaded rank, remaining ranks unchanged.

\ifdefined\suppTableStyle\else% Fixed supplementary table typography, matched to the rendered Table S20.
\newsavebox{\suppTableBox}
\newcommand{\suppTableStyle}{%
  \small
  \setlength{\tabcolsep}{6pt}%
  \renewcommand{\arraystretch}{1}%
  \setlength{\extrarowheight}{0pt}}
\newcommand{\suppTableSD}{\scriptsize}
% A constant scale reproduces S20's effective 7.2 bp type in every table.
\newcommand{\suppTableScale}{0.80325}
\captionsetup[table]{font=small,skip=3pt}
\fi
\begin{table*}[t]

\centering
\caption{Ablation of the optimizer and of the evaluator of the per-image mode for retouching tuning. The first row is ours, the second block fixes RALI and replaces the optimizer, and the third block fixes gradient ascent with Adam and replaces RALI. All other settings follow \cref{M-sec:exp_implementation}.  \Cref{tab:supp_eval_nr} reports MANIQA and MUSIQ for the same runs. The best, second and third results in each column are shaded \rankkey{rankfirst}{red}, \rankkey{ranksecond}{orange} and \rankkey{rankthird}{yellow}; values tied at the displayed precision share the same shade.}
\label{tab:supp_eval_retouching}
\suppTableStyle
\begin{lrbox}{\suppTableBox}\begin{tabular}{l|cccc|cccc|cccc}
\toprule
\multirow{2}{*}{\textbf{Setting}} & \multicolumn{4}{c|}{\textbf{FiveK}} & \multicolumn{4}{c|}{\textbf{HDR+}} & \multicolumn{4}{c}{\textbf{PPR10K}} \\
\cmidrule(lr){2-5} \cmidrule(lr){6-9} \cmidrule(lr){10-13}
 & PSNR$\uparrow$ & SSIM$\uparrow$ & $\Delta E_{00}$$\downarrow$ & LPIPS$\downarrow$ & PSNR$\uparrow$ & SSIM$\uparrow$ & $\Delta E_{00}$$\downarrow$ & LPIPS$\downarrow$ & PSNR$\uparrow$ & SSIM$\uparrow$ & $\Delta E_{00}$$\downarrow$ & LPIPS$\downarrow$ \\
\midrule
Adam + RALI~\cite{zhao2025reasoning} (Ours) & \rankA 20.553 & \rankA 0.826 & \rankA 10.060 & \rankA 0.126 & \rankA 20.394 & \rankA 0.782 & \rankA 10.427 & \rankA 0.161 & \rankA 23.534 & \rankA 0.932 & \rankA 6.896 & \rankA 0.065 \\
\midrule
CMA-ES~\cite{hansen2001cmaes} & 17.958 & 0.767 & 12.856 & 0.180 & 16.670 & 0.690 & 14.634 & 0.231 & 20.684 & 0.882 & 9.578 & 0.090 \\
TPE~\cite{bergstra2011tpe} & 17.664 & 0.769 & 14.158 & 0.191 & 16.111 & 0.701 & 16.040 & 0.247 & 20.710 & 0.884 & 9.595 & 0.089 \\
REINFORCE~\cite{williams1992reinforce} & 17.782 & 0.766 & 12.962 & 0.171 & 15.753 & 0.671 & 15.190 & 0.241 & 20.535 & 0.877 & 9.696 & 0.091 \\
\midrule
CLIP-IQA~\cite{wang2023exploring} & 19.149 & 0.793 & 13.325 & 0.181 & 16.453 & 0.657 & 15.118 & 0.248 & 19.223 & 0.847 & 12.178 & 0.132 \\
LIQE~\cite{zhang2023liqe} & \rankC 20.071 & \rankB 0.824 & \rankB 10.586 & \rankB 0.131 & \rankB 19.823 & 0.757 & \rankC 10.965 & \rankB 0.174 & \rankB 23.031 & \rankB 0.928 & \rankB 7.199 & \rankB 0.071 \\
LAION Aesthetics~\cite{schuhmann2022laion} & 19.736 & 0.803 & 11.338 & 0.150 & 18.284 & 0.696 & 12.589 & 0.209 & 20.630 & 0.889 & 10.334 & 0.106 \\
FGAesQ~\cite{yang2026finegrained} & 18.113 & 0.772 & 14.323 & 0.202 & 16.452 & 0.618 & 15.647 & 0.266 & 20.174 & 0.864 & 10.857 & 0.122 \\
NIMA~\cite{talebi2018nima} & 16.877 & 0.731 & 16.602 & 0.237 & 15.173 & 0.569 & 17.543 & 0.297 & 18.445 & 0.804 & 12.700 & 0.145 \\
TOPIQ (IAA)~\cite{chen2024topiq} & 17.583 & 0.755 & 15.839 & 0.227 & 15.715 & 0.584 & 16.823 & 0.289 & 18.980 & 0.832 & 12.584 & 0.146 \\
NIQE~\cite{mittal2012making} & 16.235 & 0.747 & 16.504 & 0.207 & 17.278 & 0.665 & 14.710 & 0.237 & 18.864 & 0.841 & 11.913 & 0.139 \\
ARNIQA~\cite{agnolucci2024arniqa} & 19.495 & 0.805 & 13.078 & 0.175 & 18.678 & 0.731 & 13.655 & 0.213 & 19.959 & 0.896 & 11.840 & 0.118 \\
NIMA (KonIQ)~\cite{talebi2018nima} & 19.958 & \rankC 0.817 & 10.960 & 0.145 & \rankC 19.637 & \rankC 0.758 & 11.084 & \rankC 0.177 & 20.837 & 0.908 & 9.707 & 0.098 \\
QualiCLIP+~\cite{agnolucci2024qualityclip} & \rankB 20.250 & 0.810 & \rankC 10.618 & \rankC 0.141 & 18.366 & 0.705 & 11.806 & 0.199 & \rankC 22.671 & \rankC 0.923 & \rankC 7.828 & \rankC 0.076 \\
TOPIQ (KonIQ)~\cite{chen2024topiq} & 19.916 & 0.813 & 10.851 & 0.144 & 19.478 & \rankB 0.761 & \rankB 10.886 & \rankC 0.177 & 20.757 & 0.908 & 9.441 & 0.098 \\
\bottomrule
\end{tabular}\end{lrbox}
\scalebox{\suppTableScale}{\usebox{\suppTableBox}}
\end{table*}
% Source: reports/saki_benchmark/{isp,retouching}_ablation.md (ISP rerun-2026-10, retouching rerun-2026-09; n = 492 / 384 / 2286).
% Ours = mean of the 5 GD runs ("Ours GD - 5 runs" in reports/saki_benchmark/{isp,retouching}_main.md). Optimizer rows and
% MANIQA / MUSIQ added 2026-11-13; earlier evaluator REF-4 values kept from the 2026-11-12 table; ranks recomputed (dense on shown precision).
% 2026-11-21: MANIQA and MUSIQ evaluator rows removed (USER); remaining ranks unchanged (removed rows held no shaded rank).
% 2026-11-22: MUSIQ (AVA) evaluator row removed (USER); the row held no shaded rank, remaining ranks unchanged.

\ifdefined\suppTableStyle\else% Fixed supplementary table typography, matched to the rendered Table S20.
\newsavebox{\suppTableBox}
\newcommand{\suppTableStyle}{%
  \small
  \setlength{\tabcolsep}{6pt}%
  \renewcommand{\arraystretch}{1}%
  \setlength{\extrarowheight}{0pt}}
\newcommand{\suppTableSD}{\scriptsize}
% A constant scale reproduces S20's effective 7.2 bp type in every table.
\newcommand{\suppTableScale}{0.80325}
\captionsetup[table]{font=small,skip=3pt}
\fi
\begin{table*}[t]

\centering
\caption{MANIQA~\cite{yang2022maniqa} and MUSIQ~\cite{ke2021musiq} scores for the runs in \cref{tab:supp_eval_retouching} for retouching tuning. Both metrics use only the rendered output. Row order matches \cref{tab:supp_eval_retouching}. The best, second and third results in each column are shaded \rankkey{rankfirst}{red}, \rankkey{ranksecond}{orange} and \rankkey{rankthird}{yellow}; values tied at the displayed precision share the same shade.}
\label{tab:supp_eval_nr}
\suppTableStyle
\begin{lrbox}{\suppTableBox}\begin{tabular}{l|cc|cc|cc}
\toprule
\multirow{2}{*}{\textbf{Setting}} & \multicolumn{2}{c|}{\textbf{FiveK}} & \multicolumn{2}{c|}{\textbf{HDR+}} & \multicolumn{2}{c}{\textbf{PPR10K}} \\
\cmidrule(lr){2-3} \cmidrule(lr){4-5} \cmidrule(lr){6-7}
 & MANIQA$\uparrow$ & MUSIQ$\uparrow$ & MANIQA$\uparrow$ & MUSIQ$\uparrow$ & MANIQA$\uparrow$ & MUSIQ$\uparrow$ \\
\midrule
Adam + RALI~\cite{zhao2025reasoning} (Ours) & \rankC 0.401 & \rankA 67.383 & \rankA 0.425 & \rankB 65.935 & \rankB 0.527 & \rankB 72.556 \\
\midrule
CMA-ES~\cite{hansen2001cmaes} & 0.388 & 65.286 & 0.416 & 63.832 & 0.513 & 71.080 \\
TPE~\cite{bergstra2011tpe} & 0.387 & 65.233 & 0.415 & 63.472 & 0.512 & 70.966 \\
REINFORCE~\cite{williams1992reinforce} & 0.388 & 65.080 & 0.413 & 62.607 & 0.510 & 70.785 \\
\midrule
CLIP-IQA~\cite{wang2023exploring} & 0.390 & 64.674 & 0.403 & 60.972 & 0.503 & 69.543 \\
LIQE~\cite{zhang2023liqe} & \rankB 0.402 & \rankB 67.316 & \rankB 0.424 & \rankA 66.180 & \rankC 0.526 & \rankC 72.285 \\
LAION Aesthetics~\cite{schuhmann2022laion} & 0.387 & 65.600 & 0.403 & 62.907 & 0.502 & 70.199 \\
FGAesQ~\cite{yang2026finegrained} & 0.394 & 64.843 & 0.410 & 61.838 & 0.514 & 70.017 \\
NIMA~\cite{talebi2018nima} & 0.387 & 63.550 & 0.401 & 60.390 & 0.510 & 69.398 \\
TOPIQ (IAA)~\cite{chen2024topiq} & 0.388 & 63.888 & 0.403 & 60.495 & 0.510 & 69.248 \\
NIQE~\cite{mittal2012making} & 0.370 & 64.777 & 0.396 & 63.103 & 0.494 & 69.834 \\
ARNIQA~\cite{agnolucci2024arniqa} & 0.396 & 65.667 & 0.417 & 63.861 & 0.516 & 71.246 \\
NIMA (KonIQ)~\cite{talebi2018nima} & 0.396 & \rankC 67.144 & 0.417 & \rankC 65.706 & 0.521 & 72.046 \\
QualiCLIP+~\cite{agnolucci2024qualityclip} & 0.396 & 66.694 & 0.407 & 63.833 & 0.517 & 71.873 \\
TOPIQ (KonIQ)~\cite{chen2024topiq} & \rankA 0.403 & 67.110 & \rankC 0.423 & 65.468 & \rankA 0.530 & \rankA 72.694 \\
\bottomrule
\end{tabular}\end{lrbox}
\scalebox{\suppTableScale}{\usebox{\suppTableBox}}
\end{table*}
% Source: reports/saki_benchmark/{isp,retouching}_ablation.md (ISP rerun-2026-10, retouching rerun-2026-09; n = 492 / 384 / 2286).
% Ours = mean of the 5 GD runs ("Ours GD - 5 runs" in reports/saki_benchmark/{isp,retouching}_main.md). Optimizer rows and
% MANIQA / MUSIQ added 2026-11-13; earlier evaluator REF-4 values kept from the 2026-11-12 table; ranks recomputed (dense on shown precision).
% 2026-11-21: MANIQA and MUSIQ evaluator rows removed (USER); remaining ranks unchanged (removed rows held no shaded rank).
% 2026-11-22: MUSIQ (AVA) evaluator row removed (USER); the row held no shaded rank, remaining ranks unchanged.

\ifdefined\suppTableStyle\else% Fixed supplementary table typography, matched to the rendered Table S20.
\newsavebox{\suppTableBox}
\newcommand{\suppTableStyle}{%
  \small
  \setlength{\tabcolsep}{6pt}%
  \renewcommand{\arraystretch}{1}%
  \setlength{\extrarowheight}{0pt}}
\newcommand{\suppTableSD}{\scriptsize}
% A constant scale reproduces S20's effective 7.2 bp type in every table.
\newcommand{\suppTableScale}{0.80325}
\captionsetup[table]{font=small,skip=3pt}
\fi
\begin{table*}[t]

\centering
\caption{Predictor backbone ablation for ISP tuning, reported for each cross-domain train/test pair. The best, second and third results are shaded \rankkey{rankfirst}{red}, \rankkey{ranksecond}{orange} and \rankkey{rankthird}{yellow}. Avg.\ denotes the mean over the two pairs.}
\label{tab:supp_arch_isp}
\suppTableStyle
\begin{lrbox}{\suppTableBox}\begin{tabular}{l|l|cc|c}
\toprule
\textbf{Metric} & \textbf{Backbone} & \multicolumn{1}{c}{\textbf{Train: FiveK}} & \multicolumn{1}{c|}{\textbf{Train: HDR+}} & \multirow{2}{*}{\textbf{Avg.}} \\
\cmidrule(lr){3-3} \cmidrule(lr){4-4}
 & & Test: HDR+ & Test: FiveK & \\
\midrule
\multirow{6}{*}{PSNR (dB) $\uparrow$} & Lightweight CNN + MLP & 18.532 & 19.048 & 18.790 \\
 & Hybrid conv.--attention & 18.352 & 19.032 & 18.692 \\
 & Mamba-T & 18.482 & 19.189 & 18.836 \\
 & ConvNeXt-S & \rankB 18.974 & \rankB 19.257 & \rankB 19.115  \\
 & SwinV2-T & \rankA 18.997 & \rankA 19.384 & \rankA 19.191  \\
 & EfficientNetV2-S (ours) & \rankC 18.773 & \rankC 19.238 & \rankC 19.005  \\
\midrule
\multirow{6}{*}{SSIM $\uparrow$} & Lightweight CNN + MLP & \rankC 0.675 & 0.770 & 0.722  \\
 & Hybrid conv.--attention & 0.670 & 0.772 & 0.721 \\
 & Mamba-T & \rankC 0.675 & 0.774 & 0.724  \\
 & ConvNeXt-S & \rankA 0.696 & \rankC 0.776 & \rankB 0.736  \\
 & SwinV2-T & \rankA 0.696 & \rankA 0.778 & \rankA 0.737  \\
 & EfficientNetV2-S (ours) & \rankB 0.691 & \rankB 0.777 & \rankC 0.734  \\
\midrule
\multirow{6}{*}{$\Delta E_{00}$ $\downarrow$} & Lightweight CNN + MLP & 11.859 & 11.500 & 11.679 \\
 & Hybrid conv.--attention & 11.699 & 11.205 & 11.452 \\
 & Mamba-T & 12.057 & 10.939 & 11.498 \\
 & ConvNeXt-S & \rankA 10.832 & \rankB 10.901 & \rankB 10.867  \\
 & SwinV2-T & \rankB 10.883 & \rankA 10.747 & \rankA 10.815  \\
 & EfficientNetV2-S (ours) & \rankC 11.099 & \rankC 10.913 & \rankC 11.006  \\
\midrule
\multirow{6}{*}{LPIPS $\downarrow$} & Lightweight CNN + MLP & 0.234 & 0.204 & 0.219 \\
 & Hybrid conv.--attention & 0.234 & 0.200 & 0.217 \\
 & Mamba-T & 0.237 & 0.196 & 0.217 \\
 & ConvNeXt-S & \rankB 0.212 & \rankC 0.195 & \rankB 0.203  \\
 & SwinV2-T & \rankA 0.211 & \rankA 0.193 & \rankA 0.202  \\
 & EfficientNetV2-S (ours) & \rankC 0.216 & \rankB 0.194 & \rankC 0.205  \\
\midrule
\multirow{6}{*}{MANIQA $\uparrow$} & Lightweight CNN + MLP & 0.589 & 0.576 & 0.582 \\
 & Hybrid conv.--attention & 0.589 & 0.578 & \rankC 0.584 \\
 & Mamba-T & 0.590 & 0.578 & \rankC 0.584 \\
 & ConvNeXt-S & \rankA 0.598 & \rankB 0.582 & \rankA 0.590 \\
 & SwinV2-T & \rankB 0.597 & \rankA 0.583 & \rankA 0.590 \\
 & EfficientNetV2-S (ours) & \rankC 0.596 & \rankC 0.579 & \rankB 0.587 \\
\midrule
\multirow{6}{*}{MUSIQ $\uparrow$} & Lightweight CNN + MLP & 67.227 & 69.260 & 68.244 \\
 & Hybrid conv.--attention & 67.342 & 69.439 & 68.391 \\
 & Mamba-T & 67.209 & 69.552 & 68.380 \\
 & ConvNeXt-S & \rankB 67.896 & \rankB 69.926 & \rankB 68.911 \\
 & SwinV2-T & \rankA 67.943 & \rankA 69.969 & \rankA 68.956 \\
 & EfficientNetV2-S (ours) & \rankC 67.819 & \rankC 69.764 & \rankC 68.792 \\
\bottomrule
\end{tabular}\end{lrbox}
\scalebox{\suppTableScale}{\usebox{\suppTableBox}}
\end{table*}

\ifdefined\suppTableStyle\else% Fixed supplementary table typography, matched to the rendered Table S20.
\newsavebox{\suppTableBox}
\newcommand{\suppTableStyle}{%
  \small
  \setlength{\tabcolsep}{6pt}%
  \renewcommand{\arraystretch}{1}%
  \setlength{\extrarowheight}{0pt}}
\newcommand{\suppTableSD}{\scriptsize}
% A constant scale reproduces S20's effective 7.2 bp type in every table.
\newcommand{\suppTableScale}{0.80325}
\captionsetup[table]{font=small,skip=3pt}
\fi
\begin{table*}[t]

\centering
\caption{Predictor backbone ablation for retouching tuning, reported for each cross-domain train/test pair. The best, second and third results are shaded \rankkey{rankfirst}{red}, \rankkey{ranksecond}{orange} and \rankkey{rankthird}{yellow}. Avg.\ denotes the mean over the six pairs.}
\label{tab:supp_arch_retouching}
\suppTableStyle
\begin{lrbox}{\suppTableBox}\begin{tabular}{l|l|cccccc|c}
\toprule
\textbf{Metric} & \textbf{Backbone} & \multicolumn{2}{c}{\textbf{Train: FiveK}} & \multicolumn{2}{c}{\textbf{Train: HDR+}} & \multicolumn{2}{c|}{\textbf{Train: PPR10K}} & \multirow{2}{*}{\textbf{Avg.}} \\
\cmidrule(lr){3-4} \cmidrule(lr){5-6} \cmidrule(lr){7-8}
 & & Test: HDR+ & Test: PPR10K & Test: FiveK & Test: PPR10K & Test: FiveK & Test: HDR+ & \\
\midrule
\multirow{6}{*}{PSNR (dB) $\uparrow$} & Lightweight CNN + MLP & \rankC 18.963 & \rankC 20.630 & 20.148 & 20.686 & \rankB 20.791 & \rankB 20.262 & \rankC 20.247  \\
 & Hybrid conv.--attention & 18.306 & \rankB 20.720 & 19.995 & \rankC 21.078 & 20.591 & 19.919 & 20.102  \\
 & Mamba-T & 18.792 & 20.603 & \rankB 20.398 & 21.054 & \rankC 20.685 & \rankC 20.159 & \rankB 20.282  \\
 & ConvNeXt-S & \rankA 19.557 & 19.979 & \rankC 20.229 & 20.020 & 19.850 & 19.637 & 19.879  \\
 & SwinV2-T & 18.948 & 20.127 & 19.590 & \rankB 21.891 & 19.585 & 19.720 & 19.977  \\
 & EfficientNetV2-S (ours) & \rankB 19.446 & \rankA 20.810 & \rankA 20.584 & \rankA 22.151 & \rankA 21.364 & \rankA 20.324 & \rankA 20.780  \\
\midrule
\multirow{6}{*}{SSIM $\uparrow$} & Lightweight CNN + MLP & 0.718 & \rankA 0.880 & \rankC 0.817 & 0.896 & \rankC 0.812 & \rankC 0.731 & 0.809  \\
 & Hybrid conv.--attention & 0.699 & \rankB 0.878 & 0.816 & 0.904 & \rankB 0.814 & 0.730 & 0.807  \\
 & Mamba-T & 0.712 & \rankC 0.874 & \rankB 0.819 & \rankC 0.905 & \rankB 0.814 & 0.730 & 0.809  \\
 & ConvNeXt-S & \rankA 0.763 & 0.862 & \rankC 0.817 & 0.898 & 0.811 & 0.728 & \rankB 0.813  \\
 & SwinV2-T & \rankC 0.740 & 0.861 & 0.812 & \rankA 0.922 & 0.805 & \rankB 0.734 & \rankC 0.812  \\
 & EfficientNetV2-S (ours) & \rankB 0.751 & 0.873 & \rankA 0.821 & \rankB 0.919 & \rankA 0.824 & \rankA 0.749 & \rankA 0.823  \\
\midrule
\multirow{6}{*}{$\Delta E_{00}$ $\downarrow$} & Lightweight CNN + MLP & 11.621 & 9.356 & \rankC 10.188 & 9.529 & 9.735 & 11.196 & 10.271  \\
 & Hybrid conv.--attention & 12.291 & \rankB 8.976 & 10.367 & \rankC 9.370 & \rankB 9.312 & \rankB 11.011 & \rankB 10.221  \\
 & Mamba-T & 11.954 & \rankC 9.193 & \rankA 9.916 & 9.669 & \rankC 9.628 & \rankC 11.053 & \rankC 10.236  \\
 & ConvNeXt-S & \rankA 10.859 & 9.401 & 10.294 & 9.559 & 10.404 & 11.492 & 10.335  \\
 & SwinV2-T & \rankC 11.381 & 9.330 & 10.908 & \rankA 8.430 & 10.649 & 11.420 & 10.353  \\
 & EfficientNetV2-S (ours) & \rankB 10.873 & \rankA 8.632 & \rankB 9.970 & \rankB 8.451 & \rankA 8.695 & \rankA 10.450 & \rankA 9.512  \\
\midrule
\multirow{6}{*}{LPIPS $\downarrow$} & Lightweight CNN + MLP & 0.189 & 0.093 & \rankB 0.123 & 0.095 & 0.126 & 0.186 & 0.136  \\
 & Hybrid conv.--attention & 0.203 & \rankA 0.087 & \rankB 0.123 & \rankC 0.091 & \rankB 0.116 & \rankB 0.184 & \rankC 0.134  \\
 & Mamba-T & 0.197 & \rankC 0.092 & \rankA 0.121 & 0.093 & \rankC 0.119 & \rankB 0.184 & 0.135  \\
 & ConvNeXt-S & \rankA 0.172 & \rankC 0.092 & \rankC 0.125 & 0.104 & 0.120 & 0.190 & \rankC 0.134  \\
 & SwinV2-T & \rankC 0.183 & 0.094 & 0.128 & \rankA 0.079 & 0.124 & \rankC 0.185 & \rankB 0.132  \\
 & EfficientNetV2-S (ours) & \rankB 0.174 & \rankB 0.088 & \rankB 0.123 & \rankB 0.080 & \rankA 0.112 & \rankA 0.171 & \rankA 0.125  \\
\midrule
\multirow{6}{*}{MANIQA $\uparrow$} & Lightweight CNN + MLP & 0.414 & \rankB 0.519 & 0.391 & \rankC 0.505 & 0.392 & \rankC 0.415 & 0.439 \\
 & Hybrid conv.--attention & \rankC 0.416 & \rankB 0.519 & \rankC 0.393 & 0.504 & \rankC 0.393 & \rankC 0.415 & \rankC 0.440 \\
 & Mamba-T & \rankC 0.416 & \rankC 0.518 & \rankC 0.393 & \rankB 0.508 & \rankC 0.393 & \rankC 0.415 & \rankC 0.440 \\
 & ConvNeXt-S & \rankA 0.422 & \rankA 0.521 & \rankB 0.395 & 0.490 & \rankB 0.394 & \rankB 0.417 & \rankC 0.440 \\
 & SwinV2-T & \rankB 0.420 & \rankA 0.521 & \rankC 0.393 & \rankA 0.515 & 0.392 & \rankC 0.415 & \rankB 0.443 \\
 & EfficientNetV2-S (ours) & \rankB 0.420 & \rankC 0.518 & \rankA 0.396 & \rankA 0.515 & \rankA 0.395 & \rankA 0.418 & \rankA 0.444 \\
\midrule
\multirow{6}{*}{MUSIQ $\uparrow$} & Lightweight CNN + MLP & 64.224 & 70.880 & 67.066 & 70.606 & 67.001 & 65.466 & 67.541 \\
 & Hybrid conv.--attention & 64.023 & \rankC 70.924 & 67.301 & 70.458 & 67.127 & 65.568 & 67.567 \\
 & Mamba-T & 64.214 & 70.668 & 67.170 & \rankC 70.875 & 67.056 & 65.572 & 67.592 \\
 & ConvNeXt-S & \rankA 65.294 & \rankB 71.033 & \rankB 67.487 & 70.053 & \rankB 67.374 & \rankA 66.011 & \rankC 67.875 \\
 & SwinV2-T & \rankC 64.479 & \rankA 71.055 & \rankA 67.594 & \rankA 71.494 & \rankA 67.409 & \rankB 65.993 & \rankA 68.004 \\
 & EfficientNetV2-S (ours) & \rankB 64.896 & 70.787 & \rankC 67.469 & \rankB 71.362 & \rankC 67.317 & \rankC 65.601 & \rankB 67.905 \\
\bottomrule
\end{tabular}\end{lrbox}
\scalebox{\suppTableScale}{\usebox{\suppTableBox}}
\end{table*}

\suppflushfloats
\section{User study details}
\label{sec:supp_user_study}
The study compares SAKI's per-image mode with Exposure and CSRNet for
ISP, and with Qin~\etal and CSRNet for retouching. These are the two
baselines with the highest cross-domain mean PSNR for each
task in the main tables. Each participant completes both tasks in one session, divided into an ISP
part with 20 images and a retouching part with 30 images.

\subsection{Interface and instructions}
\label{sec:supp_user_study_interface}
\begin{figure*}[t]
    \centering
    \includegraphics[width=0.85\textwidth]{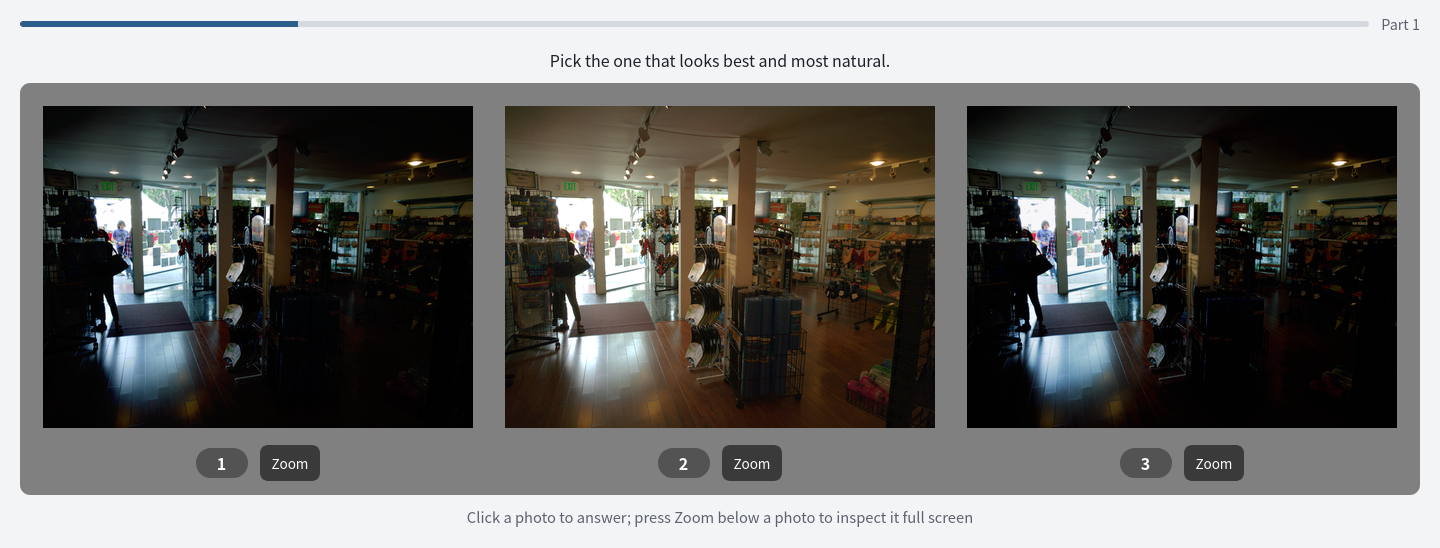}
    \caption{User study interface for a retouching trial. Three versions of the same photograph are displayed against a middle-gray background below the question. Clicking an image records the participant's choice; the Zoom button below each image opens a full-screen viewer.}
    \label{fig:supp_userstudy_interface}
\end{figure*}

The browser interface displays three output images without method
names, against a middle-gray sRGB
$(128,128,128)$ background. The ISP question is \emph{Which one has the
best image quality and looks the most pleasant and natural?} Following Zeng~\etal~\cite{zeng2022learning}, the retouching question
is \emph{Pick the one that looks best and most natural.} Following DeepISP~\cite{schwartz2019deepisp}, ISP participants are
instructed to consider natural color, brightness, detail and sharpness
without judging photographic content or composition. For retouching, they are asked to choose based
on their overall impression. Both parts state that there is no right
answer. Each trial is a three-alternative forced choice with no tie option or
viewing-time limit, and participants can inspect images in a
full-screen zoom viewer. The three outputs in a trial have identical dimensions. \Cref{fig:supp_userstudy_interface} shows a
retouching trial as presented to participants.

\ifdefined\suppTableStyle\else% Fixed supplementary table typography, matched to the rendered Table S20.
\newsavebox{\suppTableBox}
\newcommand{\suppTableStyle}{%
  \small
  \setlength{\tabcolsep}{6pt}%
  \renewcommand{\arraystretch}{1}%
  \setlength{\extrarowheight}{0pt}}
\newcommand{\suppTableSD}{\scriptsize}
% A constant scale reproduces S20's effective 7.2 bp type in every table.
\newcommand{\suppTableScale}{0.80325}
\captionsetup[table]{font=small,skip=3pt}
\fi
% Source: outputs/campaigns/user-study-2026-10/formal/sheet_snapshots/20261104T140933Z.json sha256=19203aba9d35e503fdedf47388bb49f0f5e990092fe3671db1d24bed41467364
% Per-set intervals: our_paper/cvpr/scripts/build_supplementary_tables.py (seed 20261110, 5,000 resamples).
% Overall intervals (2026-11-22): same seed, participants resampled jointly, images resampled within each test set.
% Image / participant counts: SAKI chosen strictly more often than either baseline (ties not counted).
\begin{table}[t]
\centering

\caption{Per-set and overall results of the user study. The SAKI share is followed by its 95\% two-way bootstrap interval. The last two columns count the images and participants for which SAKI is chosen strictly more often than either baseline.}
\label{tab:supp_userstudy_full}
\suppTableStyle
\begin{lrbox}{\suppTableBox}\begin{tabular}{ll|c|cc}
\toprule
Task & Test set & SAKI share (\%) & Images & Participants \\
\midrule
ISP & FiveK & 57.20 [41.20, 72.40] & 8/10 & 43/50 \\
ISP & HDR+ & 51.20 [39.60, 63.00] & 6/10 & 29/50 \\
ISP & Overall & 54.20 [44.50, 63.90] & 14/20 & 44/50 \\
\midrule
Retouching & FiveK & 54.80 [39.80, 69.40] & 7/10 & 35/50 \\
Retouching & HDR+ & 57.80 [37.20, 75.60] & 7/10 & 41/50 \\
Retouching & PPR10K & 72.20 [57.20, 86.40] & 10/10 & 47/50 \\
Retouching & Overall & 61.60 [51.93, 70.74] & 24/30 & 49/50 \\
\bottomrule
\end{tabular}\end{lrbox}
\scalebox{\suppTableScale}{\usebox{\suppTableBox}}
\end{table}

\ifdefined\suppTableStyle\else% Fixed supplementary table typography, matched to the rendered Table S20.
\newsavebox{\suppTableBox}
\newcommand{\suppTableStyle}{%
  \small
  \setlength{\tabcolsep}{6pt}%
  \renewcommand{\arraystretch}{1}%
  \setlength{\extrarowheight}{0pt}}
\newcommand{\suppTableSD}{\scriptsize}
% A constant scale reproduces S20's effective 7.2 bp type in every table.
\newcommand{\suppTableScale}{0.80325}
\captionsetup[table]{font=small,skip=3pt}
\fi
% Source: outputs/campaigns/user-study-2026-10/formal/significance.md (significance.py, same snapshot as UserStudyDetails.tex).
\begin{table*}[t]
\centering

\caption{Significance tests of the user study. Each row compares the SAKI share with the chance level of 1/3 or with the share of one baseline, using a linear mixed model with crossed random intercepts for participants and images. $t$ is the estimated difference divided by its standard error, and df is the degrees of freedom of $t$ from the Satterthwaite approximation. The $p$-values are two-sided and Holm-corrected over the six tests.}
\label{tab:supp_userstudy_tests}
\suppTableStyle
\begin{lrbox}{\suppTableBox}\begin{tabular}{ll|cc|ccc}
\toprule
Task & Comparison & SAKI & Compared & $t$ & df & $p$ (Holm) \\
\midrule
ISP & vs.\ chance & 54.20\% & 33.33\% & 4.45 & 20.6 & $4.570\times10^{-4}$ \\
ISP & vs.\ Exposure & 54.20\% & 17.50\% & 5.38 & 21.9 & $6.502\times10^{-5}$ \\
ISP & vs.\ CSRNet & 54.20\% & 28.30\% & 3.16 & 19.6 & $4.991\times10^{-3}$ \\
\midrule
Retouching & vs.\ chance & 61.60\% & 33.33\% & 5.79 & 32.7 & $9.245\times10^{-6}$ \\
Retouching & vs.\ Qin~\etal & 61.60\% & 19.87\% & 5.27 & 32.2 & $3.613\times10^{-5}$ \\
Retouching & vs.\ CSRNet & 61.60\% & 18.53\% & 6.22 & 32.8 & $3.119\times10^{-6}$ \\
\bottomrule
\end{tabular}\end{lrbox}
\usebox{\suppTableBox}
\end{table*}

Each part begins with an unscored demonstration trial, and
participants may rest between parts. The order of the two parts is counterbalanced,
with participants numbered $k$ in order of arrival completing the ISP
part first when $k$ is even and the retouching part first otherwise.
Image positions follow a cyclic Latin square over the six left-to-right
arrangements of the three outputs, showing the $i$-th trial of the fixed trial list with arrangement $(k+i)\bmod 6$, so every six consecutive
participants see each trial in all six arrangements. Main and
attention trials are shuffled for each participant. With 50 completed
participants, each method therefore appears at each position
approximately equally often.

\subsection{Stimulus selection and training sources}
\label{sec:supp_user_study_stimuli}
We select ten main images from each of the five test splits, comprising
ISP FiveK, ISP HDR+, retouching FiveK, retouching HDR+ and retouching
PPR10K. Images are selected by stratified random sampling with each test
split as a stratum, drawing uniformly at random without replacement
within each split.

For ISP, FiveK test images use HDR+-trained baselines, and HDR+ test images use FiveK-trained baselines. For retouching, each test set assigns five randomly selected images to each of the two other training sets. Both baselines use the same training source for a given image.

\subsection{Completed participants and quality checks}
\label{sec:supp_user_study_participants}
The study includes 50 participants who completed all
50 main judgments, yielding 1,000 ISP and 1,500 retouching judgments.
Participants are volunteers and provide informed consent before starting the study.
No ethics review was carried out because the study is a minimal-risk image preference task with no personal data
stored alongside the responses.
No completed participant is excluded based on preference, response
time or attention.

In addition to the main trials, participants see two attention trials
and one demonstration per part. Each attention trial compares an output image outside the main set with two copies modified by strong green or
magenta gains and clipping. Across the 50 participants, the 200 attention trials are all answered by selecting the unaltered image. Demonstrations and attention trials are excluded
from the preference shares.

\subsection{Full results and uncertainty}
\label{sec:supp_user_study_results}
For method $m$, participant $p$ and selected image $i$, define
$X_{pi}^{(m)}=1$ if the method is chosen and zero otherwise. Its
preference share over $P$ participants and $I$ images is
\begin{equation}
\widehat\pi_m=\frac1{PI}\sum_{p=1}^{P}\sum_{i=1}^{I}X_{pi}^{(m)}.
\end{equation}
The three shares sum to one.

The 95\% intervals in \cref{tab:supp_userstudy_full} use the two-way
pigeonhole bootstrap~\cite{owen2007pigeonhole}, which resamples
participants and images independently and thus preserves the crossed
structure, with 5,000 resamples. Every lower bound lies above the chance
level of 1/3, on each test set and overall, indicating that the preference for SAKI
does not rest on a few participants or images. SAKI is also the most frequently chosen output for most images and most
participants.

The significance tests in the main paper use a linear mixed model with
crossed random intercepts for participants and
images~\cite{baayen2008mixed}, fitted separately for each task. Applied
to the SAKI choice indicator $X_{pi}^{(\mathrm{SAKI})}$, it tests the
SAKI share against the chance level $1/3$, and applied to
$X_{pi}^{(\mathrm{SAKI})}-X_{pi}^{(m)}$, it tests the difference from
each baseline $m$. Degrees of freedom follow the Satterthwaite
approximation~\cite{satterthwaite1946approximate}, and the six
two-sided $p$-values are Holm-corrected~\cite{holm1979simple}. \Cref{tab:supp_userstudy_tests} lists the six tests. All remain significant after correction, confirming that SAKI is
preferred over chance and over each baseline on both tasks.

\FloatBarrier
\section{Additional qualitative results}
\label{sec:supp_visual}

\subsection{Cross-domain examples}

\begin{figure*}[p]
    \centering
    \includegraphics{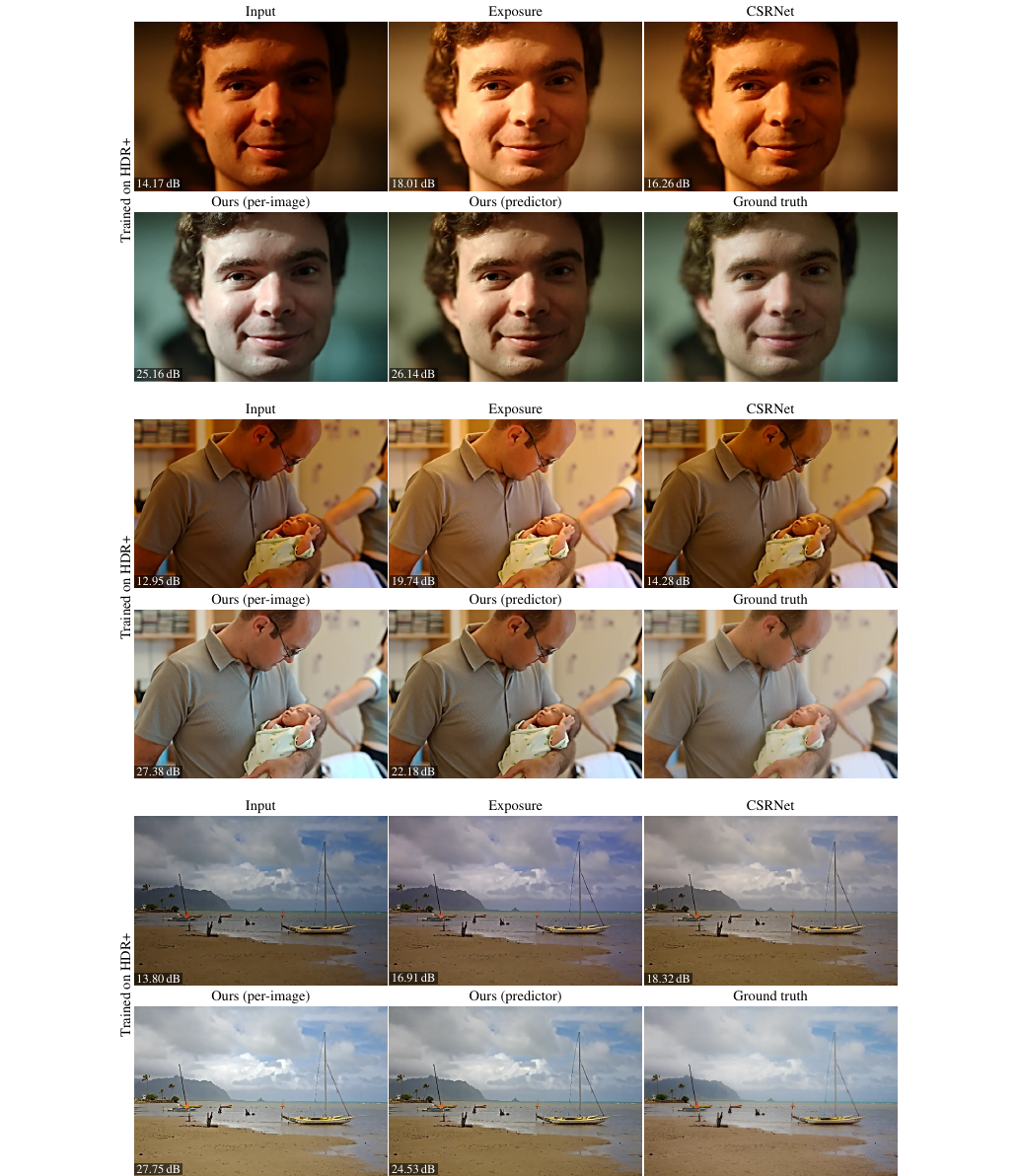}
    \vspace{-4pt}
    \caption{ISP tuning on FiveK images. Input denotes the ISP output at the default parameters. Each example shows the input, Exposure~\cite{hu2018exposure}, CSRNet~\cite{he2020conditional}, SAKI in per-image and predictor modes, and the ground truth, in one row or wrapped into two rows. Values report PSNR in dB. The label to the left of each example identifies the training dataset for Exposure, CSRNet and our predictor.}
    \label{fig:supp_vis_isp_fivek}
\end{figure*}

\begin{figure*}[p]
    \centering
    \includegraphics{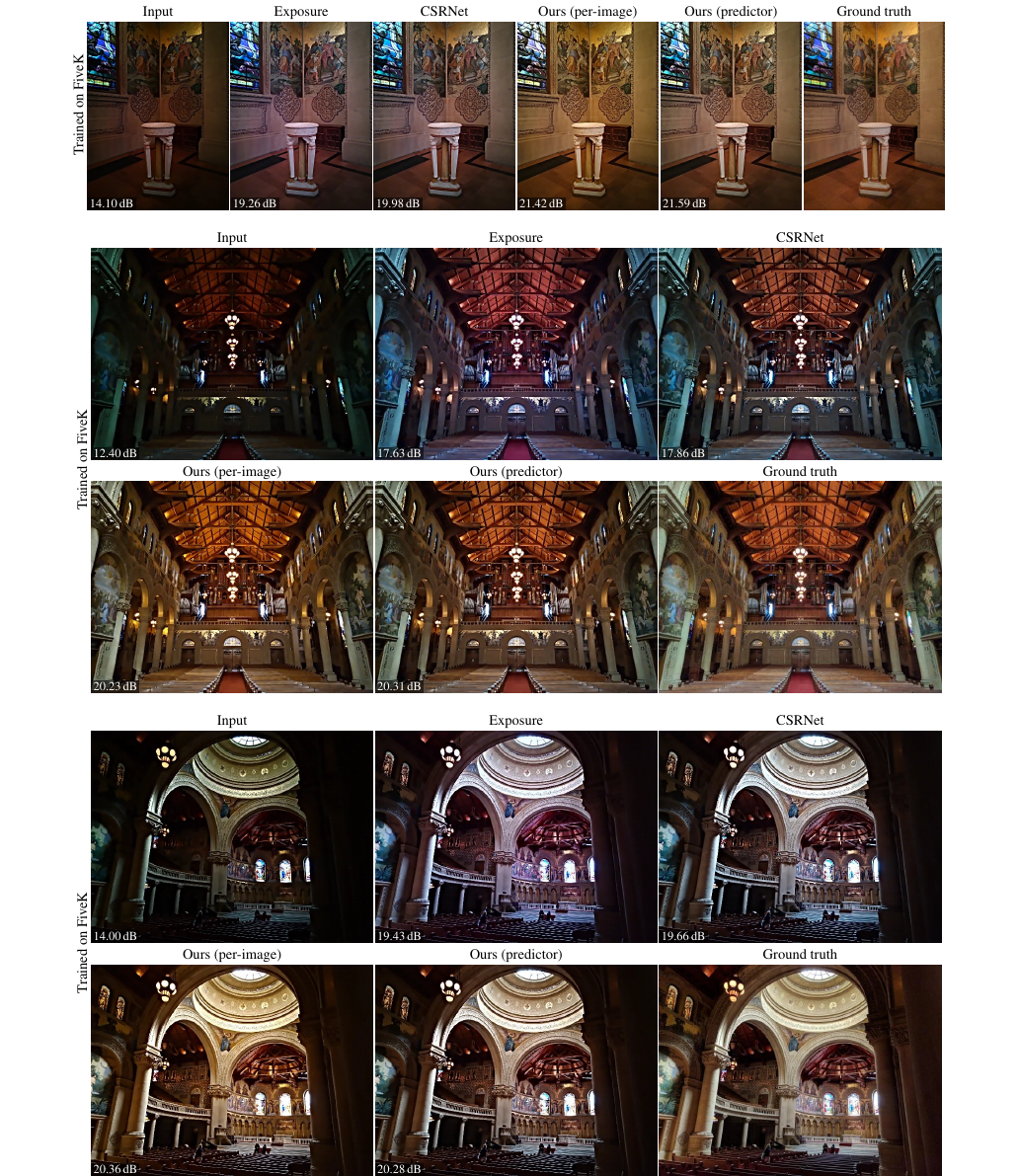}
    \vspace{-4pt}
    \caption{ISP tuning on HDR+ images. Input denotes the ISP output at the default parameters. Each example shows the input, Exposure~\cite{hu2018exposure}, CSRNet~\cite{he2020conditional}, SAKI in per-image and predictor modes, and the ground truth, in one row or wrapped into two rows. Values report PSNR in dB. The label to the left of each example identifies the training dataset for Exposure, CSRNet and our predictor.}
    \label{fig:supp_vis_isp_hdrplus}
\end{figure*}

\Cref{fig:supp_vis_isp_fivek,fig:supp_vis_isp_hdrplus,fig:supp_vis_ret_fivek,fig:supp_vis_ret_hdrplus,fig:supp_vis_ret_ppr10k}
extend \cref{M-fig:qualitative} with three examples for each
cross-domain train/test pair. Every trained method, including our predictor, is trained on a different dataset.

\begin{figure*}[p]
    \centering
    \includegraphics{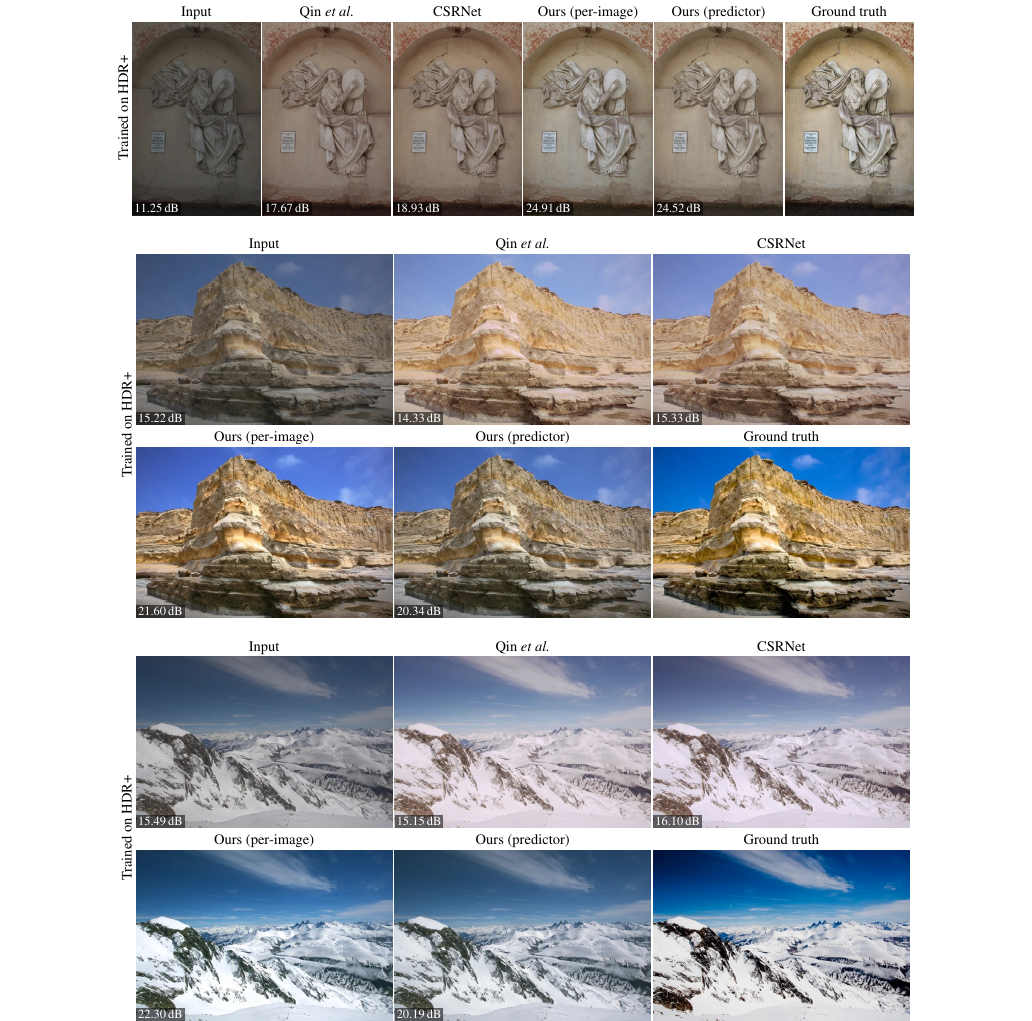}
    \vspace{-4pt}
    \caption{Retouching on FiveK images. Each example shows the input, Qin~\etal~\cite{qin2022attention}, CSRNet~\cite{he2020conditional}, SAKI in per-image and predictor modes, and the ground truth, in one row or wrapped into two rows. Values report PSNR in dB. The label to the left of each example identifies the training dataset for Qin \etal, CSRNet and our predictor.}
    \label{fig:supp_vis_ret_fivek}
\end{figure*}
\begin{figure*}[p]
    \ContinuedFloat
    \centering
    \includegraphics{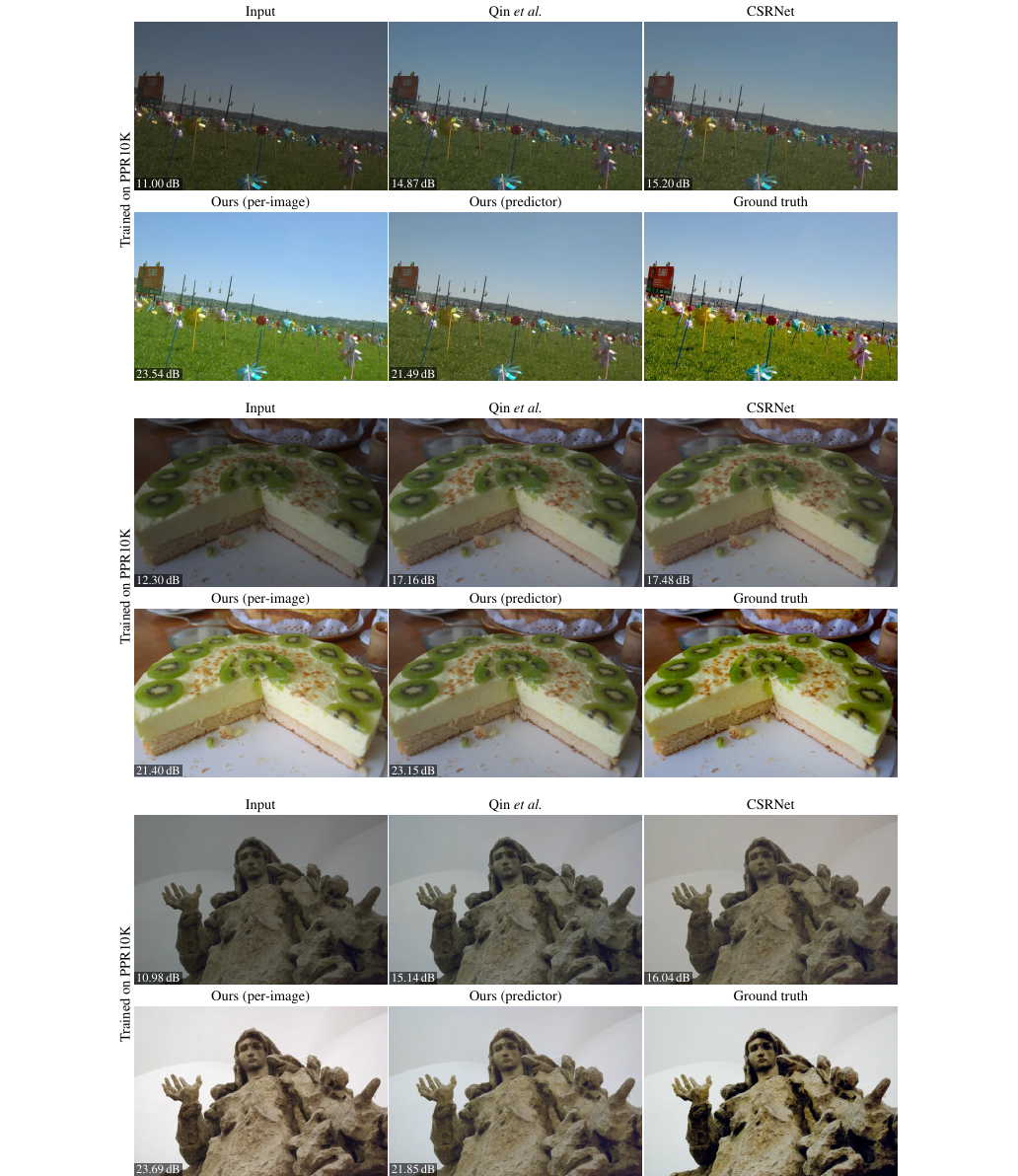}
    \vspace{-4pt}
    \caption[]{Retouching on FiveK images (continued).}
\end{figure*}

\begin{figure*}[p]
    \centering
    \includegraphics{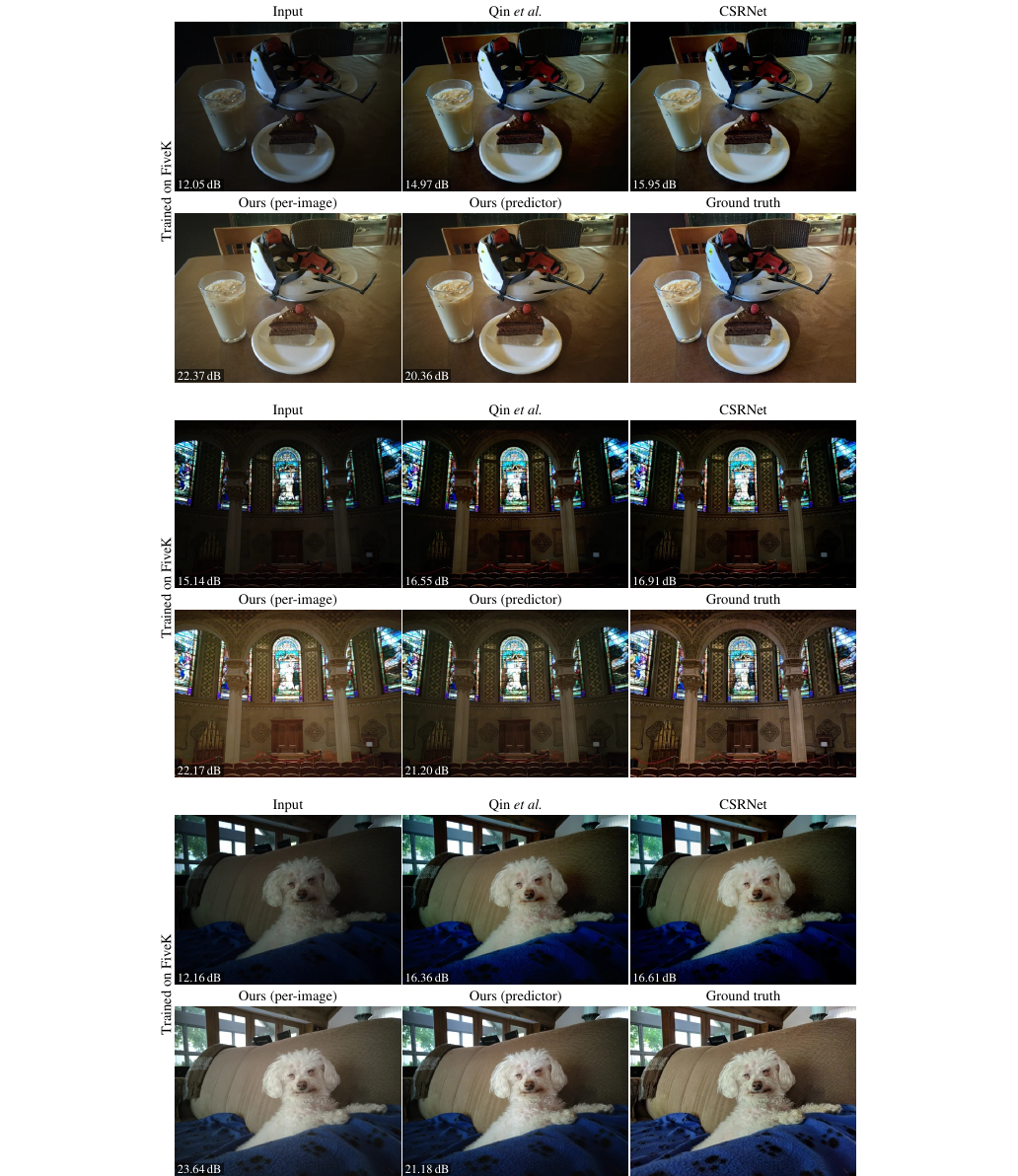}
    \vspace{-4pt}
    \caption{Retouching on HDR+ images. Each example shows the input, Qin~\etal~\cite{qin2022attention}, CSRNet~\cite{he2020conditional}, SAKI in per-image and predictor modes, and the ground truth, in one row or wrapped into two rows. Values report PSNR in dB. The label to the left of each example identifies the training dataset for Qin \etal, CSRNet and our predictor.}
    \label{fig:supp_vis_ret_hdrplus}
\end{figure*}
\begin{figure*}[p]
    \ContinuedFloat
    \centering
    \includegraphics{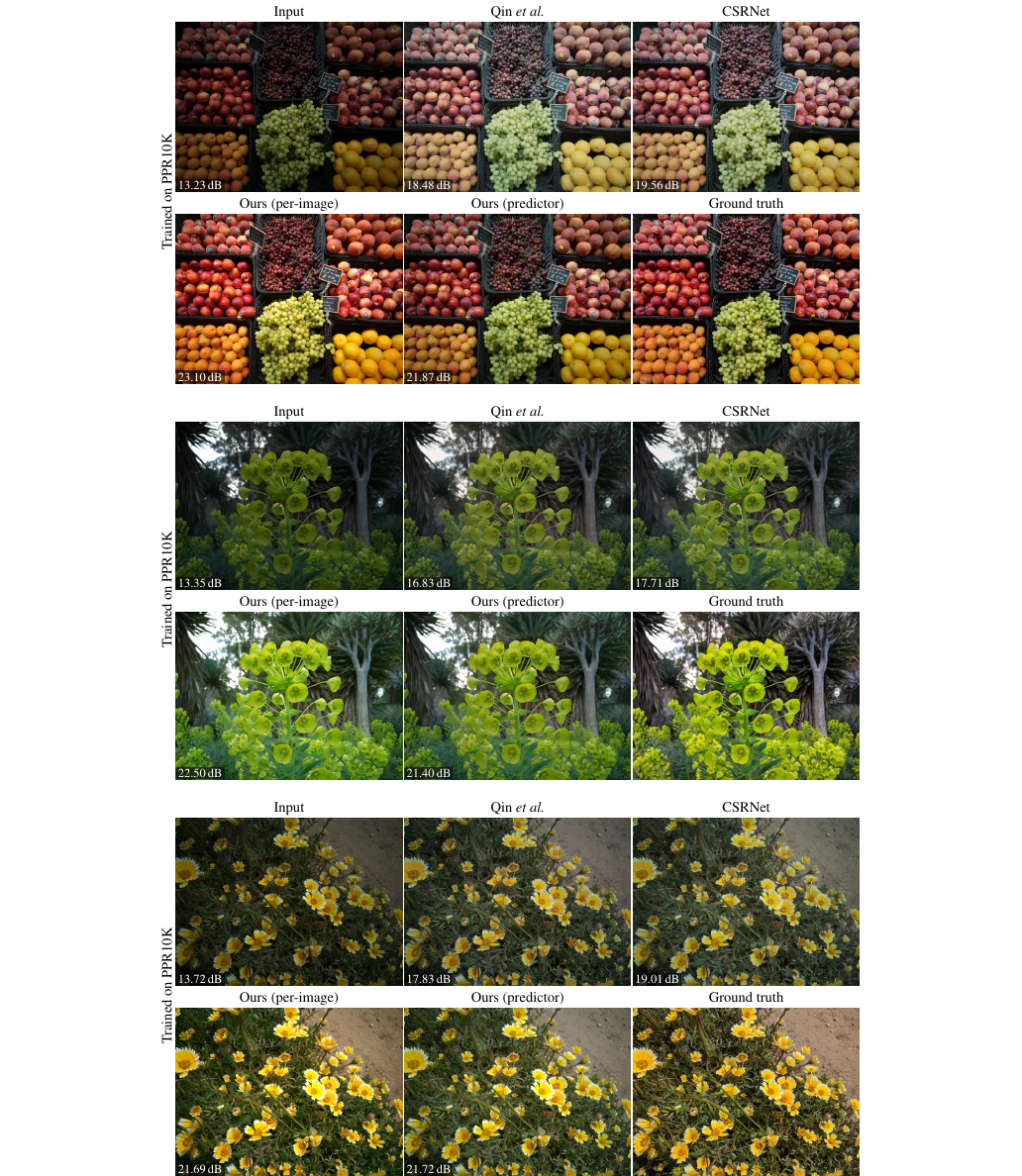}
    \vspace{-4pt}
    \caption[]{Retouching on HDR+ images (continued).}
\end{figure*}

\begin{figure*}[p]
    \centering
    \includegraphics{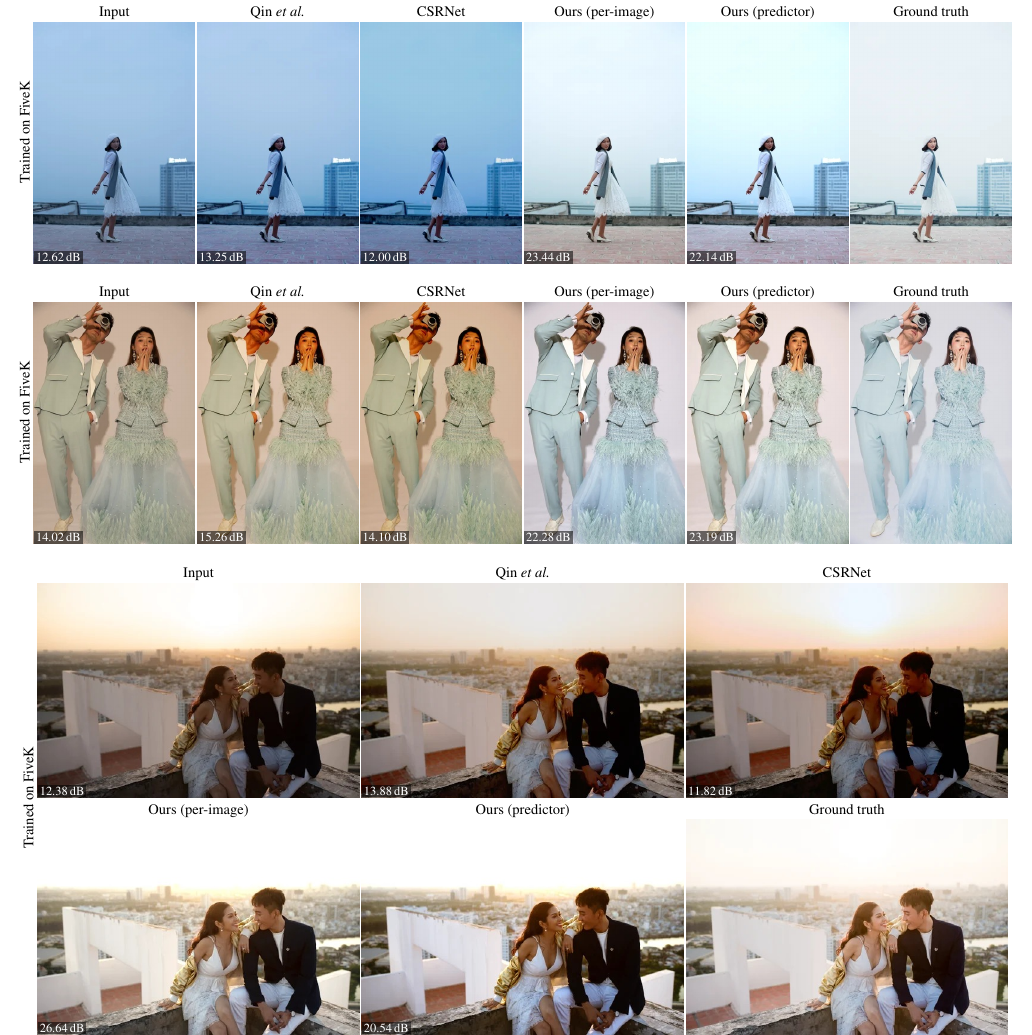}
    \vspace{-4pt}
    \caption{Retouching on PPR10K images. Each example shows the input, Qin~\etal~\cite{qin2022attention}, CSRNet~\cite{he2020conditional}, SAKI in per-image and predictor modes, and the ground truth, in one row or wrapped into two rows. Values report PSNR in dB. The label to the left of each example identifies the training dataset for Qin \etal, CSRNet and our predictor.}
    \label{fig:supp_vis_ret_ppr10k}
\end{figure*}
\begin{figure*}[p]
    \ContinuedFloat
    \centering
    \includegraphics{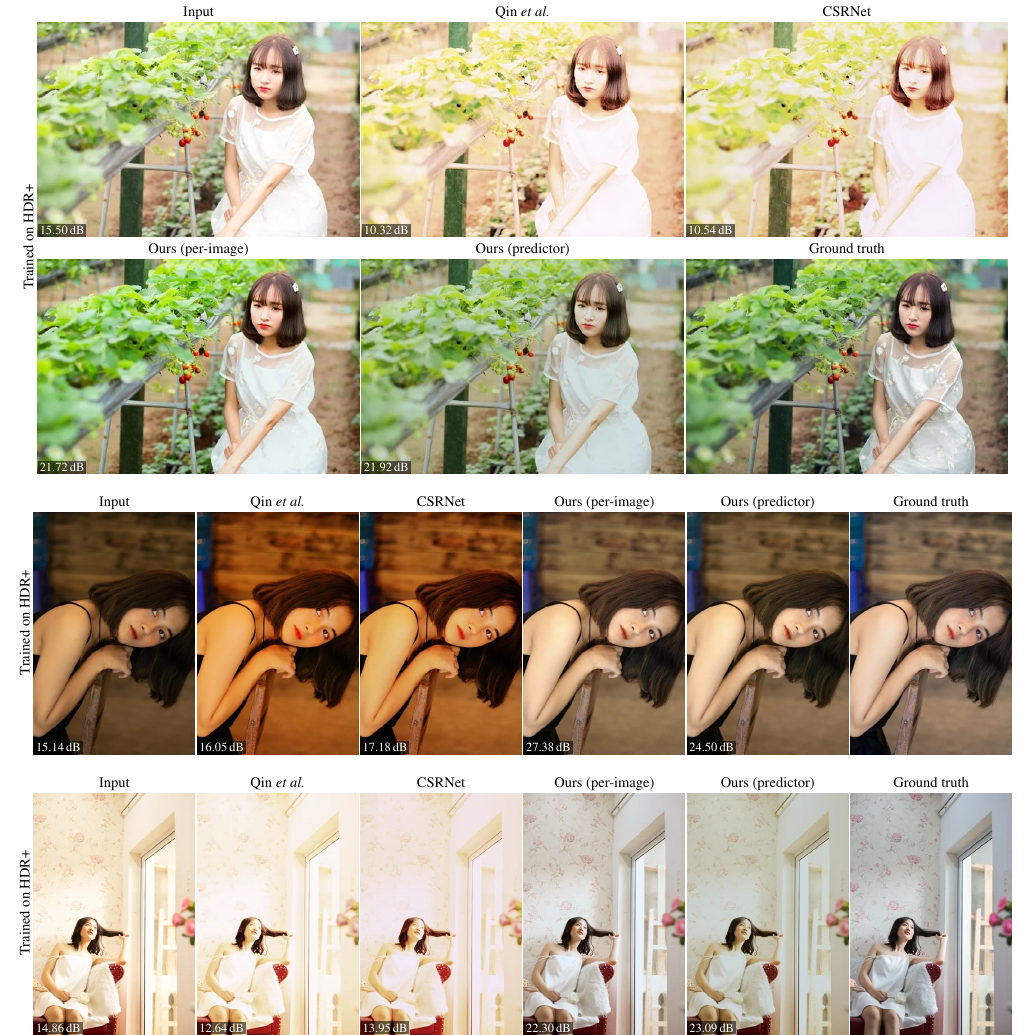}
    \vspace{-4pt}
    \caption[]{Retouching on PPR10K images (continued).}
\end{figure*}

\subsection{Optimization trajectories}
\label{sec:supp_trajectory}

\begin{figure*}[p]
    \centering
    \includegraphics{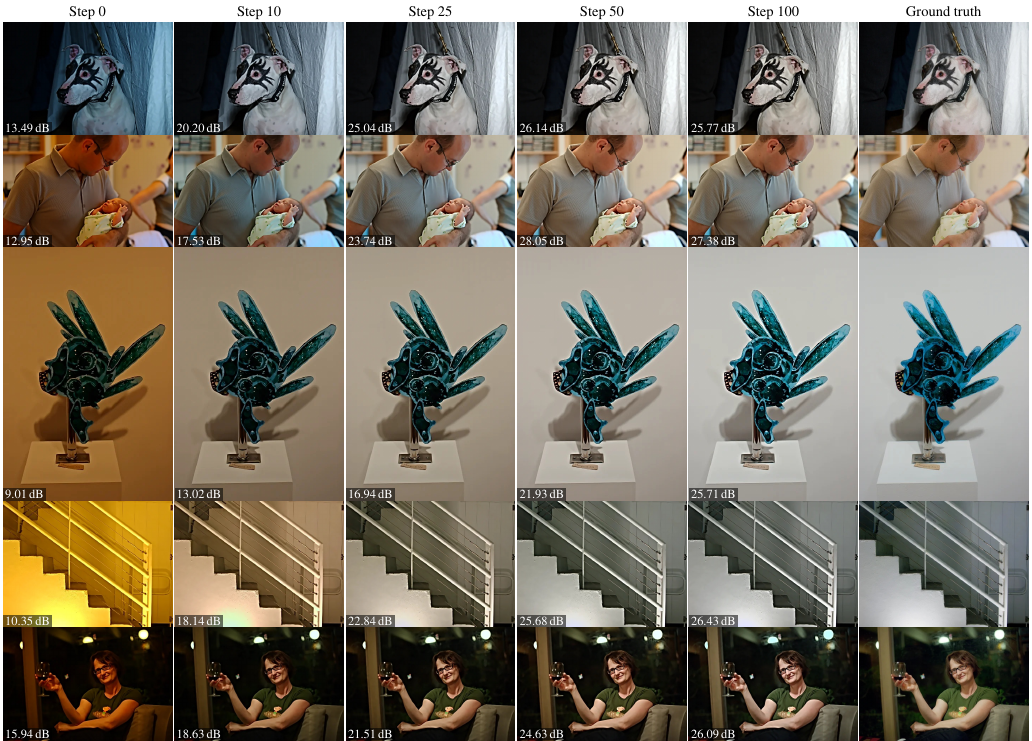}
    \vspace{-4pt}
    \caption{\textbf{Optimization trajectories of SAKI's per-image mode for ISP tuning.} Each row traces one FiveK image from the output at the default parameters (step 0) to the final output at step 100. Values report PSNR in dB.}
    \label{fig:supp_trajectory}
\end{figure*}

\begin{figure*}[p]
    \centering
    \includegraphics{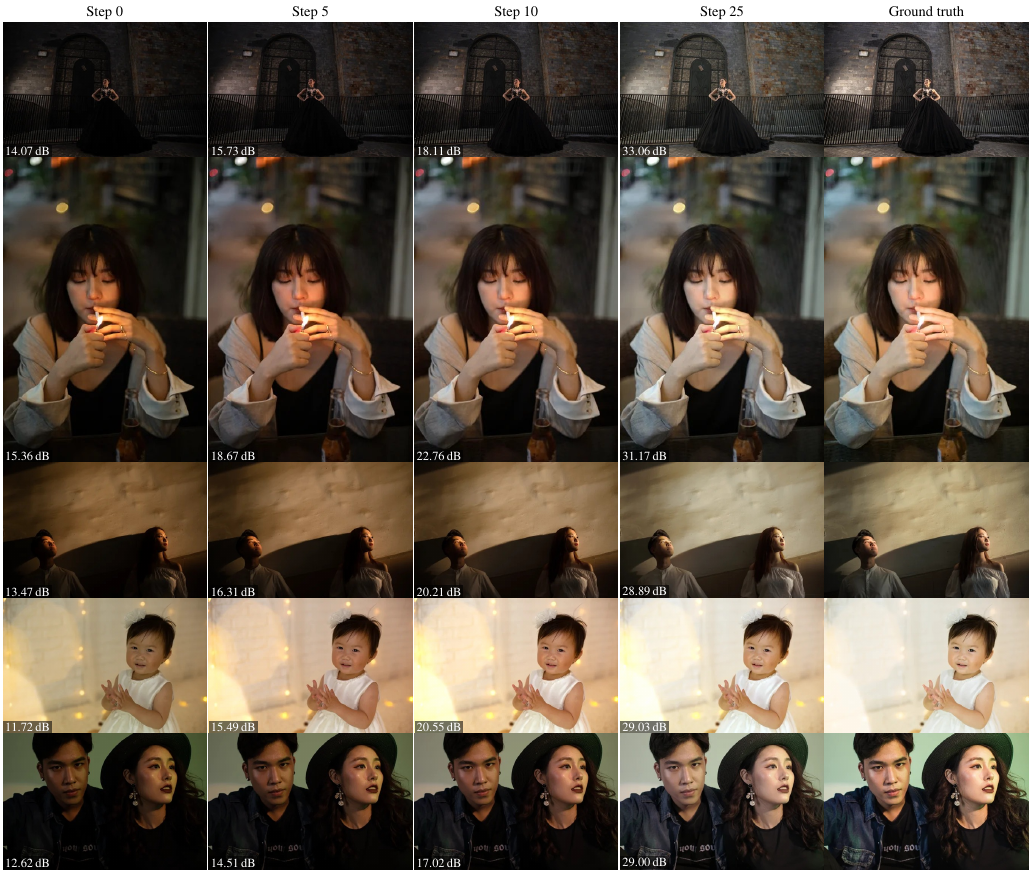}
    \vspace{-4pt}
    \caption{\textbf{Optimization trajectories of SAKI's per-image mode for photo retouching.} Each row traces one PPR10K image from the output at the default parameters (step 0) to the final output at step 25. Values report PSNR in dB.}
    \label{fig:supp_trajectory_ret}
\end{figure*}

\Cref{fig:supp_trajectory,fig:supp_trajectory_ret} illustrate how SAKI's
per-image outputs evolve during optimization, using five FiveK images
for ISP tuning and five PPR10K images for photo retouching.
Each displayed step is rendered using the parameters obtained at that
step and evaluated against the ground truth. The trajectories use the
same numbers of steps as the main results, 100 for ISP tuning and 25
for photo retouching, as discussed in \cref{sec:supp_finite_budget}.


\subsection{Training-set sensitivity examples}
\label{sec:supp_sensitivity_vis}

\begin{figure*}[p]
    \centering
    \includegraphics{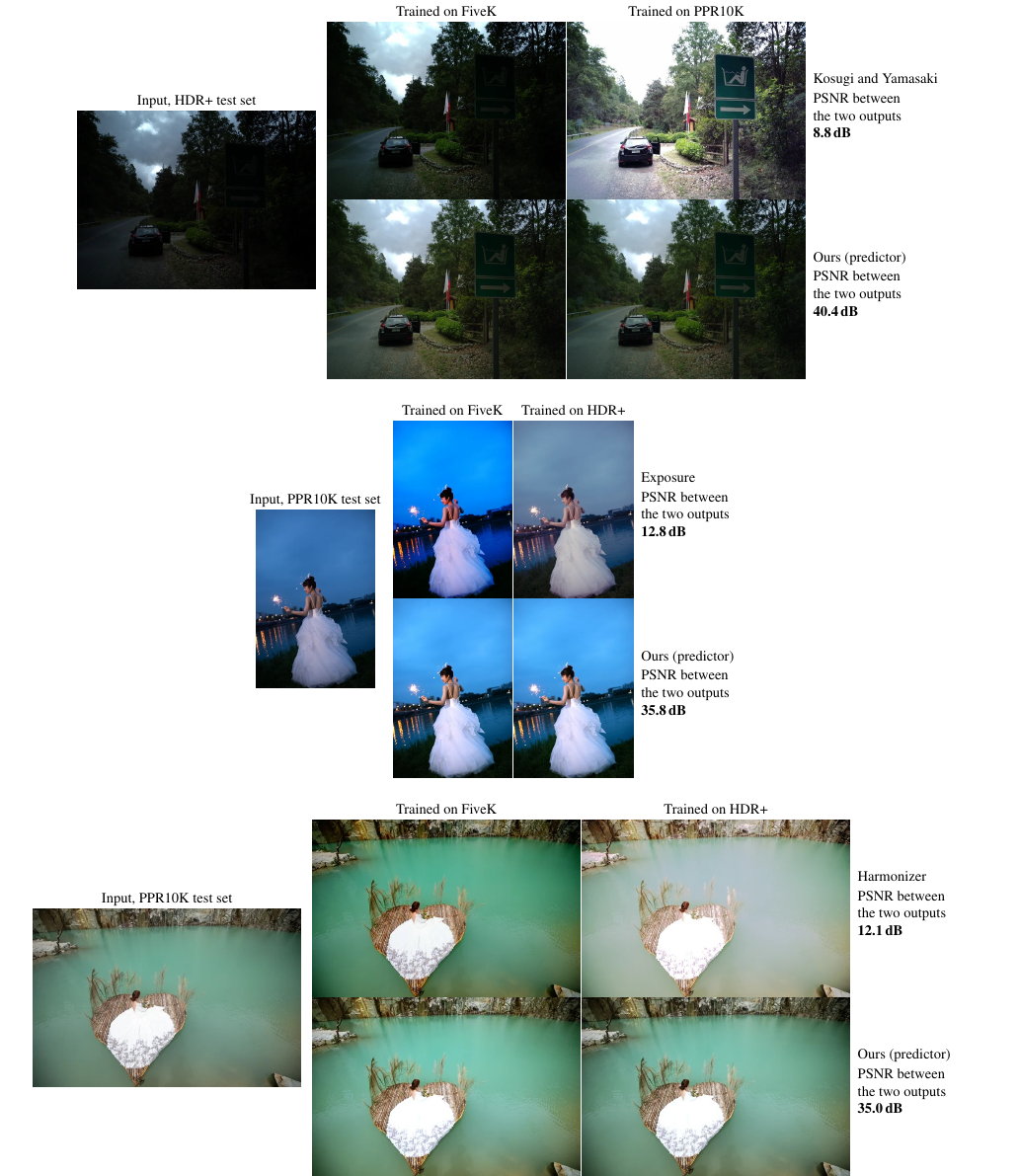}
    \vspace{-4pt}
    \caption{\textbf{Training-set sensitivity on retouching test images.} For each image, the upper row compares outputs from one baseline trained on the two datasets indicated above the images. The lower row shows outputs from our predictor trained on the same two datasets. Values on the right report PSNR between the two outputs in each row.}
    \label{fig:supp_sensitivity}
\end{figure*}

\Cref{fig:supp_sensitivity} illustrates the analysis of \cref{sec:supp_sensitivity}
with retouching test images for which the
same baseline produces visibly different outputs when trained on two
different datasets, while our predictor produces nearly identical
outputs when trained on those same datasets.

\suppflushfloats
{
    \small
    \bibliographystyle{ieeenat_fullname}
    \bibliography{main}
}